%% file: main.tex
\pdfoutput=1
\documentclass{article}

\usepackage{microtype}
\usepackage{graphicx}
\usepackage{subcaption}
\usepackage{booktabs}
\usepackage{multirow}
\usepackage{makecell}
\usepackage{placeins}
\usepackage{enumitem}
\usepackage{colortbl}
\usepackage{tabularx}
\newsavebox{\tabonebox} %
\usepackage[scaled=0.9]{helvet} %
\usepackage{hyperref}

\usepackage[preprint]{icml2027}
\hypersetup{pdfsubject={}}
\makeatletter
\providecommand{\corrmark}{{\footnotesize\ding{41}}}
\renewcommand{\Notice@String}{}
\renewcommand{\printAffiliationsAndNotice}[1]{\global\icml@noticeprintedtrue}
\makeatother
\usepackage{amsmath}
\usepackage{amssymb}
\usepackage{mathtools}
\usepackage{amsthm}
\usepackage[capitalize,noabbrev]{cleveref}
\usepackage{xcolor}
\usepackage{pifont}
\usepackage{xspace}
\newcommand{\pd}{\mbox{\textsc{PianoDream}}\xspace} %
\usepackage{tikz}
\usepackage{pgfplots}
\pgfplotsset{compat=1.18}
\usepgfplotslibrary{fillbetween}
\usetikzlibrary{arrows.meta,positioning,calc,fit,backgrounds,shapes.geometric}

\crefname{appendix}{Appendix}{Appendices}
\Crefname{appendix}{Appendix}{Appendices}
\theoremstyle{plain}
\newtheorem{theorem}{Theorem}
\newtheorem{lemma}{Lemma}
\newtheorem{proposition}{Proposition}

\definecolor{navy}{HTML}{1F4E79}
\definecolor{vermilion}{HTML}{C0392B}
\definecolor{teal}{HTML}{16807B}
\definecolor{amber}{HTML}{D68910}
\definecolor{purple}{HTML}{6C3483}
\definecolor{slate}{HTML}{5D6D7E}
\definecolor{sky}{HTML}{4FA3D9}

\newcommand{\setres}[2]{\expandafter\gdef\csname res@#1\endcsname{#2}}
\newcommand{\res}[1]{\ifcsname res@#1\endcsname\csname res@#1\endcsname\else\PackageError{pianodream}{Undefined result key: #1}{}\fi}
\input{results/results}

\input{results/v/keys}
\input{results/v/keys_autofinger}

\pgfplotsset{
  resultaxis/.style={grid=major, grid style={dashed, gray!22}, axis line style={black!55},
    title style={font=\sffamily\footnotesize\bfseries, yshift=-4pt}, label style={font=\sffamily\fontsize{8}{9}\selectfont},
    tick label style={font=\sffamily\fontsize{8}{9}\selectfont}, xticklabel={\pgfmathprintnumber[assume math mode=true]{\tick}}, yticklabel={\pgfmathprintnumber[assume math mode=true]{\tick}}, xtick pos=bottom, ytick pos=left, tick align=outside, tick style={black!55}, xlabel style={yshift=3pt}, ylabel style={yshift=0pt},
    legend cell align=left},
  mPD/.style={navy, line width=1.3pt},
  mPDV/.style={sky, line width=1.2pt},
  mDroq/.style={vermilion, line width=1.0pt, dashed},
  mSimba/.style={purple, line width=1.0pt, densely dotted},
  mCrossQ/.style={amber, line width=1.0pt, dashdotted},
  mDirect/.style={slate, line width=1.0pt, dashdotted},
  mPDDots/.style={navy, line width=1.0pt, densely dotted},
  mDroqSolid/.style={vermilion, line width=1.0pt},
  mDroqDots/.style={vermilion, line width=0.9pt, densely dotted},
  lWith/.style={teal, line width=1.3pt, mark=*, mark size=1.4pt},
  lWithout/.style={slate, line width=1.0pt, dashed, mark=o, mark size=1.4pt},
  bPD/.style={draw=navy, fill=navy!75}, bPDV/.style={draw=sky!85!black, fill=sky!60}, bDroq/.style={draw=vermilion, fill=vermilion!50},
  bSimba/.style={draw=purple, fill=purple!40}, bDirect/.style={draw=slate, fill=slate!40},
  bWith/.style={draw=teal!80!black, fill=teal!65}, bWithout/.style={draw=slate, fill=slate!30},
}

\newcommand{\cmark}{\textcolor{teal!85!black}{\ding{51}}}

\newcommand{\Dr}{\mathcal{D}}

\newcommand{\para}[1]{\textbf{#1}\;}
\newcommand{\pianokb}[5]{%
  \foreach \i in {1,...,#3}{%
    \draw[fill=white,draw=black!55,line width=0.3pt] ({#1+(\i-1)*#4},#2) rectangle ++(#4,#5);}%
  \foreach \i in {1,...,#3}{%
    \pgfmathtruncatemacro{\kbm}{mod(\i-1,7)}%
    \ifnum\i<#3\relax
      \ifnum\kbm=2\relax\else\ifnum\kbm=6\relax\else
        \fill[black!80] ({#1+\i*#4-0.3*#4},{#2+0.38*#5}) rectangle ++({0.6*#4},{0.62*#5});%
      \fi\fi
    \fi}}
\newcommand{\scorecard}[4]{%
  \draw[draw=#4,fill=white,line width=0.6pt,rounded corners=1pt] (#1,#2) rectangle ++(#3,0.78);
  \foreach \k in {0,...,4}{\draw[black!35,line width=0.25pt] ({#1+0.1},{#2+0.17+\k*0.11}) -- ({#1+#3-0.1},{#2+0.17+\k*0.11});}
  \foreach \n/\h in {0.3/1,0.55/3,0.8/2,1.05/5,1.3/1,1.5/4}{\fill[black!75] ({#1+\n},{#2+0.17+\h*0.055}) ellipse (0.05 and 0.037);}}

\newcommand{\fingerkey}[6]{%
  \draw[#6, rounded corners=2pt] (#1,#2) rectangle ++(1.3,1.3);
  \foreach \kx in {0.08,0.89}{\draw[fill=white, draw=black!50, line width=0.3pt] (#1+\kx,#2+0.14) rectangle ++(0.33,0.22);}
  \draw[fill=#5, draw=black!60, line width=0.3pt] (#1+0.46,#2+0.14-#4) rectangle ++(0.38,0.22);
  \draw[black!62, line width=4.2pt, line cap=round, line join=round] (#1+0.2,#2+#3+0.34) -- (#1+0.5,#2+#3+0.4) -- (#1+0.65,#2+#3);
  \fill[black!85] (#1+0.65,#2+#3) circle (0.085);}
\newcommand{\panelhead}[5]{%
  \node[anchor=west, inner sep=0pt, font=\sffamily\footnotesize\bfseries, text=black] at (#1+0.02,#2+0.23) {#5};}

\icmltitlerunning{\texorpdfstring{\mbox{\textsc{PianoDream}}}{PianoDream}: Sample-Efficient Dexterous Piano Playing through Differentiable World Models}

\begin{document}

\twocolumn[
  \icmltitle{\texorpdfstring{\mbox{\textsc{PianoDream}}}{PianoDream}: Sample-Efficient Dexterous Piano Playing\texorpdfstring{\\}{ }through Differentiable World Models}

  \icmlsetsymbol{equal}{*}
  \icmlsetsymbol{corr}{\corrmark}
  \begin{icmlauthorlist}
    \icmlauthor{Shengyuan Wang}{thu}
    \icmlauthor{Chunjia Zhu}{thu}
    \icmlauthor{Fengli Xu}{thu}
    \icmlauthor{Wei Wu}{manifold}
    \icmlauthor{Chen Gao}{thu,corr}
    \icmlauthor{Yong Li}{thu,corr}
  \end{icmlauthorlist}
  \icmlaffiliation{thu}{Tsinghua University}
  \icmlaffiliation{manifold}{Manifold AI}
  \icmlcorrespondingauthor{Chen Gao}{chgao96@gmail.com}
  \icmlcorrespondingauthor{Yong Li}{liyong07@tsinghua.edu.cn}
  \vskip 0.04in
  \begin{center}
    \small
    \textsuperscript{1}Tsinghua University\qquad\textsuperscript{2}Manifold AI\par\vspace{3pt}
    \textsuperscript{\corrmark}\,Corresponding authors: chgao96@gmail.com, liyong07@tsinghua.edu.cn\par\vspace{3pt}
    Project page: \href{https://pianodream.github.io/}{https://pianodream.github.io}
  \end{center}
  \icmlkeywords{Dexterous Manipulation, Piano Playing, World Models, Model-Based Reinforcement Learning}

  \vskip 0.3in
]

\printAffiliationsAndNotice{}

\begin{abstract}
Reinforcement learning for bimanual piano playing typically trains a separate model-free policy for each piece over millions of environment steps, leaving hand--key contact dynamics implicit in a score-specific value function. Across pieces, however, the physical dynamics remain fixed while the score and fingering targets define a differentiable reward. We introduce \pd, a differentiable world-model reinforcement learning method that learns a shared score-independent dynamics model and optimizes the actor through short predicted rollouts. Three components adapt it to contact-rich control: preparation targets guide idle fingers toward upcoming notes, short rollouts propagate near-term action effects, and state values are trained at real replay states with current-policy model targets. Across the 12 ETUDE-12 pieces, \pd reaches a mean frame F1 of \res{a12tx.v.f1} after 768k steps, compared with \res{a12tx.droq.f1} for DroQ, outperforms DroQ on every piece, and reaches \res{a12tx.v.k64} after 64k steps (versus \res{a12tx.droq.k64}); adding a key-activation loss (\pd-C) further raises final F1 to \res{ct.a12tx.f1}. Under a shared observation protocol, one multi-piece \pd policy plays ten held-out pieces zero-shot with F1 \res{xr.tnew.f1}, compared with \res{e11.droq.f1} for DroQ. Our analysis bounds finite-horizon policy-gradient error in terms of model error, data coverage, stability, and critic error, clarifying when short rollouts from real states are effective and why reachable goals improve cross-piece reuse.
\end{abstract}

\section{Introduction}
\label{sec:intro}
\input{figures/fig1_teaser_v6}
\input{figures/fig1_overview}

Bimanual piano playing requires coordinating 45 continuous control dimensions at 50\,ms steps to press assigned keys on time while preparing fingers for upcoming notes~\citep{zakka2023robopianist}. Like other contact-rich manipulation tasks~\citep{andrychowicz2020inhand,nagabandi2019pddm,chen2022bidexhands}, learning such control policies typically requires extensive simulated interaction: small motion errors become missed or wrongly pressed keys, and every new score calls for a different movement sequence.

Learning this skill piece by piece is costly, and extending one policy to many pieces is harder still. Single-piece policies are usually trained from scratch, for five million steps per piece in RoboPianist~\citep{zakka2023robopianist} and eight million in RP1M~\citep{zhao2024rp1m}. Training a single reinforcement learning (RL) policy on many pieces remains difficult. RoboPianist reports little transfer to unseen pieces~\citep{zakka2023robopianist}. Recent generalists instead distill many piece-specific experts, sometimes with the help of human videos~\citep{qian2024pianomime,zhao2024rp1m,chen2025omnipianist}. Most of these experts are trained with model-free RL, which improves actions using estimated returns and does not explicitly model how finger motion moves the keys. Yet this relationship is exactly what all pieces have in common.

\textbf{Piano is well suited to differentiable world models.} Four properties stand out (\cref{fig:overview}). \emph{Its physics is shared}: the score changes the goal, but not how the hands move the keys. \emph{Its interaction is structured}: the keyboard is fixed, each key is a spring-loaded joint, and no objects move freely. \emph{Its simulated state is observable}: the simulator gives the positions and velocities of the hands and keys directly. \emph{Its goals are explicit}: the score and fingering annotations specify which keys should sound and when, so the reward is known, need not be learned, and can be differentiated through predicted states. Together, these properties allow one model to learn the physics across pieces; differentiating a score-based reward through its predictions then shows how earlier actions should change to improve later notes~\citep{heess2015svg,clavera2020maac,georgiev2025pwm,amigo2025dmo}.

\textbf{Applying such a model directly raises three challenges.} \emph{Missing guidance}: a score specifies notes, not the motion between them, so idle fingers receive no signal from key-press rewards until their next note comes into view. \emph{Contact errors}: key mechanics are simple, but activation has a sharp threshold, so a small prediction error can change which keys sound and mislead the gradient. \emph{Mismatched values}: the critic must judge what the current policy will do next, but replayed actions come from older policies, and values learned on imagined states let model errors propagate through bootstrapping.

We introduce \textbf{\pd}, which addresses each challenge with one design. \textbf{Score-aware goals} look ahead in the score and guide idle fingers into position, making preparation part of the differentiable objective. \textbf{Short physics rollouts} carry this objective back through a few steps of score-independent dynamics, enough to capture the near-term effects of each action on the hands and keys. \textbf{Values anchored at real states} estimate what follows each rollout: the critic is trained only on replayed states, with targets that roll the current policy a few steps through the same model. To extend \pd across music, we share one physics model among all pieces and relabel real states only with scores whose upcoming targets are within reach. We also analyze when values must be matched to the actions they evaluate under a new score.

\pd learns faster and reaches higher final F1 than the compared baselines (\cref{fig:teaser}). Across all 12 ETUDE-12 pieces, it reaches a mean F1 of \res{a12tx.v.f1}, compared with \res{a12tx.droq.f1} for DroQ~\citep{hiraoka2022droq}, and scores higher on every piece. DroQ is the algorithm used to train the piece-specific experts in RoboPianist and RP1M. \pd mainly plays more notes, with recall \res{a12tx.v.rec} versus \res{a12tx.droq.rec}, and more than doubles the first-frame onset hit rate, from \res{a12tx.droq.onset} to \res{a12tx.v.onset}. Its precision stays close, at \res{a12tx.v.prec} versus \res{a12tx.droq.prec}. The lead is largest early in training: after 64k environment steps, \pd reaches F1 \res{a12tx.v.k64}, while DroQ reaches \res{a12tx.droq.k64}. Its mean F1 is also higher than that of planning with the cross-entropy method (CEM) in the true simulator, \res{a12tx.cem.f1}. On five of these pieces, \pd, DroQ, and CrossQ~\citep{bhatt2024crossq} are also trained with three seeds. There, \pd reaches DroQ's final scores with $\res{tx.ratio}\times$ fewer environment steps, or $\res{tx.strict}\times$ by a stricter measure, and makes $10.6\times$ fewer actor updates over a full run. It scores higher than DroQ in all 15 piece--seed pairs and ends higher on average than CrossQ, the strongest of seven further baselines, with mean F1 \res{tx.v.f1} versus \res{tx3.crossq.f1}.

Shared physics also carries across music. One multi-piece \pd policy plays ten held-out pieces zero-shot with F1 \res{xr.tnew.f1} versus \res{e11.droq.f1} for DroQ under the same input, and scores higher on every piece (\cref{sec:reuse}). Its training excludes the five development pieces; with 128k further steps on each, it reaches \res{xr.m128.tx}, slightly above single-piece \pd trained from scratch for 768k steps (\res{tx.v0}). Our theory and experiments further analyze what world models can share across music, how far model gradients need to look, how the actor and critic should use the model, and when experience can be reused for a new goal. Our contributions are as follows.
\begin{itemize}[leftmargin=*,itemsep=1.5pt,topsep=2pt,parsep=0pt]
\item \textbf{Differentiable world-model RL for dexterous piano.} We introduce \pd, to our knowledge the first differentiable world-model RL method for bimanual piano playing. It learns individual pieces with far fewer environment steps and actor updates than DroQ, outperforms all external baselines on ETUDE-12 (\res{a12tx.v.f1} mean F1, rising to \res{ct.a12tx.f1} with its contact-aware variant \pd-C), and surpasses true-simulator CEM planning.
\item \textbf{Designs for precise, contact-rich learning.} We identify three challenges in applying this approach directly and address them with score-aware goals that prepare fingers, short differentiable rollouts, and state values anchored at real states.
\item \textbf{From one piece to many.} We extend \pd by sharing physics across scores and relabeling experience within the hands' reach. We study zero-shot playing, adaptation, and fine-tuning on many pieces, and show why actions and values must match a relabeled goal.
\item \textbf{Theory and principles for learning through world models.} We bound the policy-gradient error in terms of shared model error, data coverage, dynamic stability, and critic error. Four principles explain what transfers across music, how far gradients need to look, and how actors, critics, and relabeled experience should use the model.
\end{itemize}

\section{Related Work}
\label{sec:related}
\input{figures/fig_paradigms}
\para{Dexterous manipulation and piano playing.} RL has enabled in-hand manipulation~\citep{andrychowicz2020inhand,qi2022hora} and bimanual skills~\citep{chen2022bidexhands}, but often needs extensive simulated experience. Piano adds precisely timed contacts whose goals change with every score. RoboPianist established the bimanual benchmark, trained a DroQ specialist for each piece, and evaluated model-predictive control with the simulator as its model~\citep{zakka2023robopianist}. PianoMime, RP1M, and OmniPianist broaden the repertoire by distilling piece-specific experts into generalists; PianoMime also learns from human videos~\citep{qian2024pianomime,zhao2024rp1m,chen2025omnipianist}. We instead learn hand and key dynamics online and differentiate through them, without motion demonstrations. Our multi-piece policy also requires no piece-specific experts. A learned model of music has also been used on this benchmark to predict upcoming notes as goals for a model-free policy~\citep{zhang2025audiowm}; our model instead predicts how the hands and keys move. \Cref{app:related} reviews further work on robotic piano playing.

\para{Learning through world models.} World models support policy learning by generating additional experience~\citep{janner2019mbpo}, by planning or learning in latent space~\citep{hafner2020dreamer,hafner2025dreamerv3,hansen2024tdmpc2}, and by providing gradients~\citep{heess2015svg,clavera2020maac,georgiev2025pwm}. Value expansion builds critic targets from short model rollouts that start at real states~\citep{feinberg2018mve,buckman2018steve}. SuperMimic trains humanoid motion trackers through short rollouts of a differentiable world model, with a critic trained on predicted states~\citep{liao2026supermimic}, and has been extended to muscle-driven tracking~\citep{he2026muscle}. \citet{amigo2025dmo} combine learned-model gradients with simulator rollouts, including on an Allegro Hand task, and \citet{dang2026trust} cap the largest model gradients in humanoid tracking. Concurrent work applies differentiable world models to dexterous hand--object manipulation~\citep{wang2026dexify,zang2026toccata,liang2026contactforge}, but not to piano playing. We build on these advances for bimanual piano, where guidance is sparse, contact is sensitive to small errors, and goals change with every score.

\para{Reusing experience across goals.} Hindsight relabeling lets one transition teach several goals~\citep{andrychowicz2017her,eysenbach2020rewriting,li2022hindsight}, and model-based variants generate virtual goals or imagined data~\citep{yang2021mher,mccarthy2021imaginary}. On piano, relabeling raises two further questions: whether the new score is physically reachable from the current hand state, and whether the replayed action remains appropriate under it. \pd answers the first by relabeling real states only with scores whose upcoming targets lie within the hands' reach, so that one transition can teach many pieces while model rollouts under the new score stay accurate. For the second, we show when the value must be matched to the action it evaluates.

\section{Why Differentiable World Models for Piano?}
\label{sec:problem}
\input{figures/fig2_method}

\para{Task.} The state $s_t\in\mathbb R^{310}$ contains the positions and velocities of the hand joints (104 values) and the 88 keys (176), plus ten 3-D fingertip positions (30). The action $a_t\in[-1,1]^{45}$ controls both hands and the sustain pedal. A score context $c_t$ marks a position in a score and provides current and upcoming target keys, finger assignments, and fingertip targets.

\subsection{Four Properties That Suit Learned Physics}
\label{sec:properties}
Piano playing separates into physics and goals:
\begin{equation}
\label{eq:factor}
\underbrace{s_{t+1}= f(s_t,a_t)}_{\text{shared physics}},\;\;
\underbrace{c_{t+1}=\sigma(c_t),\; r_t=r(s_{t+1},a_t;c_t)}_{\text{score-specific goal}}.
\end{equation}
The dynamics $f$ do not depend on the score, while the score progression $\sigma$ and reward $r$ are known. Together with the mechanics of the instrument, this separation gives four properties, each matching a term or assumption in our analysis (\cref{sec:theory}). \emph{Shared physics}: $f$ contains no $c$, so transitions from every piece train one model $f_\psi(s,a)$, which must be accurate where the policy goes. \emph{Structured interaction}: the keyboard is fixed, no objects move freely, and each key is a hinge with a spring and damper~\citep{zakka2023robopianist}; a damped spring contracts under the same input (\cref{lem:spring}), which makes local stability ($L<1$ in our analysis) plausible. \emph{Observable state}: the simulator gives the positions and velocities of hands and keys with fixed physical parameters, so we model $s'$ as a function of $(s,a)$ alone, without perception or parameter inputs. \emph{Differentiable goals}: the score states which keys should sound and when, and forward kinematics (FK) gives fingertip positions, so the known reward can be computed and differentiated at predicted states without reward-model error.

\para{Separating physics from goals.} \Cref{fig:paradigms} compares four ways to use this structure. \emph{Model-free RL} learns $Q(s,a,c)$, which combines what an action does with how the score rewards it. \emph{Latent world models} learn dynamics, but when the score is part of the observation, their latent states combine physics and goals. A \emph{direct differentiable world model} keeps score-independent dynamics apart from score-based rewards and differentiates through both. Its value function still combines them, as any score-conditioned value must. \pd keeps this separation and designs the goal, rollout, and value target for piano.

\subsection{From Scores to Policy Gradients}
\label{sec:gradients}
From a real state $s_0$ with score context $c_0$, a short-horizon objective is
\begin{equation}
\label{eq:direct}
J_H(\theta)=\mathbb E\Big[\textstyle\sum_{h=0}^{H-1}\gamma^h\hat r_h+\gamma^H V(\hat s_H,c_H)\Big],
\end{equation}
where $\hat s_{h+1}=f_\psi(\hat s_h,a_h)$, $\hat s_0=s_0$, $a_h=\pi_\theta(\varphi(\hat s_h,c_h))$, and $\hat r_h=r(\hat s_{h+1},a_h;c_h)$. Here, $H$ is the rollout horizon, $\gamma$ is the discount factor, and $\varphi$ constructs the policy observation. With $f_\psi$ and $V$ fixed and the small direct action cost omitted, the gradient is
\begin{equation}
\label{eq:anatomy}
\begin{aligned}
\nabla_\theta J_H={}&
\mathbb E\Big[\textstyle\sum_{h=0}^{H-1}\gamma^h\,
\textcolor{amber!85!black}{\tfrac{\partial\hat r_h}{\partial\hat s_{h+1}}}\,
\textcolor{navy}{S_{h+1}}
+\gamma^H\,\textcolor{teal!85!black}{\tfrac{\partial V}{\partial\hat s_H}}\,\textcolor{navy}{S_H}\Big],\\[1pt]
S_{h+1}={}&\Big(\tfrac{\partial f_\psi}{\partial \hat s_h}+\tfrac{\partial f_\psi}{\partial a_h}\tfrac{\partial\pi_\theta}{\partial\hat s_h}\Big)S_h
+\tfrac{\partial f_\psi}{\partial a_h}\tfrac{\partial\pi_\theta}{\partial\theta},
\end{aligned}
\end{equation}
where $S_h=d\hat s_h/d\theta$ is the state's sensitivity to the policy parameters, $S_0=0$, and $\partial\pi_\theta/\partial\hat s_h$ includes the dependence through $\varphi$. In short,
{\small\[
\text{update}=\textcolor{amber!85!black}{\text{where to go}}\times\textcolor{navy}{\text{how to get there}}+\textcolor{teal!85!black}{\text{what comes next}}.
\]}

\subsection{Three Challenges}
\label{sec:challenges}
The three terms of \cref{eq:anatomy} expose distinct failure modes on piano.
\begin{itemize}[leftmargin=*,itemsep=1pt,topsep=1pt,parsep=0pt]
\item \textcolor{amber!85!black}{\textbf{Missing guidance.}} Until a finger's next note enters the rollout, key-press rewards provide no gradient toward it; any such guidance must come from $V$.
\item \textcolor{navy}{\textbf{Contact errors.}} The recursion multiplies model derivatives along the path to contact. Near key activation, small state errors can distort rewards, and accurate predictions alone do not guarantee accurate derivatives. In humanoid tracking, for example, the simulator did not support the largest model gradients~\citep{dang2026trust}.
\item \textcolor{teal!85!black}{\textbf{Mismatched values.}} $V$ must evaluate what the current policy will do. Targets built from replayed actions describe older policies, while values learned on imagined states let model errors spread through bootstrapping. The actor differentiates through either error.
\end{itemize}
\pd addresses each part with one design.

\section{\texorpdfstring{\pd}{PianoDream}}
\label{sec:method}
\subsection{A Minimal Algorithm from the Control Objective}
\label{sec:algorithm}
\Cref{eq:direct} needs only three components: score-independent physics $f_\psi$, a differentiable score goal $r$, and a state value $V$ for what follows the rollout. The goal is computed directly from the score, the state, and FK, so only the physics and value must be learned, along with the policy. A state value is sufficient here: the model shows how actions change the state, and $V$ evaluates the state they reach. Model-free methods typically use an action value $Q$ instead, because they have no model to carry a gradient from a value back to the actions.

\pd alternates four steps: collect real experience, update the model, update the value at real states, and improve the actor through short rollouts (\cref{fig:method,alg:pianodream}). New interactions correct the model in the states the current policy reaches. Building on differentiable rollouts and actor--critic learning~\citep{clavera2020maac,xu2022shac,liao2026supermimic}, our designs determine what the actor differentiates, how far it looks, and where its values come from.

\begin{algorithm}[t]
\caption{\pd for a single piece}
\label{alg:pianodream}
\begin{algorithmic}[1]
\small
\REQUIRE replay $\Dr$, score contexts $c$, target value $\bar V$
\REPEAT
\STATE Collect transitions with $\pi_\theta$ plus exploration noise; add them to $\Dr$
\STATE Update the world model $f_\psi$ on $\Dr$ (\cref{eq:wm})
\STATE \textbf{for} each value update \textbf{do}
\STATE \hspace{0.8em}Sample real $(s_0,c_0)\sim\Dr$; roll out $\pi_\theta$ in $f_\psi$ to form $\bar G_0$ and update $V$ (\cref{eq:critic})
\STATE \hspace{0.8em}Update $\bar V$ by a moving average
\STATE After round five, \textbf{for} each actor update \textbf{do}
\STATE \hspace{0.8em}Sample real starting states $(s_0,c_0)$
\STATE \hspace{0.8em}Roll out $\pi_\theta$ in $f_\psi$ for $H$ steps; score the predicted states with $r$ and $\bar V$
\STATE \hspace{0.8em}Update $\pi_\theta$ through the rollout (\cref{eq:actor}), with $f_\psi$ and $\bar V$ fixed
\UNTIL{the interaction budget is used}
\end{algorithmic}
\end{algorithm}

\subsection{Score-Aware Goals}
\label{sec:d1}
Pianists move toward a note before it is due. We make this preparation part of the goal itself:
\begin{equation}
\label{eq:reward}
\begin{aligned}
r={}&2\,r_{\rm tip}-2\,e_{\rm on}-0.5\,e_{\rm off}-0.5\,e_{\rm act}\\
&-0.005\,\tfrac{1}{45}\|a\|_2^2+0.4\,r_{\rm prep}.
\end{aligned}
\end{equation}
The first four terms encourage assigned fingers to reach their targets, target keys to be pressed, and all other keys to remain released; $e_{\rm act}$ is a smooth surrogate for activation errors. For each idle finger with an onset in the next four frames, $r_{\rm prep}$ rewards hovering 15\,mm above its first upcoming target. Each finger's weight $0.85^{\tau_f-1}$ decreases with the number of frames $\tau_f$ until onset. Idle fingers thus receive a reward gradient \emph{before} contact: combined with this look-ahead, an eight-step rollout can guide preparation for notes up to 12 control steps (600\,ms) ahead. The goal specifies \emph{where} to prepare, while the model provides gradients for \emph{how} to get there. \Cref{app:impl} defines every term.

\subsection{Learning Through Short Physics Rollouts}
\label{sec:d2}
\para{Score-independent physics.} For a single piece, the model is one residual network, $f_\psi(s,a)=\mathrm{FK}\big(s+g_\psi(\bar s,a)\odot\sigma_\Delta\big)$. Here, $\bar s$ is the normalized state, $\sigma_\Delta$ scales state changes, and $\mathrm{FK}(\cdot)$ replaces the predicted fingertip positions with those computed from the predicted joint positions. We train it on real transitions from replay:
\begin{equation}
\label{eq:wm}
\mathcal L_{\rm WM}=\mathbb E_{(s,a,s')\sim\Dr}\Big[\tfrac1d\big\|\big(f_\psi(s,a)-s'\big)\oslash\sigma_\Delta\big\|_2^2\Big],
\end{equation}
where $d{=}310$ and $\odot$ and $\oslash$ denote element-wise multiplication and division, respectively. The score is never an input.

\para{Differentiating through the rollout.} From a real replay state $s_0$, the deterministic policy is rolled out for $H$ steps. Let $G_H=\bar V(\hat s_H,c_H)$, and for $h=H{-}1,\ldots,0$ define
\begin{equation}
\label{eq:actor}
G_h=\hat r_h+\gamma\omega_h\big[(1-\lambda)\bar V(\hat s_{h+1},c_{h+1})+\lambda G_{h+1}\big],
\end{equation}
where $\omega_h{=}0$ when step $h$ reaches the end of the piece and is one otherwise. The actor maximizes $\mathbb E[G_0]$ with $\gamma{=}0.97$ and $\lambda{=}0.95$. Gradients flow through the policy, model, FK, reward, and $\bar V$, while the weights of the model and $\bar V$ stay fixed. With $\lambda{=}1$, all $\omega_h{=}1$, and $V=\bar V$, this recovers \cref{eq:direct}. We use $H{=}4$ for the first 50 training rounds, while the model is still inaccurate, and $H{=}8$ (400\,ms) afterward. \Cref{sec:horizon} relates this choice to how long the effects of an action last. Rollouts trade extra computation for fewer environment steps.

\subsection{Values Anchored at Real States}
\label{sec:d3}
The bootstrapped values in \cref{eq:actor} supply guidance beyond the rollout, so their targets should describe what the \emph{current} policy achieves. A one-step target on replayed transitions, $r(s',a;c)+\gamma\bar V(s',c')$, has an exact reward and next state but evaluates an older action; with $\bar V=V^\pi$, its expected bias is the mean advantage of replayed actions under the current policy (\cref{prop:replay}). Values learned on imagined states avoid this bias but let model errors accumulate through bootstrapping (\cref{thm:imagined}). \pd takes real states from the first and current-policy actions from the second. As in value expansion~\citep{feinberg2018mve,buckman2018steve}, short model rollouts start at real replayed states $s_0$; we apply the critic loss only at those starting states, using the actor's own short return through the model as its target:
\begin{equation}
\label{eq:critic}
\mathcal L_V=\mathbb E_{(s_0,c_0)\sim\Dr}\big[(V(s_0,c_0)-\operatorname{sg}(\bar G_0))^2\big],
\end{equation}
where $\bar G_0$ is the $\lambda$-return of \cref{eq:actor} computed with the target value $\bar V$ and the actor's horizon. The operator $\operatorname{sg}$ stops gradients through the target. Each target rolls out the current policy for a few model steps from a real state and bootstraps from $\bar V$. \Cref{sec:ablation} compares this target with the one-step replay target, and \cref{sec:match} shows why matching actions and values needs more care when the score changes.

\subsection{From One Piece to Many}
\label{sec:many}
\para{One model for all pieces.} Transitions from every piece train the same physics model. Shared dynamics also let us change the score without changing the observed outcome.
\begin{proposition}[One-step score relabeling]
\label{prop:valid}
Let dynamics $P(s'\mid s,a)$ be independent of $c$, and let the next context, reward, and termination be known functions of $(s,a,s',c)$. If $s'\sim P(\cdot\mid s,a)$, then for any context $\tilde c$ chosen independently of $s'$ given $(s,a)$, recomputing these functions under $\tilde c$ gives a valid one-step transition for that context.
\end{proposition}
This guarantees a valid transition, not an accurate value: an arbitrary score may demand an impossible jump, and the replayed action may be a poor choice for $\tilde c$. We treat these two issues in turn.

\para{Reachable goals.} For half of the sampled states, we try to replace $c$ with a context $\tilde c$ whose upcoming targets are within reach. Let $\mathcal F_\tau(\tilde c)$ be the fingers with a press or hover target $\tau$ frames later. A context is \emph{reachable} if
\begin{equation}
\label{eq:reach}
\max_{0\le\tau\le3}\;\max_{f\in\mathcal F_\tau(\tilde c)}
\big|y^*_{f,\tau}(\tilde c)-y_f(s)\big|\le 60\,\mathrm{mm},
\end{equation}
where $y_f(s)$ is the current position of fingertip $f$ along the keyboard and $y^*_{f,\tau}$ is its target position. An index over training pieces and synthetic exercises provides candidates. If it finds too few, we keep the original score. Relabeled real states start both the value targets and the actor's rollouts under the new score.

\para{Values under relabeled scores.} Our multi-piece study extends \pd to 107 pieces with a 1,638-D policy observation, a five-model ensemble, and reachable relabeling. Its state values use the target of \cref{sec:d3}: from each replayed state, under its original or relabeled score, the current policy acts in the model. The target therefore never evaluates an action chosen for another score. A one-step replay target can be biased under the new score (\cref{prop:replay}). \Cref{sec:match} compares predicted targets for actions chosen under different scores. \Cref{app:impl} gives the network and training settings.

\section{Experiments}
\label{sec:exp}
Our experiments address three questions: whether \pd learns faster and plays better than established methods (\cref{sec:single}), which of its designs make learning through a world model effective (\cref{sec:ablation}), and whether its experience carries over to other pieces (\cref{sec:reuse}). \Cref{sec:why} then explains these results through theory and analysis.

\subsection{Setup}
\label{sec:setup}
\para{Tasks.} In the single-piece setting, each policy learns one piece from scratch for 768k environment steps. Every method in \cref{tab:single}a is evaluated on all 12 ETUDE-12 pieces (single run per piece; see \cref{app:protocol} for random seeds). \pd, \pd-C, DroQ, and CrossQ are also run with three seeds on five of them, the pieces used while developing \pd; \cref{app:results} compares these five development pieces with the other seven. In the multi-piece setting, one policy learns from 107 pieces plus synthetic exercises. We evaluate the reachable-relabeled generalists on the ten validation pieces in Val-10, the 12 ETUDE-12 pieces, and ten held-out pieces. Controls without relabeling are compared on Val-10, and adapted policies and distilled students on the five development pieces. ETUDE-12 pieces are excluded from multi-piece training, but were used during development (\cref{app:data}). Fingerings come from human annotations; the five development pieces use the PIG piano fingering dataset~\citep{nakamura2020pig}. We also evaluate automatically computed fingerings and pitch-only goals without finger assignments in \cref{app:fingering}.

\para{Comparisons.} DroQ~\citep{hiraoka2022droq} is our main baseline and the algorithm used for piece-specific experts in RoboPianist and RP1M~\citep{zakka2023robopianist,zhao2024rp1m}. We also compare with other model-free methods and planners. SAC~\citep{haarnoja2018sac}, TD3~\citep{fujimoto2018td3}, CrossQ~\citep{bhatt2024crossq}, and SimbaV2~\citep{lee2025simbav2} are model-free off-policy methods, and PPO~\citep{schulman2017ppo} is on-policy. TD-MPC2~\citep{hansen2024tdmpc2} plans with a latent world model. Learned-Model CEM searches for actions in \pd's frozen single-piece world models. All policies in the single-piece comparison use the same 1,638-D observation, reward, and 768k environment steps. In the multi-piece comparison, DroQ and CrossQ share \pd's observation, training pieces, and 3.072M-step budget, and each is trained both with and without the reachable relabeling rule. CEM and predictive sampling (PS) plan with the true simulator, which the learned methods do not query for planning. \Cref{app:impl} gives training settings, and \cref{app:reference} reports simulator-planner results.

\para{Metrics.} Frame F1 is our main metric~\citep{zakka2023robopianist}. Precision and recall separate wrong notes from missed ones, and onset rate, the fraction of notes pressed in their first frame, measures timing. For sample efficiency, we find when \pd first reaches the final F1 of the DroQ run with the same piece and seed. The \emph{full-budget ratio} compares this with DroQ's 768k-step budget; the \emph{strict ratio} compares it with the step at which DroQ first reached that score. We use the fixed-budget checkpoint for all final scores. \Cref{app:protocol} gives the definitions and evaluation rules.

\begin{table*}[t]
\caption{\textbf{Learning individual pieces.} Policies use 1,638-D observations and train for 768k steps. \textbf{(a)}~Single-run averages over all 12 ETUDE-12 pieces; per-piece F1 is in \cref{tab:e9all}. Early F1 is measured at 64k and 128k steps. PS, CEM, and Learned-Model CEM have no policy training curve. The last column gives the share of the 12 pieces on which an external baseline's final F1 exceeds base \pd's. \textbf{(b)}~Three seeds for \pd, \pd-C, DroQ, and CrossQ on the five development pieces in \cref{fig:single}. We report the mean and standard deviation across seeds of the five-piece averages. ``Ever reached'' counts runs reaching each F1 target at any of the 13 fixed evaluations. The last columns give the full-budget and strict step ratios relative to base \pd, computed as geometric means over the pairs in which \pd reaches the baseline run's final F1: all 15 for DroQ and \res{v3.crossq.reached.of} for CrossQ. The indented row reports \pd-C, a contact-aware variant of \pd that adds a key-activation loss to the world model (\cref{sec:single,app:contact}); bold and underline mark the best and second-best trained policies in each column.}
\label{tab:single}
\centering\footnotesize\setlength{\tabcolsep}{4pt}
\setlength{\tabcolsep}{3.5pt}
\sbox{\tabonebox}{\begin{tabular}{lcccccccccc}
\toprule
& \multicolumn{4}{c}{Final performance} & \multicolumn{2}{c}{Early F1 $\uparrow$} & \multicolumn{2}{c}{Ever reached $\uparrow$} & \multicolumn{2}{c}{Step ratio $\uparrow$} \\
\cmidrule(lr){2-5}\cmidrule(lr){6-7}\cmidrule(lr){8-9}\cmidrule(l){10-11}
Method & F1 $\uparrow$ & Prec. $\uparrow$ & Recall $\uparrow$ & Onset $\uparrow$ & 64k & 128k & F1 0.6 & F1 0.7 & Full & Strict \\
\midrule
DroQ & \res{v3.droq.f1} & \res{v3.droq.prec} & \res{v3.droq.rec} & \res{v3.droq.onset} & \res{v3.droq.k64} & \res{v3.droq.k128} & \res{v3.droq.any60} & \res{v3.droq.any70} & $\res{tx.ratio}\times$ & $\res{tx.strict}\times$ \\
CrossQ & \res{v3.crossq.f1} & \textbf{\res{v3.crossq.prec}} & \res{v3.crossq.rec} & \res{v3.crossq.onset} & \res{v3.crossq.k64} & \res{v3.crossq.k128} & \textbf{\res{v3.crossq.any60}} & \res{v3.crossq.any70} & $\res{v3.crossq.ratio}\times$ & $\res{v3.crossq.strict}\times$ \\
\rowcolor{navy!8}\textbf{\pd} & \underline{\res{v3.v.f1}} & \res{v3.v.prec} & \underline{\res{v3.v.rec}} & \underline{\res{v3.v.onset}} & \textbf{\res{v3.v.k64}} & \textbf{\res{v3.v.k128}} & \textbf{\res{v3.v.any60}} & \underline{\res{v3.v.any70}} & -- & -- \\[1pt]
\rowcolor{navy!3}{\scriptsize\hspace{0.6em}$+$ Contact-Aware Loss} & \textbf{\res{ct.v3.f1}} & \underline{\res{ct.v3.prec}} & \textbf{\res{ct.v3.rec}} & \textbf{\res{ct.v3.onset}} & \underline{\res{ct.v3.k64}} & \underline{\res{ct.v3.k128}} & \textbf{\res{ct.v3.any60}} & \textbf{\res{ct.v3.any70}} & -- & -- \\
\bottomrule
\end{tabular}}
\textbf{(a) Comparison with all methods}\\[2pt]
{\setlength{\tabcolsep}{2.5pt}\begin{tabularx}{\wd\tabonebox}{ll*{6}{>{\centering\arraybackslash}X}c}
\toprule
& & \multicolumn{6}{c}{Average over all 12 ETUDE-12 pieces} & \multirow{3}{*}{\makecell{Pieces above\\\pd\\(\%) $\uparrow$}} \\
\cmidrule(lr){3-8}
& & \multicolumn{4}{c}{Final performance $\uparrow$} & \multicolumn{2}{c}{Early F1 $\uparrow$} & \\
\cmidrule(lr){3-6}\cmidrule(lr){7-8}
Method & Type & F1 & Prec. & Recall & Onset & 64k & 128k & \\
\midrule
\input{results/v/table_single_a}
\end{tabularx}}\\[6pt]
\textbf{(b) Consistency across seeds}\\[2pt]
\usebox{\tabonebox}
\end{table*}
\input{figures/fig_single}

\subsection{Learning Faster and Playing Better}
\label{sec:single}
\para{Faster learning and higher final F1 than DroQ.} Across three seeds on five pieces, \pd reaches mean F1 \res{tx.v.f1} versus \res{tx.droq.f1} for DroQ and finishes higher in \emph{all 15} piece--seed pairs (\cref{fig:single,tab:single}). The full-budget step ratio is $\res{tx.ratio}$ overall and at least $\res{tx.ratio.minseed}$ when averaged geometrically across the five pieces for each seed. All 15 \pd runs finish at or above F1 0.6 and \res{tx.v.end70} finish at or above 0.7, whereas only \res{tx.droq.end60} and \res{tx.droq.end70} DroQ runs do.

\para{Higher recall and first-frame onset hits.} Higher frame F1 accompanies higher recall and onset rate. Compared with DroQ, \pd raises recall from \res{tx.droq.rec} to \res{tx.v.rec} and more than doubles the first-frame onset hit rate, while its precision stays close to DroQ's. 

\para{Comparison with external learning baselines and planners.} Across all 12 ETUDE-12 pieces, \pd outperforms every external trained baseline in mean F1, recall, and onset rate (\cref{tab:single}a). It also outperforms planning with the true simulator, which the learned methods do not use for planning: it scores higher than CEM on \res{a12.cem.wins} of the 12 pieces and higher than predictive sampling on all of them. PPO, TD3, and SAC score substantially lower; on the five pieces of \cref{fig:single}, the full-budget step ratios for \pd are $\res{v0.td3.ratio}$ against TD3 and $\res{v0.sac.ratio}$ against SAC. DroQ and SimbaV2 improve on SAC, yet \pd still scores higher than DroQ on every piece.

\para{The strongest baseline.} CrossQ comes closest, with a mean F1 of \res{a12tx.crossq.f1} on the 12 pieces. It still ends below \pd on \res{a12.crossq.wins} of them, and the gap is larger on the seven additional pieces, \res{a12.crossq.gapadd} on average compared with \res{a12.crossq.gapdev} on the five development pieces. With three seeds on five pieces, \pd finishes higher in \res{tx3.crossq.wins} of the 15 paired runs, and \res{v3.cqloss.onpiece} of the other \res{v3.cqloss.n} are on \res{v3.cqloss.piece}, where CrossQ ends higher with every seed. After 64k steps, \pd already reaches an F1 of \res{tx3.v.k64}, whereas CrossQ reaches \res{tx3.crossq.k64}, and \pd stays ahead on average at every later evaluation. CrossQ also schedules $10.6\times$ as many critic updates as \pd.

\para{Learned models without gradients.} Using a learned model only for search gives lower F1. CEM in \pd's own single-piece world models reaches a mean F1 of \res{a12tx.lmcem.f1} across ETUDE-12 and averages \res{v0.lmcem.ms}\,ms of planning per step on the five development pieces. TD-MPC2, which plans with a latent world model, reaches \res{a12tx.tdmpc.f1}. Under the tested planning budgets, searching over action sequences in a learned model underperforms differentiating through the model from real states.

\para{Action values instead of state values.} A variant, \pd-Q, learns action values and mixes model and $Q$ gradients (\cref{tab:forms}). It also finishes above DroQ in all 15 pairs, with a mean F1 of \res{mix.f1.tx} (\cref{app:mix}). We use the state-value configuration in subsequent experiments because it is simpler and reaches a higher final F1.

\para{Contact-aware world-model learning.} Adding a binary cross-entropy loss at the physical key-activation threshold to the score-independent world model gives \pd-C, a contact-aware variant of \pd with no extra parameters (\cref{tab:single}, indented row). On the 12 ETUDE-12 pieces, \pd-C raises mean precision from \res{a12tx.v.prec} to \res{ct.a12tx.prec} and final F1 from \res{a12tx.v.f1} to \res{ct.a12tx.f1}; on the five development pieces, it cuts false-positive key-frames by \res{c4.fp.drop}\% and lowers the three-seed standard deviation of the five-piece mean from $0.010$ to $0.002$. Early learning is slower, with a $\res{ct.tx.ratio}\times$ step ratio against DroQ versus $\res{tx.ratio}\times$ for base \pd; \cref{app:contact} gives the formulation, convergence curves, and full three-seed comparisons.

\begin{table}[t]
\caption{\textbf{Three ways to learn.} Results cover five development pieces and three seeds. Step ratios use the full DroQ budget. For \pd-Q, the two counts are updates with $H=4$ and $H=0$, respectively. ``Updates'' are actor updates per 256 environment steps after warm-up. Each \pd update differentiates through up to eight model steps; \cref{app:compute} compares run time, and \cref{app:impl} gives full settings.}
\label{tab:forms}
\centering\scriptsize\setlength{\tabcolsep}{2.6pt}
\begin{tabular}{@{}lccccc@{}}
\toprule
Method & Critic & \makecell{Actor\\gradient} & Updates & F1 & \makecell{Step\\ratio} \\
\midrule
DroQ & $Q$, real & $Q$ & 256 & \res{v3.droq.f1} & 1 \\
\pd-Q & $Q$, real & model $+$ $Q$ & 64 $+$ 192 & \res{sp.pd.f1} & \res{sp.pd.ratio} \\
\rowcolor{navy!8}\textbf{\pd} & $V$, real states & model & 24 & \res{v3.v.f1} & \res{v3.ratio} \\
\bottomrule
\end{tabular}
\end{table}

\subsection{What Makes Learning Through a World Model Effective?}
\label{sec:ablation}
\begin{table}[t]
\caption{\textbf{Design analysis.} Final F1 after 768k steps on three development pieces, S23, S2, and P2. \pd uses preparation, $H{=}8$, and a multi-step value target. Each variant changes one design; $\Delta$ is the change in mean F1 from \pd (\cref{app:mechanism}).}
\label{tab:ablation}
\centering\footnotesize\setlength{\tabcolsep}{3.5pt}
\begin{tabular}{@{}llccccc@{}}
\toprule
Design & Setting & S23 & S2 & P2 & Mean & $\Delta$ \\
\midrule
\rowcolor{navy!8}\multicolumn{2}{@{}l}{\textbf{\pd}} & \res{e10.s23} & \res{e10.s2} & \res{e10.p2} & \res{e10.mean} & -- \\
\midrule
Goal & No preparation & \res{nb.noprep.s23} & \res{nb.noprep.s2} & \res{nb.noprep.p2} & \res{nb.noprep.mean} & \res{nb.noprep.diff} \\
\midrule
\multirow{4}{*}{\makecell[l]{Rollout\\length}} & $H{=}1$ & \res{nb.h1.s23} & \res{nb.h1.s2} & \res{nb.h1.p2} & \res{nb.h1.mean} & \res{nb.h1.diff} \\
& $H{=}2$ & \res{nb.h2.s23} & \res{nb.h2.s2} & \res{nb.h2.p2} & \res{nb.h2.mean} & \res{nb.h2.diff} \\
& $H{=}4$ & \res{nb.h4.s23} & \res{nb.h4.s2} & \res{nb.h4.p2} & \res{nb.h4.mean} & \res{nb.h4.diff} \\
& $H{=}16$ & \res{nb.h16.s23} & \res{nb.h16.s2} & \res{nb.h16.p2} & \res{nb.h16.mean} & \res{nb.h16.diff} \\
\midrule
\makecell[l]{Value\\target} & One-step replay & \res{ab.full.s23} & \res{ab.full.s2} & \res{ab.full.p2} & \res{ab.full.mean} & \res{nb.onestep.diff} \\
\bottomrule
\end{tabular}
\end{table}

\para{Preparing idle fingers.} Removing the preparation term from the score-aware goal lowers F1 on all three pieces in \cref{tab:ablation}, reducing mean F1 by $0.047$.

\para{Rollout length.} A one-step rollout lowers F1 on all three pieces, because it sees only the immediate effect of an action and leaves nearly all later guidance to the value function. Beyond one step, four- and eight-step rollouts perform similarly: across three seeds, their mean F1 differs by only \res{nb3.h4.diffabs} (with four steps slightly higher), consistent with our stability analysis (\cref{sec:horizon}), while computation grows with the rollout length. All variants use the same number of updates and the same horizon for the actor and the value target, and use $\min(4,H)$ steps during the first 50 rounds.

\para{Value targets from real states.} Using the one-step target on replayed transitions in place of \pd's value target lowers mean F1 from \res{e10s.mean} to \res{e10s.v} over three seeds. \pd has higher final F1 in \res{e10s.winsn} of the nine piece--seed pairs and higher mean F1 across evaluations in all of them. Both critics use batches of 256 real replay states, the same reward and discount, the same target-network update rule, and 24 updates per round.

\subsection{Extending Experience Across Music}
\label{sec:reuse}
\input{figures/fig_reuse}

\begin{table}[t]
\caption{\textbf{Learning across music.} We report frame F1; each entry is a single training run (\cref{app:protocol}). \pd denotes its multi-piece version (\cref{sec:many}); all online multi-piece policies use 1,638-D observations and pretrain for 3.072M steps, with network sizes and update rates in \cref{app:impl}. Zero-shot rows play pieces without training on them; each reachable-relabeled policy in the held-out row was evaluated once on those ten pieces (\cref{app:data}). Adaptation trains on each of five development pieces excluded from multi-piece training and counts added steps per piece. For distillation, the columns give the algorithm of the 107 piece-specific experts, and students trained offline on their demonstrations (\cref{app:protocol}) play the same five pieces zero-shot. \Cref{app:multi} adds further baselines, multi-seed runs, and \pd-C.}
\label{tab:transfer}
\centering\footnotesize\setlength{\tabcolsep}{3pt}
\begin{tabular}{@{}lccc@{}}
\toprule
Evaluation & DroQ & CrossQ & \textbf{\pd} \\
\midrule
\multicolumn{4}{@{}l}{\emph{Zero-shot}} \\
\quad Val-10, no relabeling & \res{x.val.droq.none} & \res{mb.crossq.val.none} & \textbf{\res{xr.val.v.none}} \\
\quad Val-10, reachable relabeling & \res{x.val.droq.reach} & \res{mb.crossq.val} & \textbf{\res{xr.val.v.reach}} \\
\quad ETUDE-12 & \res{x.e12.droq.reach} & \res{mb.crossq.e12} & \textbf{\res{xr.e12.v.reach}} \\
\quad Ten held-out pieces & \res{e11.droq} & \res{mb.crossq.tnew} & \textbf{\res{xr.tnew}} \\
\midrule
\multicolumn{4}{@{}l}{\emph{Adaptation on five pieces, steps per piece}} \\
\quad 0 & \res{x.d0} & \res{mb.crossq.m0} & \textbf{\res{xr.m0}} \\
\quad 64k & \res{x.d64} & \res{mb.crossq.m64} & \textbf{\res{xr.m64}} \\
\quad 128k & \res{x.d128} & \res{mb.crossq.m128} & \textbf{\res{xr.m128}} \\
\midrule
\multicolumn{4}{@{}l}{\emph{Fine-tuning on the 107 training pieces}} \\
\quad 64k steps per piece & \res{x.ft.droq.f1} & \res{mb.crossq.ft.f1} & \textbf{\res{xr.ft.f1}} \\
\midrule
\multicolumn{4}{@{}l}{\emph{Distillation from 107 piece-specific experts}} \\
\quad Flow matching & \res{x.fmq} & \res{mb.crossq.fm} & \textbf{\res{xr.fm}} \\
\qquad with model correction & -- & -- & \res{xr.fmd} \\
\quad Diffusion policy & \res{x.dpd} & \res{mb.crossq.dp} & \textbf{\res{xr.dp}} \\
\quad Behavior cloning & \res{x.bcd} & \res{mb.crossq.bc} & \textbf{\res{xr.bc}} \\
\bottomrule
\end{tabular}
\end{table}

In this section, \pd denotes the multi-piece version of \cref{sec:many}.

\para{Limited transfer from single-piece policies.} We first play the five development pieces with policies trained on other individual pieces. Across the \res{x.floor.n} policies described in \cref{app:protocol}, each evaluated only on other pieces, the best F1 on each piece lies only between \res{x.floor.lo.tx} and \res{x.floor.hi.tx}.

\para{Playing new pieces without training.} Trained with reachable relabeling, one \pd policy plays the 12 ETUDE-12 pieces without training on any of them, with a mean F1 of \res{xr.e12.v.reach.tx}, compared with \res{x.e12.droq.reach.tx} for DroQ and \res{mbtx.crossq.e12} for CrossQ (\cref{tab:transfer}). Planning through the same learned model at test time raises F1 further on the five development pieces from \res{xr.m0.tx} to \res{xr.plan.tx}, with gains on all five and no further training (\cref{fig:insights}c).

\para{Adapting to a new piece.} Starting from the multi-piece policy, \pd adapts rapidly on each development piece (\cref{fig:reuse}c). After 64k steps per piece, it already scores higher than DroQ and CrossQ do after 128k, on all five pieces. After 128k steps, it reaches \res{xr.m128.tx}, compared with \res{tx.v0} for single-piece \pd trained from scratch for 768k steps, and is higher on four of the five pieces with six times fewer added steps per piece (not counting the shared 3.072M-step pretraining).

\para{Fine-tuning on all training pieces.} We then fine-tune the DroQ, CrossQ, and \pd generalists for 64k steps on each of their 107 training pieces. \pd scores higher than both baselines on \emph{all 107} pieces, with a mean F1 of \res{xr.ft.f1.tx} compared with \res{x.ft.droq.f1.tx} for DroQ and \res{mbtx.crossq.ft.f1} for CrossQ (\cref{tab:transfer,fig:reuse}b). As on individual pieces, the gain comes from recall, \res{xr.ft.rec.tx} versus \res{x.ft.droq.rec.tx} for DroQ and \res{mbtx.crossq.ft.rec} for CrossQ, at lower precision, \res{xr.ft.prec.tx} versus \res{x.ft.droq.prec.tx} and \res{mbtx.crossq.ft.prec}.

\para{Online learning versus distillation.} Earlier generalists for piano distill piece-specific experts. We train students on data from 107 piece-specific \pd experts and test them zero-shot on the five development pieces, where the online multi-piece policy reaches \res{xr.m0.tx}. Flow matching~\citep{lipman2023flow} reaches \res{xr.fm.tx}, rising to \res{xr.fmd.tx} with model-based correction. A diffusion policy~\citep{chi2023diffusion} reaches \res{xr.dp.tx} and behavior cloning reaches \res{xr.bc.tx} (\cref{tab:transfer}). All three students score higher with \pd experts than with DroQ or CrossQ experts. Although CrossQ experts achieve higher mean F1 than DroQ experts on the training pieces, their students score lower across all three distillation methods.

\para{Ten held-out pieces.} Finally, we evaluate each frozen reachable-relabeled generalist once, zero-shot, on ten pieces excluded from all training and model selection (\cref{tab:transfer}). \pd reaches a mean F1 of \res{xr.tnew.f1}, compared with \res{e11.droq.f1} for DroQ and \res{mbtx.crossq.tnew} for CrossQ, and scores higher than both on all \res{xr.tnew.wins} pieces. \Cref{app:multi} reports further baselines, multi-seed runs, and \pd-C.

\section{Theory and Design Principles}
\label{sec:why}
This section analyzes when short rollouts through a learned model yield accurate policy gradients and examines four design choices empirically. We first bound finite-horizon policy-gradient error (\cref{sec:theory}), then connect it to four design principles tested by experiments (\cref{sec:share,sec:horizon,sec:roles,sec:match}). \Cref{app:proofs} states the full assumptions and proofs.

\subsection{Policy-Gradient Error Through a Learned Model}
\label{sec:theory}
Fix a score sequence $c$ and any policy noise. Write $\hat f=f_\psi$ and abbreviate $\pi_\theta(\varphi(s,c))$ as $\pi_\theta(s,c)$. Let $J_{H,c}$ and $\hat J_{H,c}$ denote the pathwise returns inside \cref{eq:direct} under $(f,V)$ and $(\hat f,\hat V)$, respectively, omitting direct action costs. Let $F_h(s)=f(s,\pi_\theta(s,c_h))$ be the closed-loop dynamics and $\hat F_h$ their learned counterpart. The score-independent model error is
\begin{equation}
\label{eq:zeta}
\begin{aligned}
\zeta(s,a)={}&\|\hat f(s,a)-f(s,a)\|+\|\partial_s\hat f-\partial_sf\|\\
&+\|\partial_a\hat f-\partial_af\|,
\end{aligned}
\end{equation}
with derivatives evaluated at $(s,a)$. Let $\hat d_{c,h}$ be the distribution of state--action pairs in model rollouts at step $h$, and let $\kappa_c=\max_{h<H}\|\mathrm{d}\hat d_{c,h}/\mathrm{d}\Dr\|_\infty$ measure how well the state--action marginal $\Dr$ of the replay distribution covers them. Finally, let $\delta_V=\lVert\nabla_s\hat V(\hat s_H,c_H)-\nabla_s V(\hat s_H,c_H)\rVert$.

\begin{theorem}[Task suitability]
\label{thm:main}
Let $0\le\gamma<1$. Start both differentiable rollouts from the same real state independent of $\theta$. Suppose that, in the region containing the true and learned trajectories and the segments between them, both closed-loop systems are $L$-Lipschitz in the state with $L<1$; their parameter derivatives are bounded by $b$; the true closed-loop derivatives, the reward gradient, and the reference terminal-value gradient are Lipschitz in the state; and the policy derivatives and the latter two gradients are bounded. Suppose also that $\kappa_c<\infty$, the rewards are known, and $V$ and $\hat V$ are fixed during differentiation. Then
\begin{equation}
\label{eq:main}
\begin{aligned}
\mathbb E\|\nabla_\theta\hat J_{H,c}-\nabla_\theta J_{H,c}\|\le{}&\underbrace{C\,\kappa_c\,\mathbb E_{\Dr}[\zeta]}_{\substack{\text{shared model error}\\\times\;\text{data coverage}}}\\[-1pt]
&+\underbrace{\gamma^H\tfrac{b}{1-L}\,\mathbb E[\delta_V]}_{\text{terminal value error}},
\end{aligned}
\end{equation}
where gradients are taken pathwise and $C$ depends on $L$, $\gamma$, $b$, and the smoothness constants, but not on $H$ or, if these constants are shared by all scores, on $c$.
\end{theorem}

Each part of the bound reflects a property of piano. \emph{Shared physics} means that $\zeta$ does not depend on the score, so data from every piece can reduce the same error. A new score affects \emph{coverage} through $\kappa_c$ and can also affect terminal error. Finite coverage requires a bounded density ratio for state--action pairs, which noisy replay alone does not guarantee for a deterministic policy. \emph{Structured interaction} motivates the stability condition $L<1$, which keeps errors and sensitivities bounded over long rollouts; without it, they can grow exponentially. \emph{Known, differentiable goals} add no reward-model error. A longer rollout reduces the weight of the terminal value's error, at greater computational cost. The theorem analyzes the $\lambda{=}1$ objective in \cref{eq:direct}; \cref{app:proofs} extends it to $\lambda$-returns, smooth action costs, and reparameterized noise. It applies where contact dynamics are smooth or smoothly approximated, and it treats contraction as a condition, not a proven property of the full hand--key system. The next result motivates this condition for individual keys.

\begin{lemma}[Damped springs contract]
\label{lem:spring}
For $m\ddot q+\beta\dot q+kq=u$ with $m,\beta,k>0$, there is a norm in which, for any positive sampling interval, the distance between any two trajectories with the same input shrinks by a factor below one that depends on the sampling interval.
\end{lemma}

\input{figures/fig_insights}

\subsection{World Models Share Physics Across Music}
\label{sec:share}
\emph{Policies are tied to their goals; physics is not.} As \cref{sec:reuse} shows, policies trained on one piece do poorly on others. Physical predictions transfer: with enough data, training on more pieces improves prediction on other pieces. A controlled study separates the number of pieces from the amount of data (\cref{fig:insights}a and \cref{app:mechanism}). With the total fixed at 39,176 training transitions, the 16-step fingertip error on 16 test pieces falls from \res{e1.n8.t39176.score0.h16}\,mm with 8 training pieces to \res{e1.n32.t39176.score0.h16}\,mm with 32 and \res{e1.n91.t39176.score0.h16}\,mm with 91. The order is the same for all three seeds, and the one-step error falls from \res{e1.n8.t39176.score0.h1} to \res{e1.n91.t39176.score0.h1}\,mm. More data helps further: all 445,627 transitions from 91 pieces give \res{e1.n91.t445627.score0.h16}\,mm. Adding the 968-D key goals as input has mixed effects on the 16-step fingertip error: it is \res{e1.n8.t39176.score1.h16}\,mm with them and \res{e1.n8.t39176.score0.h16}\,mm without them for 8 pieces, and \res{e1.n91.t445627.score1.h16} and \res{e1.n91.t445627.score0.h16}\,mm for 91. This is consistent with physics that does not depend on the score.

\para{Relabeling helps model-free learning too.} \Cref{tab:transfer} and \cref{fig:reuse}a compare original and reachable scores. Relabeling raises Val-10 F1 $\res{x.relabel.fold.droq}$-fold for DroQ (from \res{x.val.droq.none.tx} to \res{x.val.droq.reach.tx}), $\res{mb.crossq.relabel.fold}$-fold for CrossQ (from \res{mbtx.crossq.val.none} to \res{mbtx.crossq.val}), and $\res{xr.relabel.fold}$-fold for \pd (from \res{xr.val.v.none.tx} to \res{xr.val.v.reach.tx}). Even without relabeling, \pd reaches \res{xr.val.v.none.tx}, exceeding both relabeled baselines. A world model builds score-independent physics directly into its structure; relabeling can help a model-free learner find the same invariance across goals. A simple setting makes this link exact.

\begin{theorem}[Model learning and relabeling]
\label{thm:relabel}
Let $x=(s,a)$ be a feature vector, and let $Y=XB+E$ be one-step outcomes for $N$ transitions. The design matrix $X$ has full column rank, and conditional on $X$ and the score assignments, the rows of $E$ are independent with mean zero and covariance $\Sigma$. For score $c$, let the reward be $w_c^\top y$. (i)~Least-squares model learning followed by this known reward gives exactly the same action gradient as relabeling all transitions with $c$ and regressing their rewards. (ii)~Suppose only $n_c$ transitions with score $c$ are used. If their normalized Gram matrix matches that of the full data, the action-gradient mean squared error is $N/n_c$ times that of the full-data estimator, and the root-mean-square error is $\sqrt{N/n_c}$ times as large.
\end{theorem}

In this setting, relabeling \emph{all} data recovers the same action gradient for the chosen score. Over multiple steps, a world model can also compose the same dynamics with a new goal and optimize the resulting sequence of actions. \textbf{Principle 1.} \emph{Share physics across goals. To learn new music, broaden the coverage of physical experience rather than learning new dynamics for each piece.}

\subsection{Stability Sets How Far Gradients Need to Look}
\label{sec:horizon}
\emph{How long a rollout needs to be depends on how long physical effects last.} Let $e_h=\lVert\hat s_h-s_h\rVert$ denote the state error at step $h$. If one-step prediction errors are comparable and the closed-loop error contracts by a factor $L$ per step, the state-error recursion in the proof of \cref{thm:main} gives
\begin{equation}
\label{eq:growth}
e_H\lesssim e_1\,\frac{1-L^H}{1-L},
\end{equation}
which levels off instead of growing in proportion to $H$. Measured errors also grow slowly (\cref{fig:insights}b). We measured ten error curves: six model configurations on ten test pieces excluded from model training, rollouts of an earlier multi-piece model under three types of score, and single-piece models tested on other pieces. Across them, fingertip error at the last step is $1.5$--$3.4$ times its one-step value at horizons of 8 or 16 steps. For the six configurations, fitting \cref{eq:growth} with $e_1$ fixed to its measured value gives $L=0.65$--$0.67$, with a maximum relative error of 8--11\%. Larger models reduce one-step error from 10.1 to 8.3\,mm, but barely change $L$: \emph{capacity mainly determines the accuracy of each step, while the rate of error growth changes little}.

We use these open-loop error fits as a rough proxy for how quickly the effects of an action fade. For the six model configurations and the single-piece models, fitted $L$ lies between \res{th.L.lo} and \res{th.L.hi}; at 50\,ms per step, the effective geometric horizon $50\,\mathrm{ms}/(1-L)$ is about \res{th.mem}\,ms. If direct effects on later rewards decay as $(\gamma L)^h$, then $H$ steps cover a fraction $1-(\gamma L)^H$ of their discounted sum. At $\gamma{=}0.97$, one step covers only \res{th.cov1}\%, two steps \res{th.cov2}\%, four steps \res{th.cov4}\%, and \pd's eight steps \res{th.cov8}\%. Measured F1 follows the same pattern (\cref{tab:ablation}): it rises steeply from one step to two, and longer rollouts add computation without a clear further gain. Perturbing 160 real states in the simulator directly tests closed-loop stability over 16 steps on the final single-piece \pd policies (\cref{app:mechanism}, \cref{tab:e2}), excluding perturbations that deepen a contact penetration by more than 5\,mm (\res{e2.excl.large}\% at $4\times$, where retaining all trajectories still yields median ratios below one). Across a $16\times$ range of initial perturbations, from $0.25\times$ to $4\times$ the world model's coordinate-wise median one-step error, the retained near-press trajectories under policy feedback have similar median distances at step 16, namely \res{e2.near.small.pol.d16}, \res{e2.near.model.pol.d16}, and \res{e2.near.large.pol.d16} for the three sizes. Comparing median distance at step 16 to step 1 (see \cref{tab:e2} for per-trajectory ratios to step 0), the median grows only $\res{e2.near.model.pol.d16d1}$--$\res{e2.far.model.pol.d16d1}\times$ at the $1\times$ model-error scale and shrinks to $\res{e2.near.large.pol.d16d1}\times$ near key presses and $\res{e2.far.large.pol.d16d1}\times$ farther from them at $4\times$. By step 16, policy feedback yields smaller median error than replaying recorded actions at every perturbation size. Errors thus settle near a common level, with small perturbations growing toward it and large ones shrinking, which indicates bounded closed-loop error rather than strict contraction. \textbf{Principle 2.} \emph{Choose the rollout to cover the time over which actions affect the state, and let the value estimate what follows. Spend model capacity on accurate individual steps, especially near contact.}

\subsection{Use the Model from Real States, for Actions and Values}
\label{sec:roles}
 Each \pd actor update differentiates through several steps of learned physics, while a $Q$-gradient update relies on what the critic has learned. Each \pd run makes 71.9k actor updates; each corresponding DroQ run makes 759.8k, $10.6\times$ as many. \pd still reaches a higher final F1. DroQ also makes about $10.6\times$ as many critic updates as \pd. Derivative-free Learned-Model CEM in \pd's own single-piece world models reaches \res{tx.v0.lmcem} on the five development pieces (\cref{tab:etude}).

 On the five development pieces, which multi-piece training excludes, planning from real states through the multi-piece world model raises the zero-shot F1 of the multi-piece policy from \res{xr.m0.tx} to \res{xr.plan.tx}, with gains on all five pieces and no further training (\cref{fig:insights}c). Value targets need more care, because bootstrapping can amplify model errors. In \cref{sec:ablation}, model-based targets from real states yield higher mean final F1 than one-step replay targets. The following result bounds fixed-point error for a mixture of real and modeled one-step Bellman updates.

\begin{theorem}[Error from imagined values]
\label{thm:imagined}
For a fixed policy $\pi$ and $0\le\gamma<1$, let $\mathcal T$ and $\hat{\mathcal T}$ be its Bellman operators under the real and learned dynamics, with bounded rewards. Let $V_\rho$ be the fixed point of $(1-\rho)\mathcal T+\rho\hat{\mathcal T}$, where $\rho\in[0,1]$ is the share of imagined targets. Then
\[
\|V_\rho-V^\pi\|_\infty\le\frac{\rho}{1-\gamma}\,\big\|\hat{\mathcal T}V^\pi-\mathcal TV^\pi\big\|_\infty .
\]
The same bound holds for action values.
\end{theorem}

For $\rho=1$, the bound multiplies the one-step Bellman residual by $1/(1-\gamma)$, approximately 5, 33, and 100 for $\gamma=0.80$, 0.97, and 0.99, respectively. The actor, in contrast, uses the model for only $H$ steps, and stable dynamics keep its accumulated error bounded (\cref{thm:main}). One-step replay targets avoid this model error but carry the action mismatch of \cref{prop:replay}, analyzed next. Anchoring $V$ on real states while forming its target from a short rollout of the current policy trades short-horizon model error against replay action mismatch, improving mean F1 in the three-piece comparison. \textbf{Principle 3.} \emph{Use the model within its reliable range, a few steps from real states, both to improve actions and to form value targets that follow the current policy.}

\subsection{Transitions Can Change Goals; Actions and Values Must Match}
\label{sec:match}
\emph{Relabeling keeps what happened, but changes whether the action was a good choice.} The transition $(s,a,s')$ remains true under a new score $\tilde c$, but $a$ was chosen for another goal. This matters for state values, whose targets assume that actions come from the current policy.

\begin{proposition}[Replay bias and matched values]
\label{prop:replay}
Let $\beta(a\mid s,\tilde c)$ be the replay action distribution after relabeling, $P^\beta$ the transition matrix on state--context pairs under $\beta$, and $\tilde c'$ the next context. Write $A^\pi=Q^\pi-V^\pi$. If relabeling preserves the real next-state distribution given $(s,a)$ and recomputes the reward, context, and termination, then bootstrapping from $V^\pi$ gives a one-step state-value bias of
\begin{multline*}
\mathbb E_{a\sim\beta,\,s'\sim P(\cdot\mid s,a)}\big[r+\gamma V^\pi(s',\tilde c')\big]-V^\pi(s,\tilde c)\\
=\mathbb E_{a\sim\beta}\big[A^\pi(s,a,\tilde c)\big],
\end{multline*}
where $V^\pi$ is zero after termination. In a finite discounted Markov decision process (MDP) with $\gamma<1$, repeatedly applying the replay Bellman operator converges to $V^\beta$, with
\[
V^\beta-V^\pi=(I-\gamma P^\beta)^{-1}\,\mathbb E_{a\sim\beta}[A^\pi].
\]
For the same replayed action, $\mathbb E[r+\gamma V^\pi(s',\tilde c')\mid s,a,\tilde c]=Q^\pi(s,a,\tilde c)$.
\end{proposition}

For one piece, replay actions share the score but can still differ from current-policy actions. Changing the score can make an old action a poor choice and increase the bias. An action value avoids this first-step mismatch because it evaluates the replayed action itself. A state value can instead use actions from the current policy, at the cost of relying on the model for their outcomes. The following comparison summarizes these trade-offs.

\begin{center}
\footnotesize\setlength{\tabcolsep}{3.5pt}
\begin{tabular}{@{}lll@{}}
\toprule
Value learning & Main error & Best suited to \\
\midrule
$V$, imagined current policy & model error & accurate models \\
$V$, recent real replay & older policies & one goal \\
$Q$, real replay & action-value error & relabeled goals \\
\bottomrule
\end{tabular}
\end{center}

To test this analysis, we compare, under a new score, model-predicted one-step value targets for the action the policy chooses for that score and for the action it chose for the old score, on the same states (\cref{app:development}). After 3.072M steps with one-step replay targets, the multi-piece policy trained with relabeling gives new-score actions targets higher by \res{xr.vgap.old3072.reach.hold}--\res{xr.vgap.old3072.reach.change}, and the next-state value accounts for \res{xr.vgap.old3072.reach.change.boot}\% of this gap; without relabeling, the gap is \res{xr.vgap.old3072.base.change}--\res{xr.vgap.old3072.base.hold}. With \pd's targets and otherwise the same training, the gap falls to \res{xr.vgap.reach.hold}--\res{xr.vgap.reach.change} with relabeling and \res{xr.vgap.base.change}--\res{xr.vgap.base.hold} without.

The new goal must also be physically reachable. \Cref{fig:insights}d compares eight-step rollouts from the same starting states on Val-10. Relative to the original score, switching to an arbitrary training score raises fingertip error on seven pieces, by a mean factor of \res{xr.tip.other}, while a reachable synthetic score lowers it on nine, to a mean factor of \res{xr.tip.near}. In a separate reachability diagnostic, the median maximum lateral distance was 173\,mm for unfiltered random scores and 33\,mm for scores passing the 60\,mm test. \textbf{Principle 4.} \emph{Reuse physical experience for new goals, but choose reachable goals and make sure the value matches the action it evaluates.}

\para{From principles to design.} Together, these results connect \pd's design choices to the structure of the task. Shared physics enables cross-piece prediction, bounded short-horizon error makes model gradients informative, and differentiable goals link predicted states directly to actions. Short rollouts from real states therefore guide both the actor and its value targets, while reachable relabeling keeps actions, goals, and values aligned across scores.

\section{Conclusion}
\label{sec:conclusion}
We introduced \pd, a differentiable world-model RL method for bimanual piano playing that separates score-independent hand--key dynamics from score-conditioned rewards. By pairing score-aware finger preparation with short differentiable rollouts and state values learned at real states, \pd matches DroQ's final F1 in $\res{tx.ratio}\times$ fewer environment steps on the five development pieces, uses $10.6\times$ fewer actor updates, and outperforms every external baseline across ETUDE-12 (mean F1 \res{a12tx.v.f1}, rising to \res{ct.a12tx.f1} with its contact-aware variant \pd-C). Sharing one dynamics model across scores with reachable relabeling further yields a multi-piece policy that plays ten held-out pieces zero-shot (\res{xr.tnew.f1} F1) and adapts to unseen development pieces in 128k added steps per piece. More broadly, separating shared physical dynamics from changing goals offers a sample-efficient path for contact-rich dexterous manipulation tasks where rewards are known and differentiable.

\para{Limitations and future work.} We study simulated piano with full state access; our main experiments use human-annotated fingerings, while \cref{app:fingering} evaluates automatic fingerings and pitch-only goals. Our focus is sample efficiency; model rollouts make each update more expensive. Further directions include visual input, expressive playing beyond correct notes and timing, and real-world robot hands.

\bibliography{references}
\bibliographystyle{icml2027}

\newpage
\appendix
\makeatletter\setlength{\@fptop}{0pt}\setlength{\@fpsep}{18pt}\makeatother %
\crefalias{section}{appendix}
\crefalias{subsection}{appendix}
\onecolumn
\input{appendix}

\end{document}

%% file: results/results.tex
\input{results/single_piece}

%% file: results/single_piece.tex
\setres{pp.fs1.droq}{.551$\pm$.036}
\setres{pp.fs1.pd}{.708$\pm$.020}
\setres{pp.fs1.ratio}{4.16}
\setres{pp.fs1.strict}{4.16}
\setres{pp.kr8.droq}{.714$\pm$.044}
\setres{pp.kr8.pd}{.775$\pm$.011}
\setres{pp.kr8.ratio}{1.97}
\setres{pp.kr8.strict}{1.84}
\setres{pp.p2.droq}{.516$\pm$.016}
\setres{pp.p2.pd}{.701$\pm$.013}
\setres{pp.p2.ratio}{5.24}
\setres{pp.p2.strict}{5.06}
\setres{pp.s2.droq}{.608$\pm$.012}
\setres{pp.s2.pd}{.701$\pm$.026}
\setres{pp.s2.ratio}{4.00}
\setres{pp.s2.strict}{3.51}
\setres{pp.s23.droq}{.528$\pm$.010}
\setres{pp.s23.pd}{.636$\pm$.027}
\setres{pp.s23.ratio}{4.58}
\setres{pp.s23.strict}{4.58}
\setres{run.fs1.0.d50}{576}
\setres{run.fs1.0.d60}{{$>$768}}
\setres{run.fs1.0.d70}{{$>$768}}
\setres{run.fs1.0.diff}{$+$.148}
\setres{run.fs1.0.droq}{.556}
\setres{run.fs1.0.full}{4.00}
\setres{run.fs1.0.mdroq}{768}
\setres{run.fs1.0.mpd}{192}
\setres{run.fs1.0.p50}{192}
\setres{run.fs1.0.p60}{256}
\setres{run.fs1.0.p70}{384}
\setres{run.fs1.0.pd}{.704}
\setres{run.fs1.0.strict}{4.00}
\setres{run.fs1.1.d50}{768}
\setres{run.fs1.1.d60}{{$>$768}}
\setres{run.fs1.1.d70}{{$>$768}}
\setres{run.fs1.1.diff}{$+$.216}
\setres{run.fs1.1.droq}{.513}
\setres{run.fs1.1.full}{6.00}
\setres{run.fs1.1.mdroq}{768}
\setres{run.fs1.1.mpd}{128}
\setres{run.fs1.1.p50}{128}
\setres{run.fs1.1.p60}{192}
\setres{run.fs1.1.p70}{320}
\setres{run.fs1.1.pd}{.729}
\setres{run.fs1.1.strict}{6.00}
\setres{run.fs1.2.d50}{576}
\setres{run.fs1.2.d60}{{$>$768}}
\setres{run.fs1.2.d70}{{$>$768}}
\setres{run.fs1.2.diff}{$+$.106}
\setres{run.fs1.2.droq}{.584}
\setres{run.fs1.2.full}{3.00}
\setres{run.fs1.2.mdroq}{768}
\setres{run.fs1.2.mpd}{256}
\setres{run.fs1.2.p50}{192}
\setres{run.fs1.2.p60}{256}
\setres{run.fs1.2.p70}{384}
\setres{run.fs1.2.pd}{.690}
\setres{run.fs1.2.strict}{3.00}
\setres{run.kr8.0.d50}{192}
\setres{run.kr8.0.d60}{384}
\setres{run.kr8.0.d70}{{$>$768}}
\setres{run.kr8.0.diff}{$+$.083}
\setres{run.kr8.0.droq}{.682}
\setres{run.kr8.0.full}{2.40}
\setres{run.kr8.0.mdroq}{691.2}
\setres{run.kr8.0.mpd}{320}
\setres{run.kr8.0.p50}{128}
\setres{run.kr8.0.p60}{256}
\setres{run.kr8.0.p70}{448}
\setres{run.kr8.0.pd}{.765}
\setres{run.kr8.0.strict}{2.16}
\setres{run.kr8.1.d50}{320}
\setres{run.kr8.1.d60}{512}
\setres{run.kr8.1.d70}{691.2}
\setres{run.kr8.1.diff}{$+$.091}
\setres{run.kr8.1.droq}{.696}
\setres{run.kr8.1.full}{2.40}
\setres{run.kr8.1.mdroq}{691.2}
\setres{run.kr8.1.mpd}{320}
\setres{run.kr8.1.p50}{192}
\setres{run.kr8.1.p60}{256}
\setres{run.kr8.1.p70}{448}
\setres{run.kr8.1.pd}{.787}
\setres{run.kr8.1.strict}{2.16}
\setres{run.kr8.2.d50}{128}
\setres{run.kr8.2.d60}{256}
\setres{run.kr8.2.d70}{512}
\setres{run.kr8.2.diff}{$+$.008}
\setres{run.kr8.2.droq}{.765}
\setres{run.kr8.2.full}{1.33}
\setres{run.kr8.2.mdroq}{768}
\setres{run.kr8.2.mpd}{576}
\setres{run.kr8.2.p50}{128}
\setres{run.kr8.2.p60}{192}
\setres{run.kr8.2.p70}{320}
\setres{run.kr8.2.pd}{.772}
\setres{run.kr8.2.strict}{1.33}
\setres{run.p2.0.d50}{691.2}
\setres{run.p2.0.d60}{{$>$768}}
\setres{run.p2.0.d70}{{$>$768}}
\setres{run.p2.0.diff}{$+$.210}
\setres{run.p2.0.droq}{.502}
\setres{run.p2.0.full}{6.00}
\setres{run.p2.0.mdroq}{691.2}
\setres{run.p2.0.mpd}{128}
\setres{run.p2.0.p50}{128}
\setres{run.p2.0.p60}{192}
\setres{run.p2.0.p70}{256}
\setres{run.p2.0.pd}{.711}
\setres{run.p2.0.strict}{5.40}
\setres{run.p2.1.d50}{691.2}
\setres{run.p2.1.d60}{{$>$768}}
\setres{run.p2.1.d70}{{$>$768}}
\setres{run.p2.1.diff}{$+$.174}
\setres{run.p2.1.droq}{.513}
\setres{run.p2.1.full}{6.00}
\setres{run.p2.1.mdroq}{768}
\setres{run.p2.1.mpd}{128}
\setres{run.p2.1.p50}{128}
\setres{run.p2.1.p60}{192}
\setres{run.p2.1.p70}{320}
\setres{run.p2.1.pd}{.687}
\setres{run.p2.1.strict}{6.00}
\setres{run.p2.2.d50}{576}
\setres{run.p2.2.d60}{{$>$768}}
\setres{run.p2.2.d70}{{$>$768}}
\setres{run.p2.2.diff}{$+$.172}
\setres{run.p2.2.droq}{.534}
\setres{run.p2.2.full}{4.00}
\setres{run.p2.2.mdroq}{768}
\setres{run.p2.2.mpd}{192}
\setres{run.p2.2.p50}{192}
\setres{run.p2.2.p60}{192}
\setres{run.p2.2.p70}{384}
\setres{run.p2.2.pd}{.706}
\setres{run.p2.2.strict}{4.00}
\setres{run.s2.0.d50}{384}
\setres{run.s2.0.d60}{691.2}
\setres{run.s2.0.d70}{{$>$768}}
\setres{run.s2.0.diff}{$+$.128}
\setres{run.s2.0.droq}{.602}
\setres{run.s2.0.full}{4.00}
\setres{run.s2.0.mdroq}{691.2}
\setres{run.s2.0.mpd}{192}
\setres{run.s2.0.p50}{128}
\setres{run.s2.0.p60}{192}
\setres{run.s2.0.p70}{320}
\setres{run.s2.0.pd}{.729}
\setres{run.s2.0.strict}{3.60}
\setres{run.s2.1.d50}{384}
\setres{run.s2.1.d60}{576}
\setres{run.s2.1.d70}{{$>$768}}
\setres{run.s2.1.diff}{$+$.094}
\setres{run.s2.1.droq}{.600}
\setres{run.s2.1.full}{4.00}
\setres{run.s2.1.mdroq}{576}
\setres{run.s2.1.mpd}{192}
\setres{run.s2.1.p50}{128}
\setres{run.s2.1.p60}{192}
\setres{run.s2.1.p70}{384}
\setres{run.s2.1.pd}{.694}
\setres{run.s2.1.strict}{3.00}
\setres{run.s2.2.d50}{448}
\setres{run.s2.2.d60}{768}
\setres{run.s2.2.d70}{{$>$768}}
\setres{run.s2.2.diff}{$+$.058}
\setres{run.s2.2.droq}{.622}
\setres{run.s2.2.full}{4.00}
\setres{run.s2.2.mdroq}{768}
\setres{run.s2.2.mpd}{192}
\setres{run.s2.2.p50}{128}
\setres{run.s2.2.p60}{192}
\setres{run.s2.2.p70}{256}
\setres{run.s2.2.pd}{.680}
\setres{run.s2.2.strict}{4.00}
\setres{run.s23.0.d50}{614.4}
\setres{run.s23.0.d60}{{$>$768}}
\setres{run.s23.0.d70}{{$>$768}}
\setres{run.s23.0.diff}{$+$.096}
\setres{run.s23.0.droq}{.521}
\setres{run.s23.0.full}{4.00}
\setres{run.s23.0.mdroq}{768}
\setres{run.s23.0.mpd}{192}
\setres{run.s23.0.p50}{192}
\setres{run.s23.0.p60}{256}
\setres{run.s23.0.p70}{{$>$768}}
\setres{run.s23.0.pd}{.617}
\setres{run.s23.0.strict}{4.00}
\setres{run.s23.1.d50}{384}
\setres{run.s23.1.d60}{{$>$768}}
\setres{run.s23.1.d70}{{$>$768}}
\setres{run.s23.1.diff}{$+$.085}
\setres{run.s23.1.droq}{.539}
\setres{run.s23.1.full}{4.00}
\setres{run.s23.1.mdroq}{768}
\setres{run.s23.1.mpd}{192}
\setres{run.s23.1.p50}{192}
\setres{run.s23.1.p60}{256}
\setres{run.s23.1.p70}{{$>$768}}
\setres{run.s23.1.pd}{.624}
\setres{run.s23.1.strict}{4.00}
\setres{run.s23.2.d50}{614.4}
\setres{run.s23.2.d60}{{$>$768}}
\setres{run.s23.2.d70}{{$>$768}}
\setres{run.s23.2.diff}{$+$.143}
\setres{run.s23.2.droq}{.524}
\setres{run.s23.2.full}{6.00}
\setres{run.s23.2.mdroq}{768}
\setres{run.s23.2.mpd}{128}
\setres{run.s23.2.p50}{128}
\setres{run.s23.2.p60}{256}
\setres{run.s23.2.p70}{{$>$768}}
\setres{run.s23.2.pd}{.667}
\setres{run.s23.2.strict}{6.00}
\setres{sp.droq.false}{15.4$\pm$1.0}
\setres{sp.droq.onset}{.265$\pm$.014}
\setres{sp.droq.prec}{.897$\pm$.010}
\setres{sp.droq.rec}{.458$\pm$.021}
\setres{sp.pd.f1}{.704$\pm$.001}
\setres{sp.pd.false}{14.2$\pm$1.0}
\setres{sp.pd.onset}{.387$\pm$.008}
\setres{sp.pd.prec}{.925$\pm$.004}
\setres{sp.pd.ratio}{3.80}
\setres{sp.pd.rec}{.590$\pm$.000}
\setres{ss.0.diff}{$+$.133}
\setres{ss.0.droq}{.572}
\setres{ss.0.pd}{.706}
\setres{ss.0.ratio}{3.92}
\setres{ss.1.diff}{$+$.132}
\setres{ss.1.droq}{.572}
\setres{ss.1.pd}{.704}
\setres{ss.1.ratio}{4.25}
\setres{ss.2.diff}{$+$.097}
\setres{ss.2.droq}{.606}
\setres{ss.2.pd}{.703}
\setres{ss.2.ratio}{3.29}
\setres{ss.all.diff}{$+$.121$\pm$.020}
\setres{ss.all.droq}{.583$\pm$.019}
\setres{ss.all.pd}{.704$\pm$.001}
\setres{ss.all.ratio}{3.80}

%% file: results/v/keys.tex
\setres{a12.cem.wins}{11}
\setres{a12.crossq.gapadd}{0.085}
\setres{a12.crossq.gapdev}{0.028}
\setres{a12.crossq.wins}{10}
\setres{a12tx.cem.f1}{0.699}
\setres{a12tx.crossq.f1}{0.724}
\setres{a12tx.droq.f1}{0.561}
\setres{a12tx.droq.k64}{0.122}
\setres{a12tx.droq.onset}{0.239}
\setres{a12tx.droq.prec}{0.876}
\setres{a12tx.droq.rec}{0.417}
\setres{a12tx.lmcem.f1}{0.307}
\setres{a12tx.tdmpc.f1}{0.175}
\setres{a12tx.v.f1}{0.785}
\setres{a12tx.v.k64}{0.522}
\setres{a12tx.v.onset}{0.567}
\setres{a12tx.v.prec}{0.873}
\setres{a12tx.v.rec}{0.710}
\setres{a7tx.cem.f1}{0.724}
\setres{a7tx.lmcem.f1}{0.331}
\setres{a7tx.ppo.f1}{0.075}
\setres{a7tx.ps.f1}{0.501}
\setres{ab.full.mean}{.697}
\setres{ab.full.p2}{.690}
\setres{ab.full.s2}{.670}
\setres{ab.full.s23}{.732}
\setres{c4.ct.fp}{164}
\setres{c4.ct.fprate}{17.1}
\setres{c4.ct.hitrate}{95.5}
\setres{c4.fp.drop}{73.5}
\setres{c4.fp.mult}{3.8}
\setres{c4.v.adjshare}{68.7}
\setres{c4.v.fp}{620}
\setres{c4.v.fpmiss}{95.2}
\setres{c4.v.fprate}{4.8}
\setres{c4.v.hitrate}{91.1}
\setres{cmp.new.run}{2.93}
\setres{ct.a12s3.f1wins}{32/36}
\setres{ct.a12s3tx.ct.f1}{0.816}
\setres{ct.a12s3tx.ct.prec}{0.960}
\setres{ct.a12s3tx.v.f1}{0.784}
\setres{ct.a12s3tx.v.prec}{0.872}
\setres{ct.a12tx.f1}{0.818}
\setres{ct.a12tx.prec}{0.960}
\setres{ct.e9.ratio}{4.6}
\setres{ct.fig5.k64x}{4.4}
\setres{ct.prec192.ct}{0.902}
\setres{ct.rec64.ct}{0.224}
\setres{ct.rec64.v}{0.408}
\setres{ct.tp.cq50}{2.7}
\setres{ct.tp.dq50}{7.2}
\setres{ct.tp.k50.v}{76}
\setres{ct.tp.k75.ct}{512}
\setres{ct.tp.k75.v}{568}
\setres{ct.tp.k80.ct}{759}
\setres{ct.tp.v50y}{76.2}
\setres{ct.tx.ratio}{2.9}
\setres{ct.tx.rec}{0.719}
\setres{ct.v3.any60}{15/15}
\setres{ct.v3.any70}{15/15}
\setres{ct.v3.f1}{.811$\pm$.002}
\setres{ct.v3.k128}{.442$\pm$.006}
\setres{ct.v3.k64}{.324$\pm$.009}
\setres{ct.v3.onset}{.610$\pm$.007}
\setres{ct.v3.prec}{.967$\pm$.002}
\setres{ct.v3.rec}{.719$\pm$.004}
\setres{ct.xr.bc}{.135}
\setres{ct.xr.dp}{.296}
\setres{ct.xr.fm}{.363}
\setres{ct.xr.fmd}{.385}
\setres{ct.xr.ft.f1}{.761}
\setres{ct.xr.ft.prec}{.947}
\setres{ct.xr.ft.prec.tx}{0.947}
\setres{ct.xr.ft.precwins}{107}
\setres{ct.xr.m0}{.490}
\setres{ct.xr.m128}{.795}
\setres{ct.xr.m128.prec}{.967}
\setres{ct.xr.m128.prec.tx}{0.967}
\setres{ct.xr.m128.tx}{0.795}
\setres{ct.xr.m64}{.760}
\setres{ct.xr.plan}{.599}
\setres{ct.xr.plan.tx}{0.599}
\setres{ct.xr.practice}{.527}
\setres{ct.xr.practice.tx}{0.527}
\setres{ct.xr.val.none}{.374}
\setres{ct.xr3.e12.f1}{.562$\pm$.004}
\setres{ct.xr3.tnew.f1}{.496$\pm$.005}
\setres{ct.xr3.tnew.prec}{.767$\pm$.004}
\setres{ct.xr3.val.f1}{.502$\pm$.004}
\setres{ct.xr3tx.e12.f1}{0.562}
\setres{ct.xr3tx.tnew.f1}{0.496}
\setres{ct.xr3tx.tnew.prec}{0.767}
\setres{ct.xr3tx.val.k192}{0.319}
\setres{ct.xr3tx.val.k768}{0.390}
\setres{e1.n1.t4897.score0.h1}{25.9}
\setres{e1.n1.t4897.score0.h16}{155.2}
\setres{e1.n32.t39176.score0.h16}{43.6}
\setres{e1.n8.t39176.score0.h1}{12.3}
\setres{e1.n8.t39176.score0.h16}{57.0}
\setres{e1.n8.t39176.score1.h16}{57.9}
\setres{e1.n91.t39176.score0.h1}{9.6}
\setres{e1.n91.t39176.score0.h16}{37.8}
\setres{e1.n91.t445627.score0.h16}{28.8}
\setres{e1.n91.t445627.score1.h16}{27.9}
\setres{e1.n91.t4897.score0.h1}{20.9}
\setres{e1.n91.t4897.score0.h16}{194.8}
\setres{e10.mean}{.742}
\setres{e10.p2}{.740}
\setres{e10.s2}{.699}
\setres{e10.s23}{.787}
\setres{e10s.mean}{.755$\pm$.012}
\setres{e10s.v}{.725$\pm$.025}
\setres{e10s.winsn}{8}
\setres{e11.droq}{.270}
\setres{e11.droq.f1}{0.270}
\setres{e11.droq.work}{0.273}
\setres{e12.mean}{.680}
\setres{e12.newdiffabs}{0.062}
\setres{e2.excl.large}{61.6}
\setres{e2.excl.model}{2.0}
\setres{e2.excl.small}{0.0}
\setres{e2.far.large.all.pol.r16}{0.73}
\setres{e2.far.large.pol.d16d1}{0.8}
\setres{e2.far.large.pol.r16}{0.79}
\setres{e2.far.model.pol.d16d1}{2.0}
\setres{e2.far.model.pol.r16}{2.63}
\setres{e2.near.large.all.pol.r16}{0.89}
\setres{e2.near.large.pol.d16}{0.084}
\setres{e2.near.large.pol.d16d1}{0.8}
\setres{e2.near.large.pol.r16}{0.84}
\setres{e2.near.model.pol.d16}{0.081}
\setres{e2.near.model.pol.d16d1}{1.6}
\setres{e2.near.model.pol.r16}{3.07}
\setres{e2.near.small.pol.d16}{0.082}
\setres{e9.diff.tx}{0.243}
\setres{e9.droq.all.tx}{0.561}
\setres{e9.droq.onset}{0.227}
\setres{e9.droq.prec}{0.864}
\setres{e9.droq.rec}{0.400}
\setres{e9.droq.seven.tx}{0.554}
\setres{e9.n64}{4}
\setres{e9.onset.mult}{2.5}
\setres{e9.ratio}{7.6}
\setres{e9.strict}{7.5}
\setres{e9.v.all.tx}{0.785}
\setres{e9.v.onset}{0.572}
\setres{e9.v.prec}{0.872}
\setres{e9.v.rec}{0.721}
\setres{e9.v.seven.tx}{0.796}
\setres{fig5.k64x}{6.6}
\setres{mb.crossq.bc}{.091}
\setres{mb.crossq.bc.e7}{.167}
\setres{mb.crossq.dp}{.108}
\setres{mb.crossq.dp.e7}{.175}
\setres{mb.crossq.e12}{.388}
\setres{mb.crossq.fm}{.168}
\setres{mb.crossq.fm.e7}{.293}
\setres{mb.crossq.ft.f1}{.547}
\setres{mb.crossq.ft.prec}{.970}
\setres{mb.crossq.m0}{.321}
\setres{mb.crossq.m128}{.635}
\setres{mb.crossq.m128.prec}{.987}
\setres{mb.crossq.m64}{.511}
\setres{mb.crossq.relabel.fold}{5.4}
\setres{mb.crossq.tnew}{.362}
\setres{mb.crossq.tnew.prec}{.834}
\setres{mb.crossq.val}{.383}
\setres{mb.crossq.val.none}{.070}
\setres{mb.simba.e12}{.214}
\setres{mb.simba.m0}{.154}
\setres{mb.simba.m128}{.355}
\setres{mb.simba.m128.prec}{.809}
\setres{mb.simba.m64}{.285}
\setres{mb.simba.tnew}{.161}
\setres{mb.simba.tnew.prec}{.698}
\setres{mb.simba.val}{.215}
\setres{mb.tdmpc.e12}{.426}
\setres{mb.tdmpc.m0}{.378}
\setres{mb.tdmpc.m128}{.358}
\setres{mb.tdmpc.m128.prec}{.766}
\setres{mb.tdmpc.m64}{.317}
\setres{mb.tdmpc.tnew}{.404}
\setres{mb.tdmpc.tnew.prec}{.723}
\setres{mb.tdmpc.val}{.381}
\setres{mb3.droq.e12}{.319$\pm$.010}
\setres{mb3.droq.tnew}{.273$\pm$.005}
\setres{mb3.droq.tnew.prec}{.729$\pm$.015}
\setres{mb3.droq.val}{.308$\pm$.006}
\setres{mb3tx.droq.tnew}{0.273}
\setres{mb4.tdmpc.joint.m0}{0.3795}
\setres{mb4.tdmpc.joint.m128}{0.4502}
\setres{mb4.tdmpc.joint.m128.prec}{0.7995}
\setres{mb4.tdmpc.joint.m64}{0.4229}
\setres{mbtx.crossq.e12}{0.388}
\setres{mbtx.crossq.ft.f1}{0.547}
\setres{mbtx.crossq.ft.prec}{0.970}
\setres{mbtx.crossq.ft.rec}{0.397}
\setres{mbtx.crossq.tnew}{0.362}
\setres{mbtx.crossq.val}{0.383}
\setres{mbtx.crossq.val.none}{0.070}
\setres{mbtx.simba.tnew}{0.161}
\setres{mbtx.tdmpc.tnew}{0.404}
\setres{mix.f1.tx}{0.704}
\setres{mix.prec.tx}{0.925}
\setres{mix.ratio.tx}{3.8}
\setres{mix.strict.tx}{3.6}
\setres{mix.wins}{14 of 15}
\setres{nb.h1.diff}{$-0.078$}
\setres{nb.h1.mean}{.664}
\setres{nb.h1.p2}{.681}
\setres{nb.h1.s2}{.679}
\setres{nb.h1.s23}{.630}
\setres{nb.h16.diff}{$-0.006$}
\setres{nb.h16.mean}{.736}
\setres{nb.h16.p2}{.752}
\setres{nb.h16.s2}{.634}
\setres{nb.h16.s23}{.821}
\setres{nb.h2.diff}{$-0.004$}
\setres{nb.h2.mean}{.738}
\setres{nb.h2.p2}{.777}
\setres{nb.h2.s2}{.743}
\setres{nb.h2.s23}{.694}
\setres{nb.h4.diff}{$+0.039$}
\setres{nb.h4.mean}{.781}
\setres{nb.h4.p2}{.787}
\setres{nb.h4.s2}{.720}
\setres{nb.h4.s23}{.835}
\setres{nb.noprep.diff}{$-0.047$}
\setres{nb.noprep.mean}{.695}
\setres{nb.noprep.p2}{.704}
\setres{nb.noprep.s2}{.673}
\setres{nb.noprep.s23}{.708}
\setres{nb.onestep.diff}{$-0.045$}
\setres{nb3.h4.diffabs}{0.009}
\setres{th.L.hi}{0.70}
\setres{th.L.lo}{0.65}
\setres{th.cov1}{32--37}
\setres{th.cov2}{53--61}
\setres{th.cov4}{78--85}
\setres{th.cov8}{95--98}
\setres{th.mem}{140--170}
\setres{tm.droq.mib}{797}
\setres{tm.droq.s1k}{6.4}
\setres{tm.droq.upd}{24,576}
\setres{tm.ratio}{1.8}
\setres{tm.v.mib}{1,139}
\setres{tm.v.s1k}{11.5}
\setres{tm.v.upd}{3,072}
\setres{tp.cq50}{2.7}
\setres{tp.cq70}{1.7}
\setres{tp.ppo.max}{0.03}
\setres{tx.droq.end60}{5}
\setres{tx.droq.end70}{1}
\setres{tx.droq.f1}{0.583}
\setres{tx.droq.rec}{0.458}
\setres{tx.ratio}{4.8}
\setres{tx.ratio.max}{12.0}
\setres{tx.ratio.med}{6.0}
\setres{tx.ratio.min}{2.0}
\setres{tx.ratio.minseed}{3.7}
\setres{tx.strict}{4.5}
\setres{tx.upd.ratio}{10.6}
\setres{tx.v.end70}{13}
\setres{tx.v.f1}{0.781}
\setres{tx.v.prec}{0.887}
\setres{tx.v.rec}{0.705}
\setres{tx.v0}{0.770}
\setres{tx.v0.lmcem}{0.274}
\setres{tx3.crossq.f1}{0.746}
\setres{tx3.crossq.k64}{0.074}
\setres{tx3.crossq.wins}{11}
\setres{tx3.v.k64}{0.488}
\setres{v0.lmcem.ms}{75.6}
\setres{v0.sac.ratio}{9.1}
\setres{v0.td3.ratio}{10.4}
\setres{v3.cqloss.n}{4}
\setres{v3.cqloss.onpiece}{3}
\setres{v3.cqloss.piece}{Sonata 2, I}
\setres{v3.crossq.any60}{15/15}
\setres{v3.crossq.any70}{13/15}
\setres{v3.crossq.f1}{.746$\pm$.007}
\setres{v3.crossq.k128}{.383$\pm$.032}
\setres{v3.crossq.k64}{.074$\pm$.008}
\setres{v3.crossq.onset}{.397$\pm$.006}
\setres{v3.crossq.prec}{.986$\pm$.002}
\setres{v3.crossq.ratio}{1.8}
\setres{v3.crossq.reached.of}{11 of 15}
\setres{v3.crossq.rec}{.618$\pm$.007}
\setres{v3.crossq.strict}{1.8}
\setres{v3.droq.any60}{6/15}
\setres{v3.droq.any70}{2/15}
\setres{v3.droq.f1}{.583$\pm$.019}
\setres{v3.droq.k128}{.260$\pm$.013}
\setres{v3.droq.k64}{.099$\pm$.008}
\setres{v3.droq.onset}{.265$\pm$.014}
\setres{v3.droq.prec}{.897$\pm$.010}
\setres{v3.droq.rec}{.458$\pm$.021}
\setres{v3.ratio}{4.77}
\setres{v3.v.any60}{15/15}
\setres{v3.v.any70}{14/15}
\setres{v3.v.f1}{.781$\pm$.010}
\setres{v3.v.k128}{.585$\pm$.015}
\setres{v3.v.k64}{.488$\pm$.018}
\setres{v3.v.onset}{.575$\pm$.012}
\setres{v3.v.prec}{.887$\pm$.011}
\setres{v3.v.rec}{.705$\pm$.008}
\setres{vp.fs1.droq}{.551$\pm$.036}
\setres{vp.fs1.ratio}{6.60}
\setres{vp.fs1.strict}{6.60}
\setres{vp.fs1.v}{.772$\pm$.014}
\setres{vp.kr8.droq}{.714$\pm$.044}
\setres{vp.kr8.ratio}{3.86}
\setres{vp.kr8.strict}{3.60}
\setres{vp.kr8.v}{.867$\pm$.008}
\setres{vp.p2.droq}{.516$\pm$.016}
\setres{vp.p2.ratio}{7.56}
\setres{vp.p2.strict}{7.30}
\setres{vp.p2.v}{.761$\pm$.020}
\setres{vp.s2.droq}{.608$\pm$.012}
\setres{vp.s2.ratio}{2.43}
\setres{vp.s2.strict}{2.13}
\setres{vp.s2.v}{.702$\pm$.020}
\setres{vp.s23.droq}{.528$\pm$.010}
\setres{vp.s23.ratio}{5.24}
\setres{vp.s23.strict}{5.24}
\setres{vp.s23.v}{.801$\pm$.012}
\setres{x.bcd}{.103}
\setres{x.d0}{.256}
\setres{x.d0.tx}{0.256}
\setres{x.d128}{.587}
\setres{x.d128.prec}{.938}
\setres{x.d128.tx}{0.587}
\setres{x.d64}{.478}
\setres{x.dpd}{.119}
\setres{x.e12.droq.reach}{.321}
\setres{x.e12.droq.reach.tx}{0.321}
\setres{x.floor.hi.tx}{0.141}
\setres{x.floor.lo.tx}{0.056}
\setres{x.floor.n}{13}
\setres{x.floor.ndroq}{5}
\setres{x.floor.nmb}{8}
\setres{x.fmq}{.226}
\setres{x.ft.droq.f1}{.504}
\setres{x.ft.droq.f1.tx}{0.504}
\setres{x.ft.droq.prec}{.897}
\setres{x.ft.droq.prec.tx}{0.897}
\setres{x.ft.droq.rec.tx}{0.364}
\setres{x.relabel.fold.droq}{3.9}
\setres{x.val.droq.none}{.077}
\setres{x.val.droq.none.tx}{0.077}
\setres{x.val.droq.reach}{.302}
\setres{x.val.droq.reach.tx}{0.302}
\setres{xr.bc}{.164}
\setres{xr.bc.e7}{.228}
\setres{xr.bc.tx}{0.164}
\setres{xr.dp}{.261}
\setres{xr.dp.e7}{.318}
\setres{xr.dp.tx}{0.261}
\setres{xr.e12.v.reach}{.577}
\setres{xr.e12.v.reach.tx}{0.577}
\setres{xr.e12add.v.none}{.496}
\setres{xr.e12add.v.reach}{.623}
\setres{xr.e12dev.v.none}{.408}
\setres{xr.e12dev.v.reach}{.513}
\setres{xr.fm}{.359}
\setres{xr.fm.e7}{.439}
\setres{xr.fm.tx}{0.359}
\setres{xr.fmd}{.404}
\setres{xr.fmd.e7}{.492}
\setres{xr.fmd.tx}{0.404}
\setres{xr.ft.f1}{.756}
\setres{xr.ft.f1.tx}{0.756}
\setres{xr.ft.prec}{.876}
\setres{xr.ft.prec.tx}{0.876}
\setres{xr.ft.rec.tx}{0.672}
\setres{xr.m0}{.513}
\setres{xr.m0.tx}{0.513}
\setres{xr.m128}{.777}
\setres{xr.m128.prec}{.866}
\setres{xr.m128.tx}{0.777}
\setres{xr.m64}{.748}
\setres{xr.plan}{.582}
\setres{xr.plan.tx}{0.582}
\setres{xr.practice}{.503}
\setres{xr.practice.tx}{0.503}
\setres{xr.relabel.fold}{1.27}
\setres{xr.state.near}{0.16}
\setres{xr.state.other}{2.89}
\setres{xr.state.other.med}{1.09}
\setres{xr.tip.near}{0.71}
\setres{xr.tip.other}{1.20}
\setres{xr.tnew}{.516}
\setres{xr.tnew.f1}{0.516}
\setres{xr.tnew.prec}{0.674}
\setres{xr.tnew.prec.tbl}{.674}
\setres{xr.tnew.wins}{10}
\setres{xr.tnew.work}{0.521}
\setres{xr.val.v.none}{.408}
\setres{xr.val.v.none.tx}{0.408}
\setres{xr.val.v.reach}{.517}
\setres{xr.val.v.reach.tx}{0.517}
\setres{xr.vgap.base.change}{2.1}
\setres{xr.vgap.base.change.boot}{32}
\setres{xr.vgap.base.hold}{2.2}
\setres{xr.vgap.old3072.base.change}{4.3}
\setres{xr.vgap.old3072.base.change.boot}{65}
\setres{xr.vgap.old3072.base.hold}{4.4}
\setres{xr.vgap.old3072.reach.change}{65.9}
\setres{xr.vgap.old3072.reach.change.boot}{98}
\setres{xr.vgap.old3072.reach.hold}{65.3}
\setres{xr.vgap.reach.change}{2.6}
\setres{xr.vgap.reach.change.boot}{38}
\setres{xr.vgap.reach.hold}{2.5}

%% file: results/v/keys_autofinger.tex
\setres{af.adp.cq.f1}{0.718}
\setres{af.adp.dq.f1}{0.567}
\setres{af.adp.pd.cq.ratio}{2.11}
\setres{af.adp.pd.cq.wins}{10}
\setres{af.adp.pd.dev5}{0.779}
\setres{af.adp.pd.dq.ratio}{6.29}
\setres{af.adp.pd.f1}{0.775}
\setres{af.adp.pdc.cq.wins}{12}
\setres{af.adp.pdc.f1}{0.804}
\setres{af.adp.pdc.fpdrop}{65.3}
\setres{af.adp.pdc.prec}{0.952}
\setres{af.e12.frames}{7,787}
\setres{af.froz.pd.a}{0.526}
\setres{af.froz.pd.h}{0.539}
\setres{af.froz.pd.ret}{97.6}
\setres{af.froz.ret.hi}{98.2}
\setres{af.froz.ret.lo}{97.1}
\setres{af.m2a.all32}{0.543}
\setres{af.m2a.beat}{four}
\setres{af.m2a.e12}{0.576}
\setres{af.m2a.m0}{0.528}
\setres{af.m2a.m128}{0.804}
\setres{af.m2a.m128.prec}{0.897}
\setres{af.m2a.m64}{0.763}
\setres{af.m2a.tnew}{0.524}
\setres{af.m2a.val}{0.521}
\setres{af.m2b.all32}{0.480}
\setres{af.m2b.beat.scr128}{four}
\setres{af.m2b.e12}{0.500}
\setres{af.m2b.m128}{0.733}
\setres{af.m2b.m128.prec}{0.876}
\setres{af.m2b.m64}{0.688}
\setres{af.m2b.tnew}{0.480}
\setres{af.m2b.val}{0.456}
\setres{af.m2b.wins.cq.all32}{31}
\setres{af.m2b.wins.dq.all32}{32}
\setres{af.minret}{99.96}
\setres{af.ot.agree}{99.86}
\setres{af.ot.cos}{0.9907}
\setres{af.ot.cq.f1}{0.658}
\setres{af.ot.cq.k64}{0.095}
\setres{af.ot.dq.f1}{0.501}
\setres{af.ot.dq.k64}{0.082}
\setres{af.ot.pd.cq.ratio}{2.43}
\setres{af.ot.pd.cq.reached}{11}
\setres{af.ot.pd.cq.wins}{10}
\setres{af.ot.pd.dq.ratio}{8.01}
\setres{af.ot.pd.f1}{0.727}
\setres{af.ot.pd.fp}{2,878}
\setres{af.ot.pd.k64}{0.470}
\setres{af.ot.pd.onset}{0.453}
\setres{af.ot.pd.rec}{0.651}
\setres{af.prep.dev5.k128}{0.609}
\setres{af.prep.fpdrop}{15.3}
\setres{af.prep.pd.f1}{0.766}
\setres{af.prep.pd.fp}{2,437}
\setres{af.prep.pd.onset}{0.544}
\setres{af.prep.pd.rec}{0.695}
\setres{af.prep.pdc.f1}{0.789}
\setres{af.prep.pdc.fp}{844}
\setres{af.prep.pdc.fpdrop}{65.4}
\setres{af.prep.pdc.onset}{0.512}
\setres{af.prep.pdc.prec}{0.946}
\setres{af.prep.wins}{10}

%% file: figures/fig1_teaser_v6.tex
\begin{figure*}[t]
\centering
\resizebox{\textwidth}{!}{%
\begin{tikzpicture}[font=\sffamily\footnotesize,
  lab/.style={font=\sffamily\footnotesize, align=left, inner sep=1.5pt},
  lead/.style={black!50, line width=0.45pt},
  val/.style={font=\sffamily\footnotesize\bfseries, text=navy, inner sep=1pt},
  dbl/.style={navy, line width=0.55pt, {Stealth[length=2.4pt, width=2.4pt]}-{Stealth[length=2.4pt, width=2.4pt]}}]
\pgfplotsset{tp/.style={scale only axis, axis x line*=bottom, axis y line*=left, axis line style={black!50}, tick style={black!50}, major tick length=2pt,
  tick label style={font=\sffamily\footnotesize}, label style={font=\sffamily\footnotesize}, clip=false,
  title style={font=\sffamily\footnotesize\bfseries, yshift=-4pt}, grid style={black!10},
  xticklabel={\pgfmathprintnumber[assume math mode=true]{\tick}}, yticklabel={\pgfmathprintnumber[assume math mode=true]{\tick}},
  legend style={draw=none, fill=white, fill opacity=0.9, text opacity=1, font=\sffamily\footnotesize, inner sep=1pt, row sep=-1.5pt}, legend cell align=left}}
\node[anchor=south west, inner sep=0] (hero) at (0,3.0) {\includegraphics[width=10.3cm]{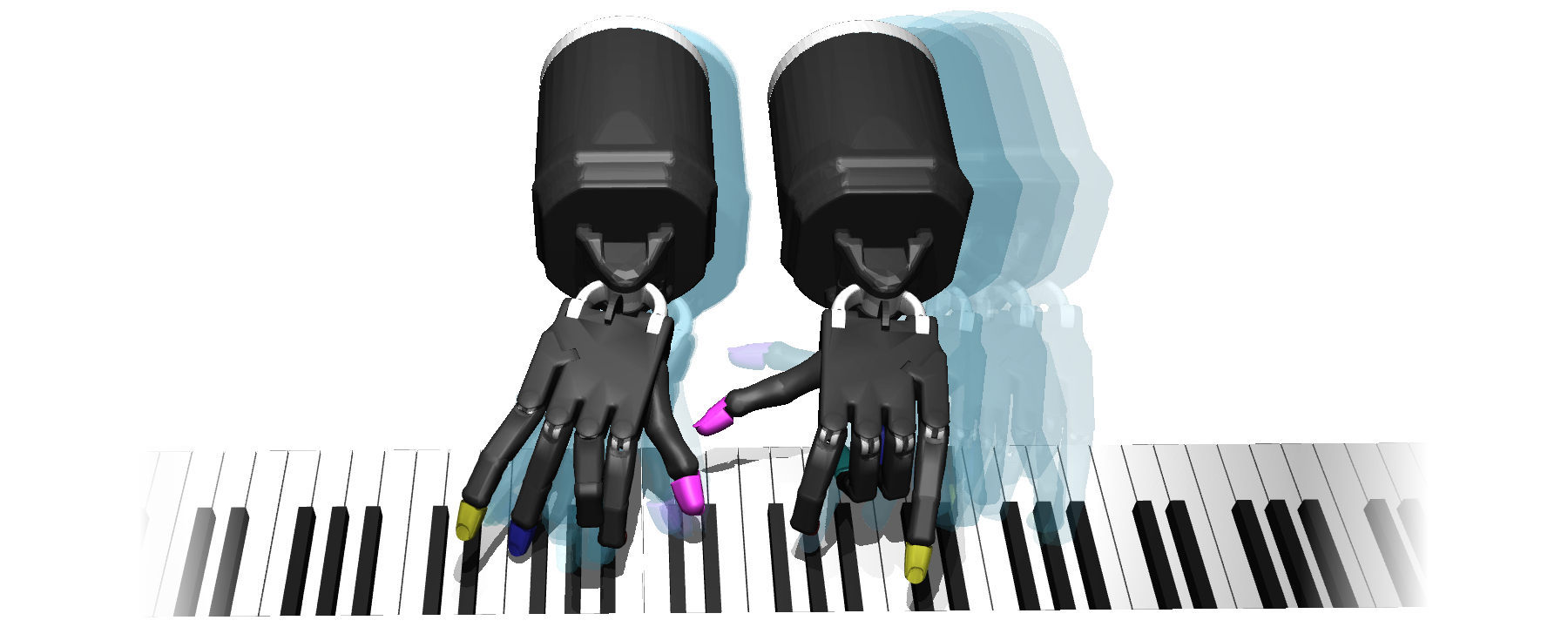}};
\node[lab, anchor=east] (real) at (2.75,6.0) {\textbf{Real state}};
\draw[lead] (real.east) -- (3.45,5.55);
\node[lab, anchor=west] (wm) at (7.85,6.45) {\textbf{Imagined steps}};
\draw[lead] (wm.west) -- (7.3,6.1);
\begin{axis}[tp, at={(11.95cm,3.75cm)}, width=4.45cm, height=3.2cm, ymode=log, title={(a) Learns faster},
  xlabel={F1 level}, xlabel style={yshift=4pt}, ylabel={env.\ steps to reach F1}, xmin=0.18, xmax=0.77, xtick={0.2,0.3,0.4,0.5,0.6,0.7}, ymin=7, ymax=1000,
  ytick={10,30,100,300,768}, yticklabels={10k,30k,100k,300k,768k}, ymajorgrids,
  every axis plot/.append style={line width=1pt, mark size=1.1pt},
  legend image code/.code={\draw[mark repeat=2, mark phase=2, #1] plot coordinates {(0cm,0cm) (0.18cm,0cm) (0.36cm,0cm)};},
  legend style={at={(1.03,0.0)}, anchor=south east, font=\sffamily\footnotesize, fill=none, inner sep=0pt, row sep=-3.2pt}, reverse legend]
\addplot[black!40, densely dashed, line width=0.5pt, forget plot] coordinates {(0.18,768) (0.77,768)};
\addplot[purple, mark=*] table[x=tau, y=sac]{results/v/teaser_profile.dat};\addlegendentry{SAC}
\addplot[vermilion, mark=*] table[x=tau, y=droq]{results/v/teaser_profile.dat};\addlegendentry{DroQ}
\addplot[amber, mark=*] table[x=tau, y=crossq]{results/v/teaser_profile.dat};\addlegendentry{CrossQ}
\addplot[navy, mark=*, line width=1.8pt, mark size=1.4pt] table[x=tau, y=v]{results/v/teaser_profile.dat};\addlegendentry{PianoDream}
\draw[dbl] (axis cs:0.5,84) -- (axis cs:0.5,186);
\node[val, anchor=east] at (axis cs:0.495,92) {\res{tp.cq50}$\times$};
\draw[dbl] (axis cs:0.7,350) -- (axis cs:0.7,502);
\node[val, anchor=north] (r70) at (axis cs:0.745,190) {\res{tp.cq70}$\times$};
\draw[navy, line width=0.4pt] (r70.north) -- (axis cs:0.7,420);
\end{axis}
\begin{axis}[tp, at={(1.45cm,0.2cm)}, width=3.85cm, height=2.1cm, axis y line=none, title={(b) Plays better},
  xmin=0, xmax=0.86, xtick={0,0.2,0.4,0.6,0.8}, ymin=0.45, ymax=5.55, xmajorgrids,
  xlabel={\tikz[baseline=-0.6ex]\fill[black] (0,0) circle (1.6pt);\,final F1\qquad\tikz[baseline=-0.6ex]\draw[black, line width=0.7pt] (0,0) circle (1.6pt);\,onset rate}, xlabel style={yshift=3pt}]
\foreach \y/\n/\c in {5/PianoDream/navy, 4/CrossQ/amber, 3/DroQ/vermilion, 2/SAC/purple, 1/PPO/slate}{%
  \edef\tmp{\noexpand\draw[black!12, line width=0.5pt] (axis cs:0,\y) -- (axis cs:0.86,\y);
  \noexpand\node[anchor=east, font=\noexpand\sffamily\noexpand\footnotesize, text=\c] at (axis cs:0,\y) {\n};}\tmp}
\addplot[only marks, mark=*, mark size=2pt, scatter, point meta=explicit symbolic, scatter/classes={v={navy},crossq={amber},droq={vermilion},sac={purple},ppo={slate}}]
  table[x=f1, y=y, meta=m]{results/v/teaser_perf5.dat};
\addplot[only marks, mark=o, mark size=2pt, line width=0.8pt, scatter, point meta=explicit symbolic, scatter/classes={v={navy},crossq={amber},droq={vermilion},sac={purple},ppo={slate}}]
  table[x=onset, y=y, meta=m]{results/v/teaser_perf5.dat};
\end{axis}
\begin{axis}[tp, at={(7.85cm,0.2cm)}, width=3.1cm, height=2.1cm, xbar, bar width=6.5pt, title={(c) Steps and updates},
  xmin=0, xmax=1.05, xtick={0,0.5,1}, xticklabels={0,0.5,1}, xlabel={fraction of DroQ}, xlabel style={yshift=3pt}, ymin=0.4, ymax=2.6, ytick={1,2},
  yticklabels={env.\ steps to\\DroQ's final F1, actor updates\\per run}, yticklabel style={align=right}, xmajorgrids]
\addplot[fill=navy, draw=none, bar shift=4pt] table[y=x, x=v]{results/v/teaser_cost.dat};
\addplot[fill=vermilion!30, draw=none, bar shift=-4pt] table[y=x, x=droq]{results/v/teaser_cost.dat};
\node[val, anchor=west] at ([yshift=4pt]axis cs:0.21,1) {\res{tx.ratio}$\times$ fewer};
\node[val, anchor=west] at ([yshift=4pt]axis cs:0.095,2) {\res{tx.upd.ratio}$\times$ fewer};
\node[anchor=east] at ([yshift=-4pt]axis cs:0.98,1) {DroQ};
\node[anchor=east] at ([yshift=-4pt]axis cs:0.98,2) {DroQ};
\end{axis}
\begin{axis}[tp, at={(11.95cm,0.2cm)}, width=4.45cm, height=2.1cm, title={(d) All 12 pieces}, ylabel={F1},
  xmin=-0.45, xmax=1.4, xtick={0,1}, xticklabels={DroQ,PianoDream}, ymin=0.4, ymax=0.92, ytick={0.4,0.6,0.8}, ymajorgrids]
\pgfplotstableread{results/v/teaser_a12.dat}\eninetab
\pgfplotstablegetrowsof{\eninetab}\pgfmathtruncatemacro{\nr}{\pgfplotsretval-1}
\foreach \r in {0,...,\nr}{%
  \pgfplotstablegetelem{\r}{v}\of\eninetab\let\vv\pgfplotsretval
  \pgfplotstablegetelem{\r}{droq}\of\eninetab\let\dd\pgfplotsretval
  \edef\tmp{\noexpand\draw[black!22, line width=0.7pt] (axis cs:0,\dd) -- (axis cs:1,\vv);
    \noexpand\fill[vermilion!70] (axis cs:0,\dd) circle (1.3pt); \noexpand\fill[navy!70] (axis cs:1,\vv) circle (1.3pt);}\tmp}
\draw[navy, line width=1.8pt] (axis cs:0,\res{e9.droq.all.tx}) -- (axis cs:1,\res{e9.v.all.tx});
\fill[vermilion] (axis cs:0,\res{e9.droq.all.tx}) circle (2pt); \fill[navy] (axis cs:1,\res{e9.v.all.tx}) circle (2pt);
\node[val, text=vermilion, anchor=east] at (axis cs:-0.07,\res{e9.droq.all.tx}) {\res{e9.droq.all.tx}};
\node[val, anchor=west] at (axis cs:1.06,\res{e9.v.all.tx}) {\res{e9.v.all.tx}};
\end{axis}
\end{tikzpicture}}
\caption{\textbf{\pd learns dexterous piano playing through a differentiable world model.} \textbf{Top left:} from the real state, one learned, score-independent model of hands and keys imagines the next steps, drawn as translucent hands; gradients of a score-based objective flow back through these steps to the actions. Panels (a) to (c) use five pieces; \pd, CrossQ, and DroQ use three seeds. \textbf{(a)}~Median environment steps until a run first reaches each F1 level, estimated by linear interpolation between successive fixed evaluations. A curve ends where fewer than half of the runs reach the level, the dashed line marks the 768k-step budget, and arrows give CrossQ's median step count divided by \pd's. PPO's maximum F1 rounds to \res{tp.ppo.max}. \textbf{(b)}~Final F1 and onset rate, the fraction of notes started on time. \textbf{(c)}~Environment steps to reach DroQ's final F1 and actor updates per run, as fractions of DroQ's. \textbf{(d)}~F1 on all 12 ETUDE-12 pieces from \cref{tab:e9all}; each thin line is one piece, and the thick line joins the means.}
\label{fig:teaser}
\end{figure*}
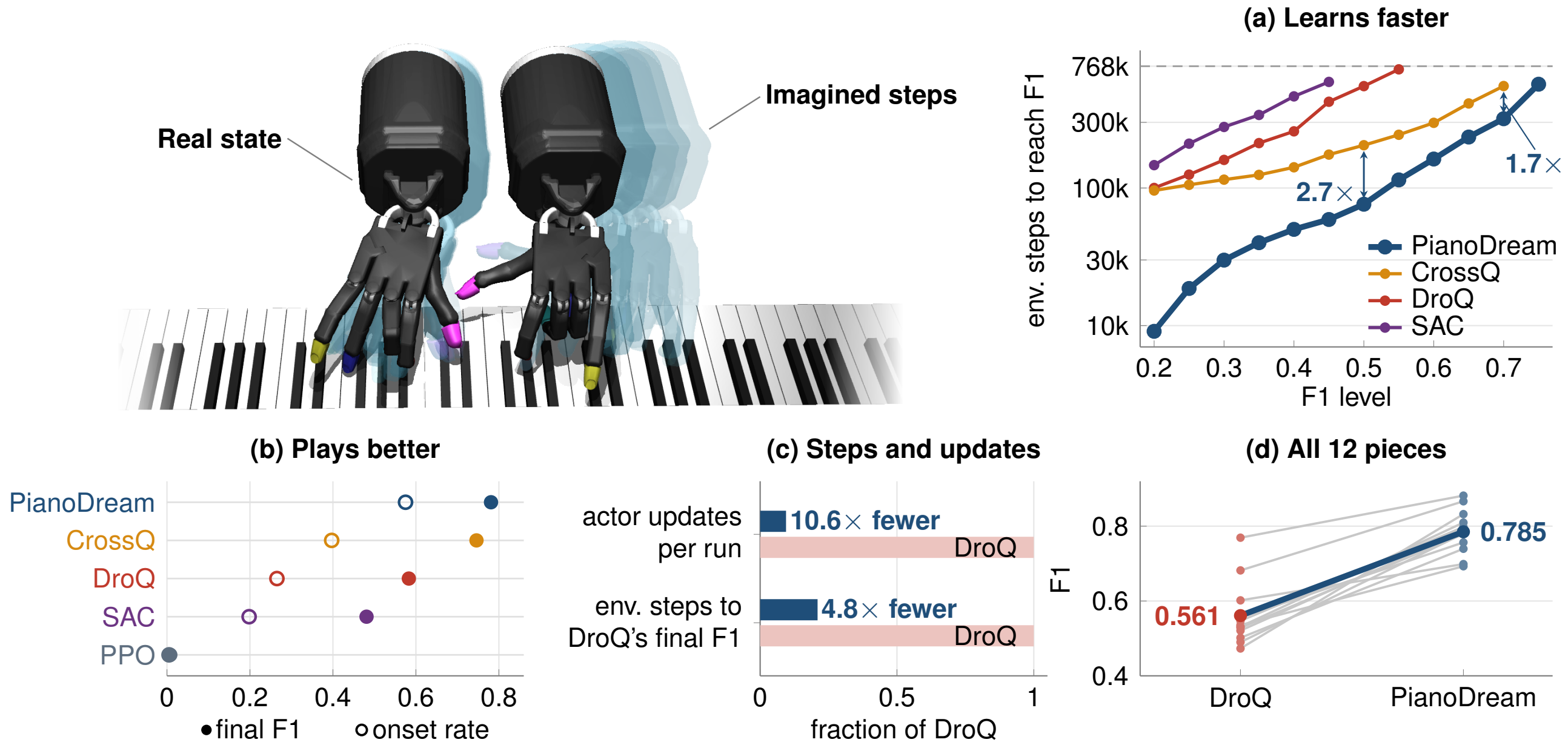

%% file: figures/fig1_overview.tex
\begin{figure*}[t]
\centering
\resizebox{\textwidth}{!}{%
\begin{tikzpicture}[font=\sffamily\fontsize{8.2pt}{9.5pt}\selectfont, >=Stealth,
  real/.style={draw=black!75, line width=0.9pt, fill=white},
  imag/.style={draw=navy!80, line width=0.8pt, dashed, fill=navy!3},
  des/.style={draw=#1!75!black, fill=#1!14, rounded corners=2.5pt, line width=0.6pt, align=center, inner sep=2.5pt, text width=1.98cm, minimum height=0.95cm}]
\panelhead{0}{5.2}{5.1}{slate}{(a) Dexterous piano playing}
\foreach \k/\x/\y/\lab in {0/0/3.06/{\textit{t}}, 1/2.58/3.06/{+50\,ms}, 2/0/1.38/{+100\,ms}, 3/2.58/1.38/{+150\,ms}}{
  \node[anchor=south west, inner sep=0] at (\x,\y) {\includegraphics[width=2.52cm]{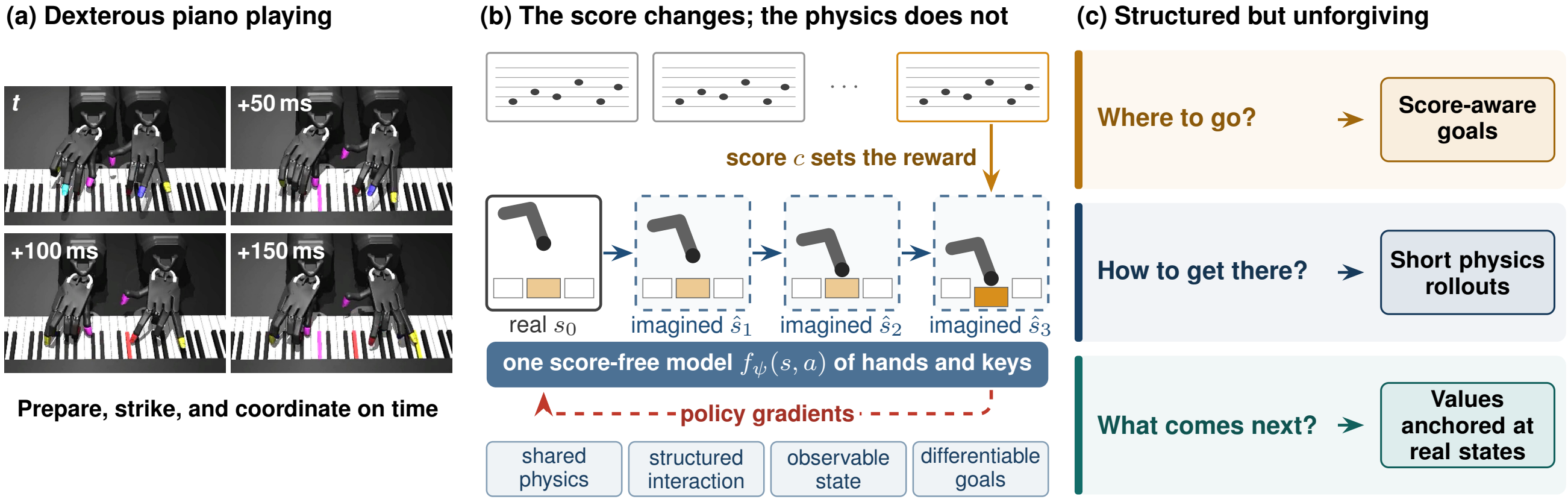}};
  \node[anchor=north west, inner sep=2pt, font=\sffamily\fontsize{8.2pt}{9.5pt}\selectfont\bfseries, text=white] at (\x,\y+1.57) {\lab};}
\node[anchor=north, align=center, text=black] at (2.55,1.2) {\textbf{Prepare, strike, and coordinate on time}};
\panelhead{5.4}{5.2}{6.5}{navy}{(b) The score changes; the physics does not}
\scorecard{5.5}{4.25}{1.72}{black!40}\scorecard{7.4}{4.25}{1.72}{black!40}
\node[text=black!60] at (9.6,4.64) {$\cdots$};
\scorecard{10.18}{4.25}{1.72}{amber}
\draw[->, amber!90!black, line width=1pt] (11.25,4.22) -- (11.25,3.44);
\node[anchor=east, text=amber!60!black, inner sep=3pt] at (11.2,3.84) {\textbf{score $c$ sets the reward}};
\fingerkey{5.5}{2.1}{0.76}{0}{amber!45}{real}
\fingerkey{7.2}{2.1}{0.62}{0}{amber!45}{imag}
\fingerkey{8.9}{2.1}{0.46}{0}{amber!45}{imag}
\fingerkey{10.6}{2.1}{0.36}{0.1}{amber!95}{imag}
\foreach \x in {6.8,8.5,10.2}{\draw[->, navy, line width=0.9pt] (\x+0.03,2.75) -- (\x+0.37,2.75);}
\node[anchor=north, inner sep=1.5pt, text=black!80] at (6.15,2.1) {real $s_0$};
\foreach \x/\l in {7.85/{$\hat s_1$},9.55/{$\hat s_2$},11.25/{$\hat s_3$}}{\node[anchor=north, inner sep=1.5pt, text=navy] at (\x,2.1) {imagined \l};}
\draw[fill=navy!80, draw=none, rounded corners=3pt] (5.5,1.22) rectangle (11.9,1.74);
\node[text=white] at (8.7,1.48) {\textbf{one score-free model} $f_\psi(s,a)$ \textbf{of hands and keys}};
\draw[vermilion, dashed, line width=1.1pt, ->, rounded corners=4pt] (11.25,1.19) -- (11.25,0.92) -- (6.15,0.92) -- (6.15,1.17);
\node[anchor=center, fill=white, inner sep=1.5pt, text=vermilion!85!black] at (8.7,0.9) {\textbf{policy gradients}};
\foreach \x/\la/\lb in {5.5/shared/physics, 7.12/structured/interaction, 8.74/observable/state, 10.36/differentiable/goals}{
  \draw[draw=navy!55, fill=navy!7, rounded corners=2pt, line width=0.5pt] (\x,-0.02) rectangle ++(1.54,0.62);
  \node[align=center, text=navy!80!black, inner sep=0pt, font=\sffamily\fontsize{7.6pt}{8.6pt}\selectfont] at (\x+0.77,0.29) {\la\\[-1pt]\lb};}
\panelhead{12.2}{5.2}{5.6}{vermilion}{(c) Structured but unforgiving}
\foreach \y/\col/\q/\na/\nb in {
  3.62/amber/{Where to go?}/{Score-aware}/{goals},
  1.88/navy/{How to get there?}/{Short physics}/{rollouts},
  0.14/teal/{What comes next?}/{Values}/{anchored at\\[-1pt] real states}}{
  \fill[\col!6, rounded corners=3pt] (12.2,\y-0.14) rectangle ++(5.6,1.58);
  \fill[\col!85!black, rounded corners=1pt] (12.2,\y-0.14) rectangle ++(0.09,1.58);
  \node[anchor=west, inner sep=0pt, font=\sffamily\footnotesize\bfseries, text=\col!65!black] at (12.45,\y+0.65) {\q};
  \draw[->, \col!75!black, line width=0.9pt] (15.2,\y+0.65) -- (15.5,\y+0.65);
  \node[des=\col, text width=1.8cm] at (16.68,\y+0.65) {\textbf{\na}\\[-1pt] \textbf{\nb}};}
\end{tikzpicture}}
\caption{\textbf{Why piano suits differentiable world models, and what makes it hard.} \textbf{(a)}~In four consecutive control steps, two dexterous hands reposition and press keys. \textbf{(b)}~Each score sets a goal, while one model of hand and key dynamics serves them all. Four properties support this approach; the schematic shows how earlier actions affect later notes through short rollouts. \textbf{(c)}~Three challenges remain, each addressed by one \pd design.}
\label{fig:overview}
\end{figure*}

%% file: figures/fig_paradigms.tex
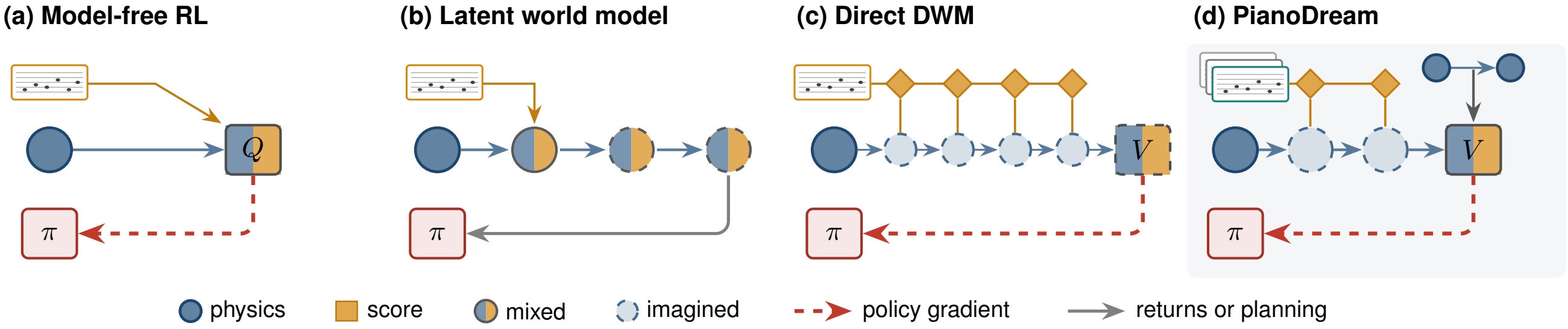
\begin{figure*}[t]
\centering
\resizebox{\textwidth}{!}{%
\begin{tikzpicture}[font=\sffamily\footnotesize, >=Stealth,
  ph/.style={circle, draw=navy!90!black, fill=navy!70, line width=0.9pt, minimum size=0.5cm, inner sep=0pt},
  phi/.style={circle, draw=navy!85, dashed, fill=navy!18, line width=0.8pt, minimum size=0.5cm, inner sep=0pt},
  val/.style={rounded corners=2pt, line width=0.8pt, minimum width=0.62cm, minimum height=0.56cm, inner sep=0pt},
  pol/.style={rounded corners=2pt, draw=vermilion!85!black, fill=vermilion!12, line width=0.8pt, minimum width=0.62cm, minimum height=0.56cm, inner sep=0pt},
  rew/.style={regular polygon, regular polygon sides=4, shape border rotate=45, draw=amber!90!black, fill=amber!75, line width=0.6pt, minimum size=0.32cm, inner sep=0pt},
  dyn/.style={->, line width=0.85pt, navy!75},
  sco/.style={line width=0.7pt, amber!90!black},
  grad/.style={->, dashed, line width=1.25pt, vermilion, rounded corners=4pt},
  plain/.style={->, line width=1pt, black!50, rounded corners=4pt}]
\providecommand{\mixed}[3]{%
  \fill[navy!60] (#1,#2+0.25) arc[start angle=90, end angle=270, radius=0.25] -- cycle;
  \fill[amber!70] (#1,#2-0.25) arc[start angle=-90, end angle=90, radius=0.25] -- cycle;
  \draw[black!65, line width=0.8pt, #3] (#1,#2) circle (0.25);}
\providecommand{\minicard}[3]{\begin{scope}[shift={(#1,#2)}, scale=0.5]\scorecard{0}{0}{1.72}{#3}\end{scope}}
\providecommand{\valbox}[4]{%
  \fill[navy!60] (#1-0.31,#2-0.28) rectangle (#1,#2+0.28); \fill[amber!70] (#1,#2-0.28) rectangle (#1+0.31,#2+0.28);
  \node[val, draw=black!70, #4] at (#1,#2) {$#3$};}
\node[anchor=west, inner sep=0pt, font=\sffamily\footnotesize\bfseries, text=black] at (0+0.02,2.62+0.23) {(a) Model-free RL};
\node[anchor=west, inner sep=0pt, font=\sffamily\footnotesize\bfseries, text=black] at (4.5+0.02,2.62+0.23) {(b) Latent world model};
\fill[navy!5, rounded corners=3pt] (13.45,-0.1) rectangle (17.75,2.55);
\node[anchor=west, inner sep=0pt, font=\sffamily\footnotesize\bfseries, text=black] at (9.0+0.02,2.62+0.23) {(c) Direct DWM};
\node[anchor=west, inner sep=0pt, font=\sffamily\footnotesize\bfseries, text=black] at (13.5+0.02,2.62+0.23) {(d) PianoDream};
\node[ph] (a1) at (0.55,1.35) {};
\minicard{0.12}{1.92}{amber}
\valbox{2.86}{1.35}{Q}{solid, name=aq}
\draw[dyn] (a1) -- (aq.west);
\draw[->, sco] (0.98,2.1) -- (1.75,2.1) -- (2.5,1.65);
\node[pol] (ap) at (0.55,0.4) {$\pi$};
\draw[grad] (aq.south) |- (ap.east);
\node[ph] (b0) at (4.95,1.35) {};
\minicard{4.6}{1.92}{amber}
\mixed{6.05}{1.35}{solid} \mixed{7.15}{1.35}{dashed} \mixed{8.25}{1.35}{dashed}
\draw[dyn] (b0) -- (5.76,1.35);
\draw[->, sco] (5.46,2.1) -- (6.05,2.1) -- (6.05,1.64);
\draw[dyn] (6.34,1.35) -- (6.86,1.35); \draw[dyn] (7.44,1.35) -- (7.96,1.35);
\node[pol] (bp) at (4.95,0.4) {$\pi$};
\draw[plain] (8.25,1.06) |- (bp.east);
\node[ph] (c0) at (9.45,1.35) {};
\foreach \k/\x in {1/10.2,2/10.85,3/11.5,4/12.15}{\node[phi, minimum size=0.36cm] (c\k) at (\x,1.35) {};}
\foreach \a/\b in {c0/c1,c1/c2,c2/c3,c3/c4}{\draw[dyn, line width=0.6pt] (\a) -- (\b);}
\valbox{12.95}{1.35}{V}{dashed, name=cv}
\draw[dyn, line width=0.6pt] (c4) -- (cv);
\minicard{9.0}{1.92}{amber}
\draw[sco] (9.87,2.1) -- (12.15,2.1);
\foreach \k/\x in {1/10.2,2/10.85,3/11.5,4/12.15}{\node[rew] (cr\k) at (\x,2.1) {}; \draw[sco] (cr\k) -- (c\k);}
\node[pol] (cp) at (9.45,0.4) {$\pi$};
\draw[grad] (cv.south) |- (cp.east);
\minicard{13.6}{2.06}{black!35}\minicard{13.67}{1.98}{black!50}\minicard{13.74}{1.9}{teal}
\node[ph] (d0) at (14.0,1.35) {};
\node[phi] (d1) at (14.85,1.35) {}; \node[phi] (d2) at (15.7,1.35) {};
\draw[dyn] (d0) -- (d1); \draw[dyn] (d1) -- (d2);
\draw[sco] (14.6,2.1) -- (15.7,2.1);
\foreach \k/\x in {1/14.85,2/15.7}{\node[rew] (dr\k) at (\x,2.1) {}; \draw[sco] (dr\k) -- (d\k);}
\valbox{16.7}{1.35}{V}{solid, name=dq}
\draw[dyn] (d2) -- (dq);
\node[ph, minimum size=0.3cm] (e0) at (16.28,2.28) {}; \node[ph, minimum size=0.3cm] (e1) at (17.12,2.28) {};
\draw[dyn, line width=0.7pt] (e0) -- (e1); \draw[->, line width=0.8pt, black!65] (16.7,2.26) -- (16.7,1.66);
\node[pol] (dp) at (14.0,0.4) {$\pi$};
\draw[grad] (dq.south) |- (dp.east);
\begin{scope}[shift={(2.15,-0.48)}, font=\sffamily\fontsize{8.2}{9.5}\selectfont]
\node[ph, minimum size=0.24cm] at (0,0) {}; \node[anchor=west] at (0.1,0) {physics};
\fill[amber!75, draw=amber!90!black, line width=0.5pt] (1.65,-0.11) rectangle ++(0.24,0.22); \node[anchor=west] at (1.88,0) {score};
\begin{scope}[shift={(3.35,0)}, scale=0.5]\mixed{0}{0}{solid}\end{scope} \node[anchor=west] at (3.45,0) {mixed};
\node[phi, minimum size=0.24cm] at (4.95,0) {}; \node[anchor=west] at (5.05,0) {imagined};
\draw[grad] (6.85,0) -- (7.5,0); \node[anchor=west] at (7.5,0) {policy gradient};
\draw[plain] (9.95,0) -- (10.6,0); \node[anchor=west] at (10.6,0) {returns or planning};
\end{scope}
\end{tikzpicture}}
\caption{\textbf{How methods represent physics and score.} \textbf{(a)}~A critic combines physics and score. \textbf{(b)}~When the score is an observation, the latent state combines them too; shown are methods that use returns or planning, such as DreamerV3 and TD-MPC2, while others, such as the original Dreamer, use model gradients. \textbf{(c)}~A direct differentiable world model (DWM) separates score-free dynamics from score-based rewards; its value function still combines them. \textbf{(d)}~\pd uses score-aware goals, short rollouts, and state values anchored at real states. In multi-piece learning, the stacked cards represent reachable scores.}
\label{fig:paradigms}
\end{figure*}

%% file: figures/fig2_method.tex
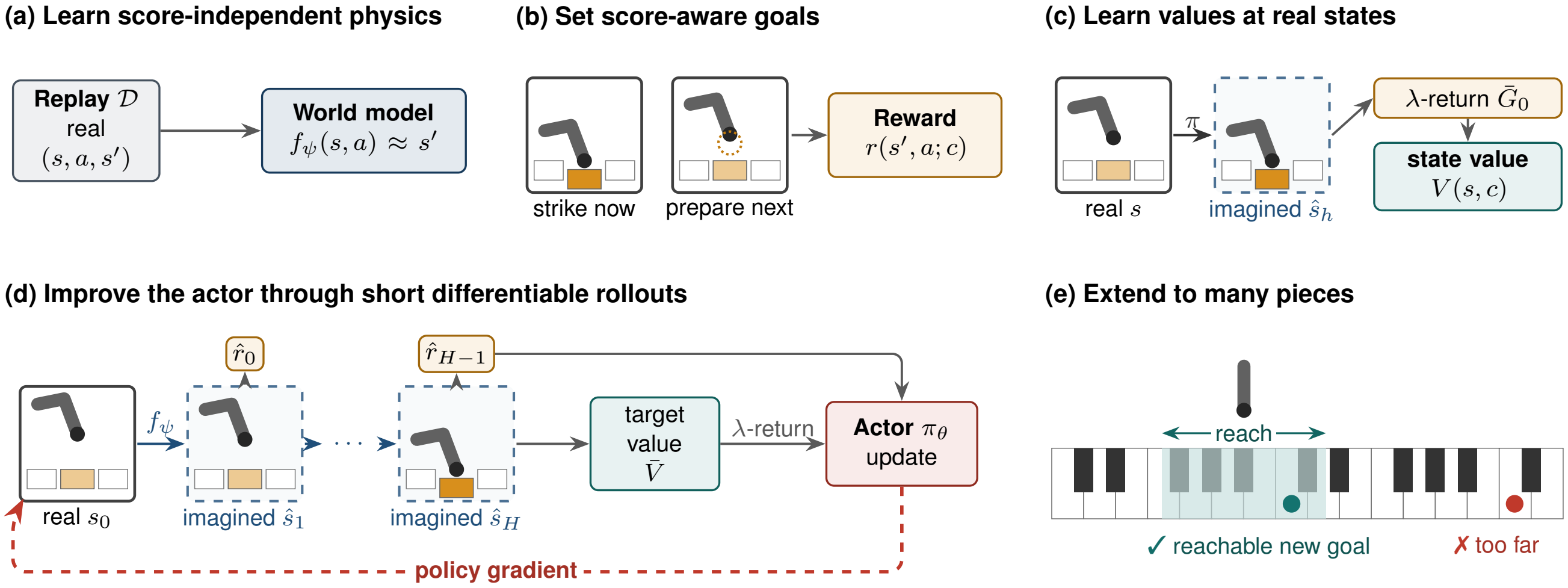
\begin{figure*}[t]
\centering
\resizebox{\textwidth}{!}{%
\begin{tikzpicture}[font=\sffamily\fontsize{8.2}{9.5}\selectfont, >=Stealth,
  box/.style={draw=#1!75!black, fill=#1!10, rounded corners=2.5pt, line width=0.65pt, align=center, inner sep=3pt},
  real/.style={draw=black!75, line width=0.9pt, fill=white},
  imag/.style={draw=navy!80, line width=0.8pt, dashed, fill=navy!3},
  flow/.style={->, line width=0.75pt, black!65}]
\panelhead{0}{6.5}{5.4}{navy}{(a) Learn score-independent physics}
\node[box=slate, text width=1.45cm, minimum height=0.95cm] (rep) at (0.95,5.45) {\textbf{Replay} $\mathcal D$\\ real $(s,a,s')$};
\node[box=navy, text width=2.1cm, minimum height=0.95cm, fill=navy!12] (wm) at (4.1,5.45) {\textbf{World model}\\ $f_\psi(s,a)\approx s'$};
\draw[flow] (rep) -- (wm);
\panelhead{5.8}{6.5}{5.6}{amber}{(b) Set score-aware goals}
\fingerkey{5.95}{4.75}{0.36}{0.1}{amber!95}{real}
\fingerkey{7.6}{4.75}{0.66}{0}{amber!45}{real}
\draw[amber!90!black, line width=0.8pt, densely dotted] (8.25,5.31) circle (0.13);
\node[anchor=north, inner sep=2pt] at (6.6,4.75) {strike now};
\node[anchor=north, inner sep=2pt] at (8.25,4.75) {prepare next};
\node[box=amber, text width=1.75cm, minimum height=0.95cm] (rew) at (10.35,5.4) {\textbf{Reward}\\ $r(s',a;c)$};
\draw[flow] (8.95,5.4) -- (rew);
\panelhead{11.8}{6.5}{6.0}{teal}{(c) Learn values at real states}
\fingerkey{11.95}{4.75}{0.62}{0}{amber!45}{real}
\fingerkey{13.75}{4.75}{0.36}{0.1}{amber!95}{imag}
\draw[flow, black!80] (13.28,5.4) -- node[above, inner sep=2pt]{$\pi$} (13.72,5.4);
\node[anchor=north, inner sep=2pt] at (12.6,4.75) {real $s$};
\node[anchor=north, inner sep=2pt, text=navy] at (14.4,4.75) {imagined $\hat s_h$};
\node[box=amber, text width=1.95cm, inner sep=2.5pt] (tg) at (16.62,5.82) {$\lambda$-return $\bar G_0$};
\node[box=teal, text width=1.95cm, inner sep=2.5pt] (v) at (16.62,4.93) {\textbf{state value} $V(s,c)$};
\draw[flow] (15.08,5.4) -- (tg.west);
\draw[flow] (tg) -- (v);
\panelhead{0}{3.35}{11.4}{vermilion}{(d) Improve the actor through short differentiable rollouts}
\fingerkey{0.2}{1.25}{0.76}{0}{amber!45}{real}
\fingerkey{2.1}{1.25}{0.7}{0}{amber!45}{imag}
\node[text=navy] (dd) at (3.95,1.9) {$\cdots$};
\fingerkey{4.5}{1.25}{0.36}{0.1}{amber!95}{imag}
\draw[flow, navy] (1.53,1.9) -- node[above, inner sep=2pt]{$f_\psi$} (2.07,1.9);
\draw[flow, navy] (3.43,1.9) -- (dd); \draw[flow, navy] (dd) -- (4.47,1.9);
\node[anchor=north, inner sep=2pt] at (0.85,1.25) {real $s_0$};
\node[anchor=north, inner sep=2pt, text=navy] at (2.75,1.25) {imagined $\hat s_1$};
\node[anchor=north, inner sep=2pt, text=navy] at (5.15,1.25) {imagined $\hat s_H$};
\node[box=amber, inner sep=2pt] (r0) at (2.75,2.92) {$\hat r_0$};
\node[box=amber, inner sep=2pt] (r3) at (5.15,2.92) {$\hat r_{H-1}$};
\draw[flow, line width=0.6pt] (2.75,2.57) -- (r0); \draw[flow, line width=0.6pt] (5.15,2.57) -- (r3);
\node[box=teal, text width=1.25cm, minimum height=0.8cm] (vt) at (7.4,1.9) {target value\\ $\bar V$};
\draw[flow] (5.83,1.9) -- (vt);
\node[box=vermilion, text width=1.5cm, minimum height=0.95cm] (act) at (10.2,1.9) {\textbf{Actor} $\pi_\theta$\\ update};
\draw[flow] (vt) -- node[above, inner sep=2pt]{$\lambda$-return} (act);
\draw[flow, rounded corners=3pt] (r3.east) -| (act.north);
\draw[vermilion, dashed, line width=1.1pt, ->, rounded corners=4pt] (act.south) -- (10.2,0.45) -- (0.12,0.45) -- (0.12,1.05) -- (0.24,1.28);
\node[fill=white, inner sep=2pt, text=vermilion!85!black] at (5.6,0.45) {\textbf{policy gradient}};
\panelhead{11.8}{3.35}{6.0}{slate}{(e) Extend to many pieces}
\pianokb{11.9}{1.05}{16}{0.3625}{0.8}
\fill[teal!25, opacity=0.65] (13.15,1.05) rectangle (15.01,1.85);
\draw[teal!80!black, line width=0.6pt, <->] (13.15,2.02) -- (15.01,2.02);
\node[fill=white, inner sep=1.2pt, text=teal!60!black] at (14.08,2.02) {reach};
\draw[black!62, line width=4.2pt, line cap=round] (14.08,2.78) -- (14.08,2.32);
\fill[black!85] (14.08,2.28) circle (0.085);
\fill[teal!90!black] (14.62,1.22) circle (0.1);
\fill[vermilion] (17.15,1.22) circle (0.1);
\node[anchor=north, text=teal!65!black] at (14.25,0.98) {{\cmark} reachable new goal};
\node[anchor=north, text=vermilion!85!black] at (16.95,0.98) {{\textcolor{vermilion}{\ding{55}}} too far};
\end{tikzpicture}}
\caption{\textbf{\pd.} \textbf{(a)}~A score-independent model learns hand and key physics from real transitions. \textbf{(b)}~The score defines a known, differentiable reward that asks active fingers to strike and idle fingers to prepare. \textbf{(c)}~The state value is trained at real states, with a short $\lambda$-return of the current policy through the model as its target. \textbf{(d)}~For a single piece, the policy rolls out through the fixed model for up to eight steps from a real state. Gradients through rewards and values update the actor, which then collects new experience. \textbf{(e)}~In multi-piece learning, all pieces share one dynamics model, or one ensemble; reachable relabeling reuses experience only under new scores whose targets lie within reach of the current fingertips. Solid frames show real states and dashed frames imagined ones; all are schematic.}
\label{fig:method}
\end{figure*}

%% file: results/v/table_single_a.tex
PPO & on-policy, model-free & .047 & .208 & .003 & .003 & .043 & .043 & 0 \\
TD-MPC2 & latent model + planning & .175 & .530 & .092 & .066 & .060 & .075 & 0 \\
Learned-Model CEM & learned model + planning & .307 & .394 & .253 & .170 & -- & -- & 0 \\
TD3 & off-policy, model-free & .325 & .686 & .212 & .117 & .079 & .142 & 0 \\
SAC & off-policy, model-free & .461 & .817 & .328 & .179 & .096 & .198 & 0 \\
DroQ & off-policy, model-free & .561 & .876 & .417 & .239 & .122 & .252 & 0 \\
SimbaV2 & off-policy, model-free & .564 & .920 & .413 & .269 & .080 & .177 & 0 \\
CrossQ & off-policy, model-free & .724 & \textbf{.969} & .579 & .349 & .111 & .367 & 17 \\
\rowcolor{navy!8}\textbf{\pd} & differentiable world model & \underline{.785} & .873 & \underline{.710} & \underline{.567} & \textbf{.522} & \textbf{.609} & -- \\
\rowcolor{navy!3}{\scriptsize\hspace{0.6em}$+$ Contact-Aware Loss} &  & \textbf{.818} & \underline{.960} & \textbf{.725} & \textbf{.595} & \underline{.383} & \underline{.488} & -- \\
\midrule
\multicolumn{9}{@{}l}{\emph{Planning with the true simulator}} \\
PS & true simulator + planning & .469 & .897 & .323 & .185 & -- & -- & 0 \\
CEM & true simulator + planning & .699 & .974 & .556 & .378 & -- & -- & 8 \\
\bottomrule

%% file: figures/fig_single.tex
\begin{figure*}[t]
\centering
\begin{tikzpicture}
\begin{axis}[resultaxis, name=a, width=9.6cm, height=4.4cm,
  title={(a) Sample efficiency}, xlabel={environment steps ($\times10^3$)}, ylabel={F1},
  xmin=0, xmax=384, ymin=0, ymax=0.9, xtick={0,64,128,192,256,320,384}, restrict x to domain=0:384, ytick={0,0.2,0.4,0.6,0.8},
  legend to name=leg:single, legend columns=7, reverse legend, legend style={draw=none, font=\sffamily\fontsize{8}{9}\selectfont, /tikz/every even column/.append style={column sep=12pt}}]
\foreach \id/\dat/\dir/\sty in {droq/sp_curve_droq/completed/mDroq,cq/sp_curve_crossq_3s/v/mCrossQ,pdv/sp_curve_pdv/v/mPD}{%
  \edef\tmp{\noexpand\addplot[name path=hi\id, draw=none, forget plot] table[x=x,y=hi]{results/\dir/\dat.dat};
  \noexpand\addplot[name path=lo\id, draw=none, forget plot] table[x=x,y=lo]{results/\dir/\dat.dat};
  \noexpand\addplot[\sty, draw=none, fill, fill opacity=0.14, forget plot] fill between[of=hi\id\space and lo\id];}\tmp}
\addplot[slate!80, line width=0.8pt, densely dotted] table[x=x,y=ppo]{results/v/sp_curve_base1.dat};\addlegendentry{PPO}
\addplot[sky!90!black, line width=0.8pt, dash dot dot] table[x=x,y=tdmpc]{results/v/sp_curve_base1.dat};\addlegendentry{TD-MPC2}
\addplot[teal, line width=0.8pt, loosely dashed] table[x=x,y=td3]{results/v/sp_curve_base1.dat};\addlegendentry{TD3}
\addplot[purple, line width=0.8pt, densely dashdotted] table[x=x,y=sac]{results/v/sp_curve_base1.dat};\addlegendentry{SAC}
\addplot[mDroq] table[x=x,y=y]{results/completed/sp_curve_droq.dat};\addlegendentry{DroQ}
\addplot[mCrossQ] table[x=x,y=y]{results/v/sp_curve_crossq_3s.dat};\addlegendentry{CrossQ}
\addplot[mPD] table[x=x,y=y]{results/v/sp_curve_pdv.dat};\addlegendentry{PianoDream}
\draw[black!55, line width=0.5pt, <->, >=stealth] (axis cs:64,0.085) -- (axis cs:64,0.475);
\node[font=\sffamily\fontsize{8}{9}\selectfont, text=black!75, anchor=east, inner sep=1.5pt] at (axis cs:62,0.2) {\res{fig5.k64x}$\times$};
\end{axis}
\begin{axis}[resultaxis, name=c, at={($(a.south east)+(1.3cm,0)$)}, anchor=south west, width=6.4cm, height=4.4cm,
  title={(b) Fewer steps than DroQ}, ylabel={step ratio vs.\ DroQ ($\times$)}, ybar, bar width=10pt, xmajorgrids=false,
  xmin=0.5, xmax=5.5, ymin=0, ymax=9, xtick={1,2,3,4,5}, xticklabels={S23,S2,P2,FS1,Kr8}, ytick={0,2,4,6,8},
  nodes near coords, nodes near coords style={font=\sffamily\fontsize{8}{9}\selectfont, text=black!75, /pgf/number format/.cd, fixed, fixed zerofill, precision=1, assume math mode=true}]
\addplot[bPD] table[x=x,y=y]{results/v/sp_ratio_full.dat};
\draw[black!60, dashed] (axis cs:0.5,1) -- (axis cs:5.5,1);
\end{axis}
\end{tikzpicture}\\[-2pt]
\ref*{leg:single}
\caption{\textbf{Learning individual pieces.} Policies train for 768k steps with 1,638-D observations. \pd, DroQ, and CrossQ use three seeds. \textbf{(a)}~F1 averaged over five pieces during the first half of training; bands show $\pm1$ SD across seeds for the three-seed methods. At 64k steps, \pd's F1 is \res{fig5.k64x} times CrossQ's, as the arrow shows. See \cref{tab:single}b for the three-seed results and \cref{tab:etude} for the other methods' five-piece results. \textbf{(b)}~Bars show geometric mean full-budget step ratios against DroQ across seeds. S23 denotes Beethoven's Sonata No.~23, movement II, S2 Scriabin's Sonata No.~2, movement I, P2 Bach's Partita No.~2, movement VI, FS1 the Allemande from Bach's French Suite No.~1, and Kr8 Schumann's Kreisleriana No.~8. The dashed line marks equal steps.}
\label{fig:single}
\end{figure*}
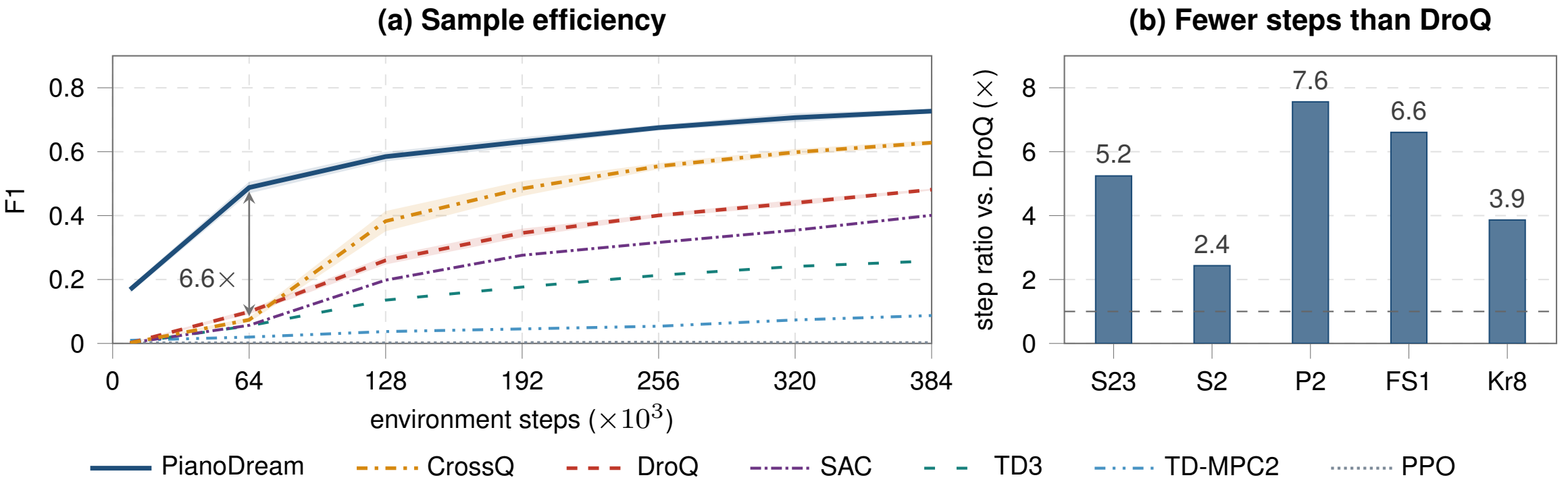

%% file: figures/fig_reuse.tex
\begin{figure*}[t]
\centering
\begin{tikzpicture}
\begin{axis}[resultaxis, name=a, scale only axis, width=3.6cm, height=3.0cm, title={(a) Relabel within reach}, ylabel={Val-10 F1}, ybar=1pt, bar width=9pt, xmajorgrids=false,
  xmin=0.5, xmax=2.5, ymin=0, ymax=0.62, xtick={1,2}, xticklabels={DroQ,PianoDream}, ytick={0,0.2,0.4,0.6},
  legend style={draw=none, fill=none, font=\sffamily\fontsize{8}{9}\selectfont, at={(0.02,0.99)}, anchor=north west, legend columns=1}]
\addplot[bWithout, area legend] table[x=x,y=y]{results/v/xr_relabel_none.dat};\addlegendentry{no relabeling}
\addplot[bWith, area legend] table[x=x,y=y]{results/v/xr_relabel_reach.dat};\addlegendentry{relabeling}
\end{axis}
\begin{axis}[resultaxis, name=b, scale only axis, at={($(a.south east)+(1.45cm,0)$)}, anchor=south west, width=3.0cm, height=3.0cm, title={(b) Fine-tuning on 107 pieces},
  xlabel={DroQ F1}, ylabel={PianoDream F1}, xmin=0.2, xmax=1, ymin=0.2, ymax=1, xtick={0.2,0.6,1}, ytick={0.2,0.6,1}]
\addplot[black!45, dashed, line width=0.7pt, domain=0.2:1, samples=2, forget plot] {x};
\addplot[only marks, mark=*, mark size=1.0pt, navy, opacity=0.6] table[x=x,y=y]{results/v/xr_ft107.dat};
\end{axis}
\begin{axis}[resultaxis, name=c, scale only axis, at={($(b.south east)+(1.45cm,0)$)}, anchor=south west, width=4.6cm, height=3.0cm, title={(c) Adapting to new pieces},
  xlabel={added steps per piece ($\times10^3$)}, ylabel={F1}, xmin=0, xmax=132, ymin=0, ymax=0.92, xtick={0,64,128}, ytick={0,0.2,0.4,0.6,0.8},
  legend style={draw=none, fill=none, font=\sffamily\fontsize{7.5}{8.5}\selectfont, at={(0.99,0.02)}, anchor=south east, row sep=-1.5pt}, legend cell align=left]
\addplot[mDroq, mark=o, mark options={solid}, mark size=1.3pt] table[x=x,y=y]{results/completed/adapt_droq.dat};\addlegendentry{DroQ, pretrained}
\addplot[mCrossQ, mark=triangle*, mark options={solid}, mark size=1.4pt] table[x=x,y=y]{results/v/xr_adapt_crossq.dat};\addlegendentry{CrossQ, pretrained}
\addplot[mPD, mark=*, mark size=1.3pt] table[x=x,y=y]{results/v/xr_adapt_pdv.dat};\addlegendentry{PianoDream, pretrained}
\addplot[navy!70, densely dashed, line width=0.8pt, domain=0:132, samples=2] {\res{tx.v0}};\addlegendentry{PianoDream, from scratch}
\end{axis}
\end{tikzpicture}
\caption{\textbf{Reusing experience across music with 1,638-D observations.} \textbf{(a)}~Val-10 F1 after 3.072M training steps with or without reachable relabeling. Val-10 also guided model selection. \textbf{(b)}~F1 after fine-tuning each method's own generalist for 64k steps on each of its 107 training pieces; each point is one piece, and points above the dashed line are pieces on which \pd scores higher. CrossQ results for (a) and (b) are in \cref{tab:transfer}. \textbf{(c)}~Adaptation to five development pieces left out of pretraining. Added steps exclude the 3.072M-step pretraining. The dashed line shows \pd trained from scratch on each piece for 768k steps.}
\label{fig:reuse}
\end{figure*}
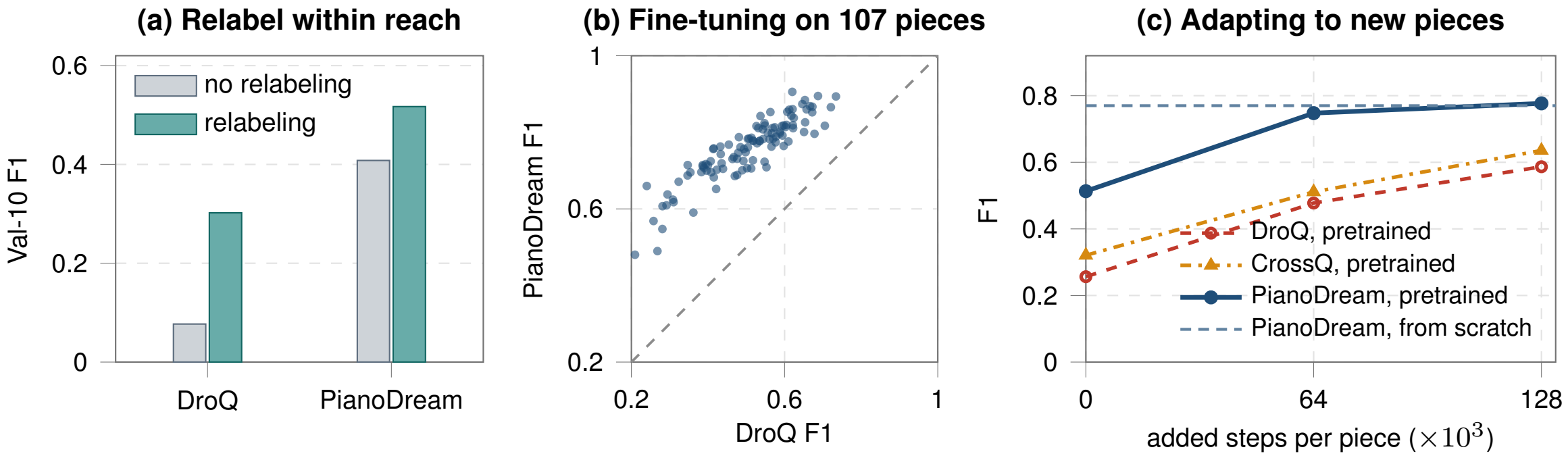

%% file: figures/fig_insights.tex
\begin{figure*}[t]
\centering
\begin{tikzpicture}
\begin{axis}[resultaxis, name=a, scale only axis, width=2.85cm, height=2.8cm, title={(a) Share physics}, xlabel={rollout steps}, ylabel={fingertip error (mm)},
  xmin=0, xmax=16.8, ymin=0, ymax=62, xtick={1,4,8,16}, ytick={0,20,40,60}, clip=false,
  legend style={draw=none, fill=none, font=\sffamily\fontsize{8}{9}\selectfont, at={(0.5,-0.33)}, anchor=north, legend columns=1, row sep=-1pt}]
\addplot[navy!35, line width=1pt] table[x=x,y=n8]{results/v/err_npieces.dat};\addlegendentry{8 pieces}
\addplot[navy!65, line width=1pt] table[x=x,y=n32]{results/v/err_npieces.dat};\addlegendentry{32 pieces}
\addplot[navy, line width=1.2pt] table[x=x,y=n91]{results/v/err_npieces.dat};\addlegendentry{91 pieces}
\addplot[teal, line width=1pt, densely dashed] table[x=x,y=n91all]{results/v/err_npieces.dat};\addlegendentry{91, all data}
\end{axis}
\begin{axis}[resultaxis, name=b, scale only axis, at={($(a.south east)+(1.22cm,0)$)}, anchor=south west, width=2.85cm, height=2.8cm, title={(b) Error growth slows}, xlabel={rollout steps $h$}, ylabel={error growth $e_h/e_1$},
  xmin=0, xmax=16.8, ymin=0.8, ymax=5.2, xtick={1,4,8,16}, ytick={1,2,3,4,5},
  legend style={draw=none, fill=none, font=\sffamily\fontsize{8}{9}\selectfont, at={(0.5,-0.33)}, anchor=north, legend columns=1, row sep=-1pt}]
\addplot[black!45, dashed, line width=0.7pt, domain=1:5.2, samples=2, forget plot] {x};
\foreach \c in {512_1,512_5,1024_1,1024_5,2048_1,2048_5}{\edef\tmp{\noexpand\addplot[navy!70, line width=0.6pt, forget plot] table[x=x,y=y]{results/v/grow_p0_\c.dat};}\tmp}
\foreach \c in {played,distant,proximal}{\edef\tmp{\noexpand\addplot[teal, line width=0.7pt, densely dashed, forget plot] table[x=x,y=y]{results/v/grow_p1_\c.dat};}\tmp}
\addplot[slate, line width=0.9pt, mark=o, mark size=1.2pt, forget plot] table[x=x,y=y]{results/v/grow_single.dat};
\addlegendimage{black!45, dashed, line width=0.7pt}\addlegendentry{$\propto h$}
\addlegendimage{navy!70, line width=0.6pt}\addlegendentry{six models}
\addlegendimage{teal, line width=0.7pt, densely dashed}\addlegendentry{score types}
\addlegendimage{slate, line width=0.9pt, mark=o, mark size=1.2pt}\addlegendentry{other pieces}
\end{axis}
\begin{axis}[resultaxis, name=c, scale only axis, at={($(b.south east)+(1.22cm,0)$)}, anchor=south west, width=2.4cm, height=2.8cm, title={(c) Plan from real states}, ylabel={zero-shot F1}, ybar, bar width=12pt, xmajorgrids=false,
  xmin=0.3, xmax=2.7, ymin=0, ymax=0.7, xtick={1,2}, xticklabels={policy,planning}, xticklabel style={align=center, font=\sffamily\fontsize{8}{9}\selectfont}, ytick={0,0.2,0.4,0.6},
  nodes near coords, nodes near coords style={font=\sffamily\fontsize{8}{9}\selectfont, text=black!75, /pgf/number format/.cd, fixed, fixed zerofill, precision=3, assume math mode=true}]
\addplot[bPD] table[x=x,y=y]{results/v/use_model.dat};
\end{axis}
\begin{axis}[resultaxis, name=d, scale only axis, at={($(c.south east)+(1.22cm,0)$)}, anchor=south west, width=2.85cm, height=2.8cm, title={(d) Keep goals reachable}, xlabel={Val-10 pieces, sorted}, ylabel={fingertip error ratio}, ybar=0pt, bar width=3pt, xmajorgrids=false,
  xmin=0.3, xmax=10.7, ymin=0, ymax=2.4, xtick=\empty, ytick={0,1,2},
  legend style={draw=none, fill=none, font=\sffamily\fontsize{8}{9}\selectfont, at={(0.5,-0.33)}, anchor=north, legend columns=1, row sep=-1pt}]
\addplot[bWithout, area legend] table[x=x,y=y]{results/v/tip_other.dat};\addlegendentry{arbitrary score}
\addplot[bWith, area legend] table[x=x,y=y]{results/v/tip_near.dat};\addlegendentry{reachable score}
\draw[black!60, dashed] (axis cs:0.3,1) -- (axis cs:10.7,1);
\end{axis}
\end{tikzpicture}
\caption{\textbf{Evidence for the four principles.} Lower values indicate smaller errors in panels a and d and slower relative error growth in panel b. \textbf{(a)}~Open-loop fingertip error on 16 test pieces for width-512 models trained on 39,176 transitions from 8, 32, or 91 pieces, and on all 445,627 transitions from 91 pieces; each line averages three seeds. \textbf{(b)}~Growth of the mean fingertip error relative to its one-step value: six models with widths of 512--2,048 and one or five members, on ten test pieces excluded from model training; rollouts of an earlier multi-piece model under original, arbitrary, and reachable scores, from 80 starting states on Val-10; and single-piece models tested on other pieces. The dashed gray line shows error growing in proportion to $h$. \textbf{(c)}~Zero-shot F1 on the five development pieces, which multi-piece training excludes, with the multi-piece policy alone and with test-time planning through its world model. \textbf{(d)}~Eight-step fingertip error after switching scores, relative to the original score, on Val-10. Arbitrary scores come from training pieces and reachable scores from synthetic exercises. Below the dashed line, error is lower than with the original score.}
\label{fig:insights}
\end{figure*}
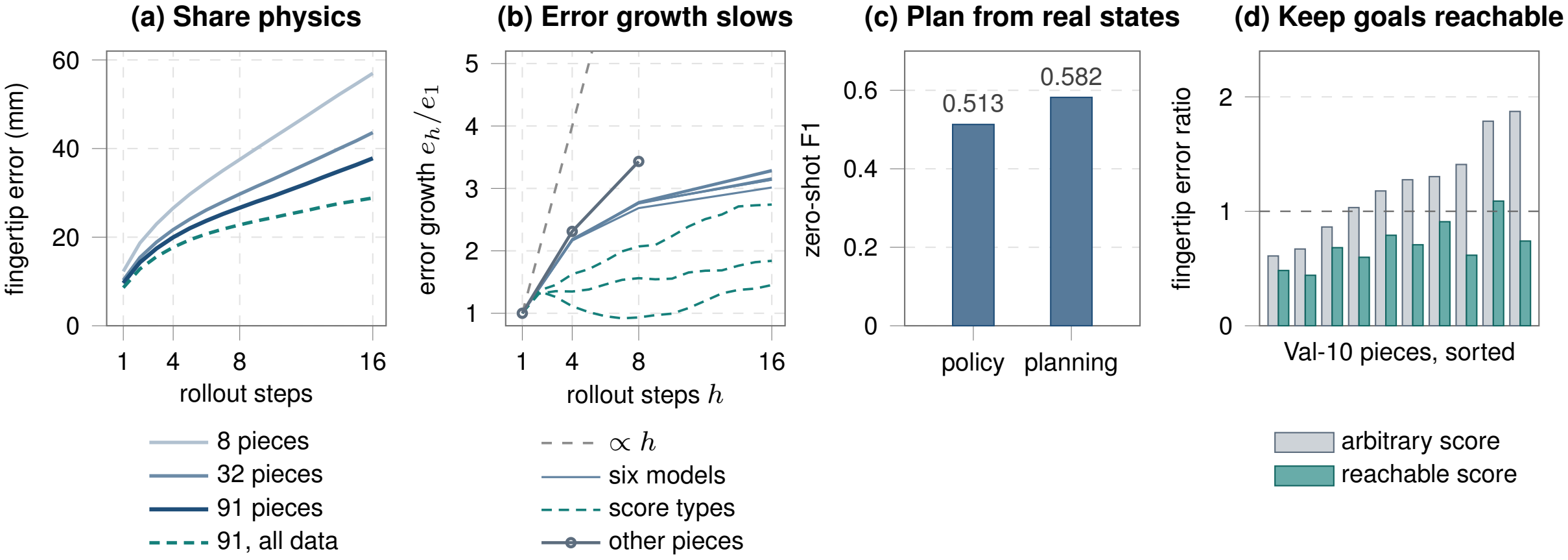

%% file: appendix.tex
\section{Extended Related Work}
\label{app:related}
\textbf{Robotic piano playing.} Early work trained one hand with RL and tactile sensing~\citep{xu2022piano}. After RoboPianist~\citep{zakka2023robopianist}, studies have explored curriculum RL~\citep{abe2024curriculum}, human motion~\citep{wang2024furelise,xu2026music}, real-robot learning and adaptation~\citep{zeulner2025realpiano,xie2026handelbot,chen2026gap}, musical expression~\citep{kim2026cantabile,liang2026expressive}, and broader RL evaluation~\citep{xu2026omnipiano}. Outside piano, PDDM reduces the interaction needed for dexterous manipulation by planning with a learned dynamics model~\citep{nagabandi2019pddm}.

\textbf{Finger assignments.} Annotated datasets such as PIG support the study of piano fingering~\citep{nakamura2020pig}. Recent systems also compute finger assignments online by matching fingertips to active keys through optimal transport~\citep{zhao2024rp1m,chen2025omnipianist,xu2026omnipiano}. \Cref{app:fingering} evaluates \pd with both automatically computed fingerings and online optimal-transport matching, and extends matching to prepare idle fingers for upcoming notes.

\textbf{Gradients through models and simulators.} SVG, MAAC, PWM, and DHMBPO train actors through learned models~\citep{heess2015svg,clavera2020maac,georgiev2025pwm,kubo2025dhmbpo}; MAAC also reports a critic ablation trained only on real data. SHAC differentiates through the simulator itself~\citep{xu2022shac}, and MAGE uses model gradients to train the critic~\citep{doro2020mage}. These categories overlap with latent world models: the original Dreamer also learns its actor through model gradients~\citep{hafner2020dreamer}.

\textbf{Value expansion and our value target.} MVE forms action-value targets from short model rollouts that start at replayed states~\citep{feinberg2018mve}, and STEVE weights rollout horizons by ensemble uncertainty~\citep{buckman2018steve}. \pd's value target follows the same principle of starting at real states, applied to a state value that serves a differentiable actor: the target is the actor's own $\lambda$-return with the actor's horizon. \Cref{prop:replay,thm:imagined} explain the trade-off it makes between the bias of replayed actions and the compounding of model error, and \cref{sec:match} shows why relabeled goals need more care.

\textbf{Relabeling.} Hindsight experience replay~\citep{andrychowicz2017her} and its generalizations~\citep{eysenbach2020rewriting,li2022hindsight} let one transition teach several goals. Model-based variants generate virtual goals~\citep{yang2021mher} or combine relabeling with imagined data~\citep{mccarthy2021imaginary}. On piano, a valid score can still demand an impossible jump, and a replayed action chosen for one score can be a poor choice for another. \pd therefore relabels only with reachable scores, and \cref{sec:match} analyzes how actions and values must match the new goal.

\section{Proofs}
\label{app:proofs}
We use a vector norm for states and compatible induced norms for derivatives.

\subsection{Proof of \texorpdfstring{\cref{thm:main}}{Theorem 1}}
\textbf{Assumptions.} Fix a score sequence and noise, so the closed-loop maps are deterministic. Both trajectories start from the same state $s_0$, which does not depend on $\theta$. In a region containing both trajectories and the line segments between corresponding states, for every step $h$:
\begin{enumerate}\setlength\itemsep{1pt}\setlength\topsep{1pt}
\item $F_h$ and $\hat F_h$ are differentiable, their state derivatives are bounded by $L<1$, and their parameter derivatives are bounded by $b$. The true derivatives $D_sF_h$ and $D_\theta F_h$ are $K_s$- and $K_\theta$-Lipschitz in the state.
\item The policy satisfies $\|D_s\pi_\theta\|\le p_s$ and $\|D_\theta\pi_\theta\|\le p_\theta$.
\item The known reward $r_h(s_{h+1})$ has a gradient bounded by $B_r$ that is $K_r$-Lipschitz. The reference terminal value $V$ satisfies the same conditions with constants $B_V$ and $K_V$. Both values are fixed during differentiation. Assume $\hat V$ is differentiable and the pathwise return gradients admit an integrable envelope locally in $\theta$.
\item For each $h<H$, the distribution $\hat d_{c,h}$ of $(\hat s_h,\hat a_h)$ is absolutely continuous with respect to $\Dr$, with density ratio at most $\kappa_c$. All expectations below are finite.
\end{enumerate}
The constants hold for every $\theta$ in a neighborhood of the current policy. Expectations over initial states and noise use the same samples for both systems. The bounds below justify exchanging differentiation and expectation when the gradient is interpreted as that of the expected objective.

\textbf{Error recursions.} Let $S_h=D_\theta s_h$ be the true sensitivity and $\hat S_h=D_\theta\hat s_h$ the modeled sensitivity denoted by $S_h$ in \cref{eq:anatomy}. Define $e_h=\|\hat s_h-s_h\|$, $\Delta_h=\|\hat S_h-S_h\|$, $\zeta_h=\zeta(\hat s_h,\hat a_h)$, and $\delta_V=\|\nabla\hat V(\hat s_H)-\nabla V(\hat s_H)\|$. We have $e_0=\Delta_0=0$ and $S_0=\hat S_0=0$. Let $M=b/(1-L)$ and $U=1/(1-L)$. The sensitivity recursion $S_{h+1}=D_sF_h(s_h)S_h+D_\theta F_h(s_h)$, and its learned counterpart, give
\begin{equation}
\|S_h\|,\|\hat S_h\|\le M .
\end{equation}
At $\hat s_h$, the chain rule gives
\[
\|D_s\hat F_h-D_sF_h\|\le u_s\,\zeta_h,\qquad \|D_\theta\hat F_h-D_\theta F_h\|\le u_\theta\,\zeta_h,
\]
with $u_s=1+p_s$ and $u_\theta=p_\theta$. Adding and subtracting the true map or derivative at $\hat s_h$ yields
\begin{align}
e_{h+1}&\le L\,e_h+\zeta_h,\label{eq:app-state}\\
\Delta_{h+1}&\le L\,\Delta_h+(MK_s+K_\theta)\,e_h+(Mu_s+u_\theta)\,\zeta_h .\label{eq:app-sens}
\end{align}
For \cref{eq:app-sens}, we use
\[
D_s\hat F(\hat s)\hat S-D_sF(s)S=D_sF(s)(\hat S-S)+[D_s\hat F(\hat s)-D_sF(\hat s)]\hat S+[D_sF(\hat s)-D_sF(s)]\hat S,
\]
where the step index is omitted.

\textbf{Coverage.} Let $Z=\kappa_c\,\mathbb E_{\Dr}[\zeta]$. By assumption 4, $\mathbb E[\zeta_h]\le Z$ for every $h<H$. Summing the geometric recursions gives, for every step,
\begin{equation}
\mathbb E[e_h]\le UZ,\qquad \mathbb E[\Delta_h]\le WZ,\qquad W=U\big[(MK_s+K_\theta)U+Mu_s+u_\theta\big].
\end{equation}
\textbf{Gradient error.} For the reward at step $h$,
\[
\|\nabla r_h(\hat s_{h+1})\hat S_{h+1}-\nabla r_h(s_{h+1})S_{h+1}\|\le B_r\Delta_{h+1}+MK_re_{h+1},
\]
with expected value at most $(B_rW+MK_rU)Z$. The terminal term has error at most $M\delta_V+B_V\Delta_H+MK_Ve_H$. Summing these terms with their discounts, for $0\le\gamma<1$, gives
\begin{equation}
\mathbb E\|\nabla\hat J_{H,c}-\nabla J_{H,c}\|\le\underbrace{\Big[\frac{B_rW+MK_rU}{1-\gamma}+B_VW+MK_VU\Big]}_{C}\kappa_c\,\mathbb E_{\Dr}[\zeta]+\gamma^HM\,\mathbb E[\delta_V].
\end{equation}
The constant $C$ does not depend on $H$. If the constants in assumptions 1--3 are shared by all scores, $C$ does not depend on $c$ either. $\square$

\textbf{Extensions.} \emph{$\lambda$-returns.} Before the end of a piece, $G_0$ in \cref{eq:actor} is a weighted average of $n$-step objectives, with weights $w_n=(1-\lambda)\lambda^{n-1}$ for $1\le n<H$ and $w_H=\lambda^{H-1}$. Applying the theorem to each objective leaves the first term unchanged and replaces the terminal term with its weighted average, $M\sum_{n=1}^H w_n\gamma^n\,\mathbb E[\delta_{V,n}]$, where $\delta_{V,n}$ denotes $\delta_V$ evaluated at step $n$. If the piece ends after $T\le H$ steps, use $T$ in place of $H$ and set the last bootstrap to zero. \emph{Action costs.} A smooth cost $\rho(s,\theta)$, such as the action penalty, adds at most $B_\rho\Delta_h+(MK_{\rho s}+K_{\rho\theta})e_h$ at step $h$. Here, $B_\rho$ bounds $D_s\rho$, and $K_{\rho s}$ and $K_{\rho\theta}$ are the Lipschitz constants of its state and parameter derivatives. This changes only $C$. \emph{Noise.} Reparameterized noise is held fixed during differentiation and averaged afterward. \emph{Action values and entropy.} When a rollout ends with $Q(s,\pi_\theta(s))$, the bound also needs the errors in $\partial_sQ$ and $\partial_aQ$, including their effects through the policy's derivatives. Entropy terms require similar smoothness conditions.

\textbf{Scope.} The assumptions are local; contact switches and clipping can violate smoothness, the rollout distribution must satisfy the coverage assumption, and local contraction is assumed rather than proved for the full hand--key system.

\subsection{Proof of \texorpdfstring{\cref{lem:spring}}{Lemma 1}}
With the same input, the difference $x=(q-q',\dot q-\dot q')$ between two trajectories satisfies $\dot x=Ax$, where
\[
A=\begin{pmatrix}0&1\\-k/m&-\beta/m\end{pmatrix}.
\]
Since $m,\beta,k>0$, both eigenvalues of $A$ have negative real parts. Let $P=\int_0^\infty e^{A^\top t}e^{At}\,dt\succ0$, so $A^\top P+PA=-I$. With $\|x\|_P^2=x^\top Px$,
\[
\frac{d}{dt}\|x\|_P^2=-\|x\|_2^2\le-\frac{\|x\|_P^2}{\lambda_{\max}(P)}.
\]
Over a sampling interval $\Delta t>0$, $\|x\|_P$ is therefore at most $\exp[-\Delta t/(2\lambda_{\max}(P))]$ times its initial value. $\square$

\textbf{Example.} All 88 keys in the RoboPianist model we use (version 1.0.10) have stiffness $2\,\mathrm{N\,m\,rad^{-1}}$, damping $0.05\,\mathrm{N\,m\,s\,rad^{-1}}$, and armature 0.001\,kg\,m$^2$. With armature as the only inertia, the eigenvalues of $A$ are $-25\pm37i$ per second, and the spectral radius over a 50\,ms control step is $e^{-1.25}\approx0.29$. This calculation describes an isolated key with armature inertia alone, without key mass, contact, or policy feedback.

\subsection{Proof of \texorpdfstring{\cref{thm:relabel}}{Theorem 2}}
Let the rows of $X\in\mathbb R^{N\times d}$ and $Y\in\mathbb R^{N\times p}$ be $x_i^\top$ and $y_i^\top$. Least-squares model learning gives $\hat B=(X^\top X)^{-1}X^\top Y$, and the known reward $w_c^\top y$ then has coefficients $\hat Bw_c$. Relabeling every transition and regressing its reward $Yw_c$ on $X$ gives $(X^\top X)^{-1}X^\top(Yw_c)=\hat Bw_c$. The estimators, including their action coordinates, are therefore identical. A known direct action cost adds the same term to both. This proves (i).

Both estimators are unbiased given $X$, with covariance $(w_c^\top\Sigma w_c)(X^\top X)^{-1}$. Let $G=X^\top X/N$ be the normalized Gram matrix. The covariance is then $(w_c^\top\Sigma w_c)G^{-1}/N$. If the $n_c$ transitions have the same normalized Gram matrix, replacing $N$ with $n_c$ multiplies every variance, and hence the mean squared error over the action coordinates, by $N/n_c$. The root-mean-square error increases by $\sqrt{N/n_c}$. $\square$

\subsection{Proof of \texorpdfstring{\cref{thm:imagined}}{Theorem 3}}
Let $\mathcal T_\rho=(1-\rho)\mathcal T+\rho\hat{\mathcal T}$. Both operators, and thus $\mathcal T_\rho$, are $\gamma$-contractions in the supremum norm. Since $V_\rho=\mathcal T_\rho V_\rho$ and $V^\pi=\mathcal TV^\pi$,
\begin{align*}
\|V_\rho-V^\pi\|_\infty
&\le\|\mathcal T_\rho V_\rho-\mathcal T_\rho V^\pi\|_\infty+\|\mathcal T_\rho V^\pi-\mathcal TV^\pi\|_\infty\\
&\le\gamma\|V_\rho-V^\pi\|_\infty+\rho\|\hat{\mathcal T}V^\pi-\mathcal TV^\pi\|_\infty.
\end{align*}
Rearranging gives the result. Replacing $\mathcal T$ and $\hat{\mathcal T}$ with their action-value counterparts proves the statement for $Q$. The bound applies to exact fixed points; function approximation and off-policy sampling add other errors. $\square$

\subsection{Proofs of \texorpdfstring{\cref{prop:valid,prop:replay}}{Propositions 1 and 2}}
\textbf{One-step relabeling in \cref{prop:valid}.} Given $(s,a)$, the context $\tilde c$ is independent of $s'$, so conditioning on $\tilde c$ leaves $s'\sim P(\cdot\mid s,a)$. Because dynamics do not depend on context, this is also the next-state distribution of the task with context $\tilde c$. The next context, reward, and termination are known functions evaluated under $\tilde c$, so the complete one-step transition follows that task. In our implementation, $\tilde c$ depends on the fingertip positions in $s$ and on random sampling, but not on $s'$. $\square$

\textbf{Replay bias in \cref{prop:replay}.} Treat the pair of physical state and score context as one Markov state, and let $\beta$ be its conditional action distribution in replay, including relabeling. Because relabeling preserves the next-state distribution given the state and action, $\mathbb E[r+\gamma V^\pi(s',\tilde c')\mid s,a,\tilde c]=Q^\pi(s,a,\tilde c)$, where $V^\pi=0$ after termination. Averaging over $\beta$ and subtracting $V^\pi$ gives the first identity. In a finite MDP, let $\mathcal T^\beta$ be the Bellman operator of $\beta$. Starting from any bounded function, repeated exact application converges to $V^\beta$, and
\[
(I-\gamma P^\beta)(V^\beta-V^\pi)=\mathcal T^\beta V^\pi-V^\pi=\mathbb E_{a\sim\beta}[A^\pi].
\]
The inverse exists because $\sum_{t\ge0}(\gamma P^\beta)^t$ converges for $\gamma<1$. When replay contains data from a changing policy, $\beta$ is the conditional action distribution of the sampled data, with sufficient coverage. If the input omits information needed to predict what follows, this Markov argument no longer applies. $\square$

\subsection{Numerical Checks and Sensitivity of \texorpdfstring{$L$}{L}}
\label{app:theorychecks}
\textbf{Numerical checks.} We checked the following five results on randomly generated systems.
\begin{itemize}\setlength\itemsep{1pt}\setlength\topsep{1pt}
\item \textbf{\Cref{thm:main}:} the pathwise bound held for all 400 smooth, contracting one-dimensional systems with horizons of 1--32. The largest error was 34\% of the bound, with constants computed on a grid covering both trajectories.
\item \textbf{\Cref{lem:spring}:} all 500 damped springs contracted in the norm defined by $P$.
\item \textbf{\Cref{thm:relabel}:} the two estimators agreed to within $5\times10^{-15}$ in 300 random problems. With $N/n_c=8$ and matching Gram matrices, the estimated mean squared error increased by a factor of 7.97, and its square root by 2.82.
\item \textbf{\Cref{thm:imagined}:} the bounds for $V$ and $Q$ held in all 2,000 random MDPs.
\item \textbf{\Cref{prop:replay}:} both value identities held to within $4\times10^{-14}$ in 500 random MDPs.
\end{itemize}

\textbf{Estimating $L$.} \Cref{tab:lfit} gives the error curves of the six model configurations and the single-piece models in \cref{fig:insights}b. Our main estimates fix $e_1$ at its measured value and minimize the sum of squared \emph{relative} errors. They give $L=0.645$--$0.665$ for the six model configurations. If $e_1$ is also fitted by least squares in millimetres, $L$ rises to 0.70--0.75 and the maximum relative error to 13--19\%. We omit the three score-switching fits from \cref{tab:lfit} because the curves do not follow a common rate and the reachable-score curve is nonmonotonic. These estimates describe prediction errors along particular rollouts. They depend on the fitting method and do not directly measure closed-loop contraction. If $L=0.75$, eight steps at $\gamma=0.97$ would still cover 92\% of the discounted sum of direct effects, but one step would cover only 27\%.

\begin{table}[htbp]
\caption{\textbf{Error growth and fitted $L$.} Errors are mean fingertip distances in millimetres. The first six models were tested on ten pieces excluded from their training. The single-piece models were tested on 20 pairs of different pieces, with 256-frame windows. ``Max.\ error'' is the largest relative fitting error.}
\label{tab:lfit}
\centering\footnotesize\setlength{\tabcolsep}{5pt}
\input{results/v/table_lfit}
\end{table}

\section{Implementation Details}
\label{app:impl}
\textbf{Environment assumptions.} The 310-D state comes directly from the simulator and contains 140 generalized positions, 140 generalized velocities, and 30 fingertip coordinates. The simulated system has no actuator-activation states. Our setup enables gravity compensation and adds no randomization of physical parameters. The world model receives only this state and the action, with no friction, mass, center-of-mass, or sustain-pedal state inputs.

\textbf{Reward.} Let $k_i$ be the normalized depth of key $i$, clipped to $[-0.2,1.2]$. Let $g_i\in\{0,1\}$ mark target keys, $m_f\in\{0,1\}$ mark active fingers, and $p_f$ and $p_f^*$ be fingertip and target positions. We floor each denominator at one. Then
\begin{align*}
r_{\rm tip}&=\tfrac{1}{\max(1,\sum_fm_f)}\textstyle\sum_f m_f\exp(-\|p_f-p_f^*\|/0.05),
&e_{\rm on}&=\tfrac{1}{\max(1,\sum_ig_i)}\textstyle\sum_i g_i(k_i-1)^2,\\
e_{\rm off}&=\textstyle\sum_i(1-g_i)k_i^2,
&e_{\rm act}&=\tfrac{1}{\max(1,\sum_ig_i)}\textstyle\sum_i\big[g_i(1-\varsigma_i)+(1-g_i)\varsigma_i\big],
\end{align*}
where $\varsigma_i=\mathrm{sigmoid}((k_i-0.90)/0.08)$. Distances are in metres; the implementation adds $10^{-6}$ under the square root for numerical stability. Let $\mathcal I$ be the set of idle fingers with an onset in the next four frames. For each $f\in\mathcal I$, let $\tau_f$ be the number of frames until its first onset, and let $p_f^{\rm prep}$ be 15\,mm above that target. The preparation term is $r_{\rm prep}=\frac{1}{\max(1,|\mathcal I|)}\sum_{f\in\mathcal I}0.85^{\tau_f-1}\exp(-\|p_f-p_f^{\rm prep}\|/0.05)$.

\textbf{Single-piece networks and training.} \pd uses one world model, a deterministic actor with a $\tanh$ output, and one state-value network. Each is a multilayer perceptron (MLP) with two hidden layers of 512 units, layer normalization, and SiLU activations. In each training round, eight parallel environments collect 32 steps each. We then update the world model, value, and actor (\cref{tab:hparamsv}). The parallel environments start at evenly spaced points in the piece. The DroQ baseline uses a separate JAX implementation with three hidden layers of 512 units, an action standard deviation that depends on the state, twin dropout critics, and running normalization of the first 310 input dimensions. After an 8,192-step warm-up, it makes one critic, actor, and temperature update per environment step, 759,808 of each over 768k steps. \Cref{tab:baselines} lists how every other baseline differs from this protocol. \pd makes about 71,880 actor, 72,000 value, and 90,150 world-model updates.

\begin{table}[htbp]
\caption{\textbf{Baseline settings.} SAC, TD3, and CrossQ keep DroQ's networks, eight environments, warm-up, and update schedule except where stated. SimbaV2, TD-MPC2, and PPO use their own training loops. Update counts are per 768k-step run; for Learned-Model CEM, the seed is the planner's.}
\label{tab:baselines}
\centering\footnotesize\setlength{\tabcolsep}{5pt}
\begin{tabular}{@{}>{\raggedright\arraybackslash}p{2.4cm}>{\raggedright\arraybackslash}p{1.0cm}>{\raggedright\arraybackslash}p{9.3cm}>{\raggedright\arraybackslash}p{2.8cm}@{}}
\toprule
Method & Seeds & Settings & Updates \\
\midrule
SAC & 0 & DroQ without critic dropout and layer normalization & 759,808 critic and actor \\
TD3 & 0 & Deterministic actor; twin 512-unit critics; exploration noise $\mathcal N(0,0.1^2)$; target smoothing $\mathrm{clip}(\mathcal N(0,0.2^2),-0.5,0.5)$; policy delay 2 & 759,808 critic, 379,904 actor \\
CrossQ & 0, 1, 2 & No target critics; BatchRenorm layers; actor of $512\times512$ and twin critics of $2048\times2048$; one forward pass over current and next states; Adam with $\beta_1{=}0.5$ and learning rate $3\times10^{-4}$; policy delay 3 & 759,808 critic, 253,269 actor \\
Learned-Model CEM & 777 & True-simulator CEM planner run inside the frozen seed-0 \pd world models: horizon 8, truncated at the end of the piece; 64 samples, 8 elites, 4 iterations; AR(1) noise with $\rho{=}0.75$; 310-D physical state and phase-indexed reward; one environment & none \\
SimbaV2 & 0 & Official implementation with its default single-environment hyperparameters & official schedule \\
TD-MPC2 & 0 & Official implementation with the default 5M-parameter model; planning horizon 3; MPPI with 6 iterations, 512 samples, and 64 elites; batch 256; learning rate $3\times10^{-4}$; one environment; learns its own reward model from the scalar reward & official schedule \\
PPO & 0 & PPO-Clip; separate actor and value MLPs with GELU layers of 1,024 and 256 units; $8\times64$ transitions per round; 10 epochs of two minibatches of 256; $\gamma{=}0.99$, GAE $\lambda{=}0.95$, clip ratio 0.2; learning rate $3\times10^{-4}$ & 30,000 joint \\
\bottomrule
\end{tabular}
\end{table}

\begin{table}[htbp]
\caption{\textbf{\pd settings for a single piece.}}
\label{tab:hparamsv}
\centering\footnotesize\setlength{\tabcolsep}{6pt}
\begin{tabular}{@{}ll@{}}
\toprule
Setting & Value \\
\midrule
Policy observation & 1,638-D \\
Data collection per round & 8 environments $\times$ 32 steps \\
Replay capacity & 200,000 transitions \\
World-model updates per round & 30 (60 in each of the first 5 rounds); batch 256; learning rate $3\times10^{-4}$ \\
Value updates per round & 24; batch 256; learning rate $3\times10^{-4}$; target update rate 0.01 \\
Value target & $\lambda$-return ($\lambda{=}0.95$) over the actor's horizon, from replayed states \\
Actor updates per round & 24 after the first 5 rounds; batch 128; learning rate decays from $10^{-4}$ to $10^{-5}$ \\
Rollout length & 4 for the first 50 rounds, then 8 \\
Discount and $\lambda$ & 0.97 and 0.95 \\
Exploration noise (SD) & decays from 0.20 to 0.03 \\
Gradient-norm clipping & Model 10, value 10, actor 1 \\
Optimizer & Adam \\
\bottomrule
\end{tabular}
\end{table}

\textbf{Multi-piece settings.} The main 1,638-D multi-piece study trains one policy for 3.072M steps on 107 pieces plus synthetic exercises, with reachable relabeling. It uses five dynamics models with two hidden layers of 1,024 units, actor and value networks with the same hidden layers, a disagreement penalty of 0.05, and rollouts of 4 steps for the first 50 rounds and 12 afterward. In rollouts, the next state is the average of the five predictions. Each round of 256 environment steps includes 60 world-model updates, 48 value updates and, after the first five rounds, 48 actor updates. The 1,638-D DroQ baseline uses three hidden layers of 512 units and one update per environment step. We also tested DroQ with 1,024-unit layers and twice as many updates for 768k steps without relabeling: Val-10 F1 moved from 0.053 to 0.060 ($+$0.007, below our pre-set 0.015 selection threshold), so we kept the standard DroQ configuration. For the expanded multi-piece comparison (\cref{tab:transfer,app:multi}), we also train CrossQ, SimbaV2, and TD-MPC2 (seed 0) and two further DroQ seeds (seeds 1 and 2) under the same 1,638-D observation, training repertoire, reachable relabeling rule, and 3.072M-step budget, plus a CrossQ no-relabeling control (seed 0, 3.072M steps, 32 parallel environments of 8 steps, with relabeling disabled). SimbaV2 and TD-MPC2 use single-environment steps with online reachable relabeling in replay. In pretraining, TD-MPC2 uses $\gamma{=}0.95$. During 5-piece adaptation, the original TD-MPC2 recipe transfers its single-piece schedule: horizon-scaled discount ($\gamma\in[0.984,0.991]$), $5L+1$ random warm-up steps (where $L$ is the piece length in frames, with $5L>1000$ for all five development pieces), an initial burst of $5L$ updates, and one update per step thereafter. Because F1 under this schedule fell below the zero-shot score at 64k, we also run a joint sensitivity recipe that keeps $\gamma{=}0.95$, plans with the pretrained policy from step 1 during the five-episode buffer fill ($5L$ steps), and runs one update per step thereafter without an initial burst ($128{,}000 - 5L$ total updates). \Cref{tab:variants} compares the main \pd versions. The single-piece \pd-Q runs use the 1,638-D input and simpler MLPs.

\textbf{\pd-Q.} This single-piece variant learns twin action values from real transitions, using critic dropout and entropy regularization~\citep{hiraoka2022droq,haarnoja2018sac}, with $\gamma=0.80$. It uses five dynamics models, assigns key-state errors five times the weight of other errors, subtracts a 0.05 disagreement penalty, and differentiates rewards and $Q$ values over four-step rollouts. A mixing weight $\lambda_Q$ combining the model return with the $Q$ value follows the schedule in \cref{tab:hparams}. It makes 64 $H{=}4$ and 192 $H{=}0$ actor updates and 256 critic updates per 256 environment steps. During rollouts, we compute each model's reward before averaging and take the next state from one randomly selected model.

\textbf{Reachability index.} The index groups score positions by each hand's first target finger and lateral position. Given the current fingertips, it samples candidates from nearby groups and checks every finger with a press or hover target over the next four frames, as in \cref{eq:reach}. It excludes windows that run past the end of a piece or assign the same position to two fingers. Candidates are sampled uniformly from the distinct valid positions. Relabeling is attempted for half of the sampled states, so the final relabeled fraction can be lower.

\begin{table}[htbp]
\caption{\textbf{\pd-Q settings for a single piece.}}
\label{tab:hparams}
\centering\footnotesize\setlength{\tabcolsep}{4pt}
\begin{tabular}{@{}ll@{}}
\toprule
Setting & Value \\
\midrule
World model & 5 members, 2 hidden layers of 512 \\
World-model updates per 256 steps & 30 (60 for each of the first 5 rounds) \\
Normalized key loss weight and disagreement penalty & 5 and 0.05 \\
Policy observation & 1,638-D \\
Actor and critic networks & MLP, 2 hidden layers of 512 \\
Critic dropout and target update rate & 0.01 and 0.005 \\
Discount and target entropy & 0.80 and $-45$ \\
Critic updates per 256 steps & 256 \\
Actor updates per 256 steps & 64 ($H{=}4$) $+$ 192 ($H{=}0$) \\
$\lambda_Q$ schedule after warm-up & 0.25 $\to$ 0.85 over 100 rounds, then cosine to 0.25 \\
Batch size and Adam learning rate & 256 and $3\times10^{-4}$ \\
Random-action warm-up & 8,192 steps \\
Parallel environments & 8 $\times$ 32 steps \\
Relabeling & none \\
Synthetic exercises & none \\
\bottomrule
\end{tabular}
\end{table}

\begin{table}[htbp]
\caption{\textbf{Main differences between versions.} All use the 1,638-D policy observation, score-independent dynamics, analytic kinematics, differentiable score rewards that include preparation, and critics trained at real replayed states. For \pd-C, the model $\lambda$-return value target applies to single-piece training and multi-piece pretraining; its downstream 5-piece adaptation and 107-piece fine-tuning use one-step replay targets.}
\label{tab:variants}
\centering\footnotesize\setlength{\tabcolsep}{4pt}
\begin{tabular}{@{}lcccc@{}}
\toprule
& \makecell{\textbf{\pd}\\single piece} & \makecell{\textbf{\pd}\\multi-piece} & \makecell{\pd-C\\single / multi} & \makecell{\pd-Q\\single piece} \\
\midrule
Critic & state value $V$ & state value $V$ & state value $V$ & twin $Q$ with dropout \\
Value target & model $\lambda$-return & model $\lambda$-return & model $\lambda$-return & one-step replay \\
Dynamics models & 1 & 5 & 1 / 5 & 5 \\
Rollout length & 4, then 8 & 4, then 12 & 4, then 8 / 12 & 4 or 0 \\
Discount & 0.97 & 0.97 & 0.97 & 0.80 \\
Actor & deterministic $+$ noise & deterministic $+$ noise & deterministic $+$ noise & stochastic, entropy \\
Actor updates per 256 steps & 24 & 48 & 24 / 48 & 64 ($H{=}4$) $+$ 192 ($H{=}0$) \\
Key-contact loss & no & no & yes & no \\
Higher key loss weight & no & no & no & yes \\
Disagreement penalty & no & yes & no / yes & yes \\
Reachable relabeling & no & yes & no / yes & no \\
\bottomrule
\end{tabular}
\end{table}

\section{Data and Evaluation}
\label{app:data}
\textbf{Pieces.} Multi-piece training uses 107 pieces. We select multi-piece settings on Val-10, which contains ten other pieces totaling 5,942 frames. The 12 ETUDE-12 pieces are excluded from multi-piece training, but were used during development:
\begin{itemize}\setlength\itemsep{1pt}\setlength\topsep{1pt}
\item \emph{Five development pieces} totaling 2,163 frames were used to develop the single-piece method. Multi-piece experiments also evaluated them repeatedly, including at intermediate checkpoints.
\item \emph{Seven additional pieces} totaling 5,624 frames were used in a 14-piece study that compared an earlier three-stage method with DroQ, and multi-piece policies were evaluated on them at the end of training. They were not used to develop the current single-piece method.
\end{itemize}
We selected \pd after comparing it with \pd-Q on development results, because it is simpler and reaches a higher mean final F1. \Cref{tab:etude} adds pieces outside its development.

\textbf{Ten held-out pieces.} Eleven candidates were selected from the remaining repertoire using only piece names, musical works, and lengths. One candidate, the first movement of Beethoven's Sonata No.\ 21, was removed because it shares an eight-note passage with a screened source. The other ten pieces have 6,479 frames in total, and all have valid human fingerings. The duplicate screen covered the 107 training pieces, Val-10, ETUDE-12, and all synthetic exercises with at least eight notes (excluding 6,748 shorter drills), finding no matching eight-note passage or prior training use for the ten retained pieces. We did not use these pieces to select settings; an earlier \pd version with one-step value targets was evaluated once before finalizing the value target. Each reachable-relabeled generalist in \cref{tab:transfer,tab:transfer-full} was evaluated once on these ten pieces with fixed weights and code, whereas no-relabeling controls and distillation students are not evaluated on this split. Averaged by musical work instead of by piece, F1 is \res{xr.tnew.work} for \pd and \res{e11.droq.work} for DroQ.

\subsection{Metrics and Evaluation}
\label{app:protocol}
\textbf{Metrics.} We compute F1 in each frame and average it over the piece; a silent frame with no false presses scores one. Precision and recall use total counts over the piece, so F1 is not their harmonic mean. Onset rate is the number of target notes pressed in their first frame, divided by all target notes. False presses, reported for \pd-Q, are wrongly pressed keys summed over frames and expressed per 100 frames, equivalent to 5\,s. This is a count, not a percentage, and can exceed 100. We compute each metric per piece, then average over pieces with equal weight.

\textbf{Comparisons.} We use the final checkpoint at the specified budget for each endpoint comparison. A run reaches an F1 target if any of its 13 fixed evaluations does; where stated, we also count runs that meet the target at the final evaluation. \pd and DroQ runs are paired by piece and seed. Paired step ratios use fixed evaluations without interpolation. \Cref{fig:teaser}a instead compares interpolated median crossing times. The strict ratio accounts for cases where DroQ reaches its final score before the end of the budget. No single-piece \pd or \pd-Q run misses its paired DroQ target. \pd updates its model and value after every 256 environment steps and starts actor updates after five rounds, whereas DroQ makes eight updates of each type after every eight steps once its 8,192-step warm-up ends. At the first evaluation after 8,192 steps, DroQ has therefore not been updated, so we exclude it as a crossing checkpoint but use it as the first interpolation endpoint in \cref{fig:teaser}a. Because hardware differed or was shared across runs, our main comparisons concern sample efficiency; \cref{app:compute} adds a controlled timing on one GPU.

\textbf{Seeds and baselines.} Across the paper, three-seed evaluations use seeds 0, 1, and 2, while single-run evaluations use seed 0 for all trained policies (including ETUDE-12 single-run tables, single-run ablations, local stability, one-step false-press diagnosis, and single-run multi-piece zero-shot, no-relabeling, planning, adaptation, fine-tuning, and distillation runs) and seed 777 for all planners (true-simulator PS, CEM, and Learned-Model CEM, which uses frozen seed-0 \pd world models). On the five development pieces, \pd, \pd-C, DroQ, and CrossQ use three seeds, and the other trained baselines use seed 0 (\cref{tab:baselines}). SimbaV2 and TD-MPC2 train in one environment. Endpoint evaluations were verified with independent fresh-process replays.

\textbf{Design and reuse experiments.} The $H{=}1$ variant retains one-step model gradients. In fine-tuning and adaptation, each method starts from its own pretrained policy, so we compare complete pipelines. The networks, horizons, and model ensembles of adapted and from-scratch policies also differ. The 107-piece results cover training pieces: each method starts from its own seed-0 reachable-relabeled generalist and fine-tunes for 64k steps per piece. For distillation, each 107-expert set collects 16 trajectories per piece (1,712 trajectories total, using clean expert actions as labels), and offline students (flow matching, diffusion policy, and transformer behavior cloning) train on four-frame histories of 670-D observations (16 epochs and 70,832 updates for the CrossQ students), select their execution stride on Val-10, and are evaluated zero-shot on the five development pieces (plus the seven additional ETUDE-12 pieces as a secondary check). The \res{x.floor.n} single-piece policies in \cref{sec:reuse} comprise \res{x.floor.nmb} from an earlier version of our model-based method and \res{x.floor.ndroq} from DroQ; each plays every development piece it was not trained on, and we report the best F1 per piece.

\FloatBarrier
\section{Mechanism and Design Studies}
\label{app:mechanism}

\textbf{Training pieces and prediction error.} We use 1,712 trajectories from piece-specific \pd experts on 107 pieces. We set aside 16 test pieces with a fixed hash and train width-512 models on 1, 8, 32, or 91 of the others. We use three nested subsets for 1, 8, and 32 pieces and three training seeds for 91. One comparison uses 4,897 transitions per piece. The others keep the total fixed at 4,897 or, for 8, 32, and 91 pieces, 39,176. The larger total reduces repeated use of the same data from about 1,568 to 196 times per transition over 30,000 updates. Controls at 8 and 91 pieces add the 968-D current and upcoming key goals as input. We report prediction errors for 1--16 steps on the same 16 test pieces. With only 4,897 transitions in total, about 54 per piece when spread over 91 pieces, the one-step error falls from \res{e1.n1.t4897.score0.h1} to \res{e1.n91.t4897.score0.h1}\,mm as the training set expands from one piece to 91. The 16-step error, however, rises from \res{e1.n1.t4897.score0.h16} to \res{e1.n91.t4897.score0.h16}\,mm, so more pieces help long-horizon prediction only when each piece contributes enough data. Because these 16 pieces are held out from world-model fitting rather than from expert collection, this study evaluates dynamics prediction rather than zero-shot control.

\textbf{Local stability.} We perturb 160 states visited by the five final single-piece \pd policies with seed 0, sampling 32 states per development piece. In each piece, 16 states are near a new key press, and the other 16 are the farthest from one. Even these are only 1--5 frames from the nearest new press and may have keys held, so we do not treat them as contact-free. Each perturbation follows one of eight fixed random directions in the normalized state after dividing positions by joint ranges floored at 0.05 and velocities by 10. Each coordinate is scaled by $c\,e_i$, where $e_i$ is the median one-step error of the single-piece world models on that coordinate over the 160 states and $c\in\{0.25,1,4\}$. From each perturbed state, we run 16 steps with either the recorded actions or policy feedback, for 125,440 simulator steps in total (including 2,560 unperturbed reference steps). The states are taken from a recorded replay of each final policy, and $e_i$ is computed with its own world model. The primary analysis excludes perturbations that deepen a contact penetration by more than 5\,mm. The excluded shares are \res{e2.excl.small}\%, \res{e2.excl.model}\%, and \res{e2.excl.large}\% in order of increasing perturbation size. Including these trajectories still gives median ratios below one at $4\times$, namely \res{e2.near.large.all.pol.r16} near presses and \res{e2.far.large.all.pol.r16} farther away. \Cref{tab:e2} reports the distances over all hand and key coordinates. The main text compares median distances at steps 1 and 16; the table instead divides each trajectory's step-16 distance by its initial distance. Under policy feedback, the median ratios near and farther from new presses are \res{e2.near.model.pol.r16} and \res{e2.far.model.pol.r16} at $1\times$, respectively, and \res{e2.near.large.pol.r16} and \res{e2.far.large.pol.r16} at $4\times$. This study tests nearby states, not global contraction.

\begin{table}[htbp]
\caption{\textbf{Local stability with recorded actions and policy feedback.} The primary analysis uses 160 states, eight directions, and 16 steps. Distances are measured from the unperturbed trajectory over all hand and key coordinates, in normalized units. The ratio is the median of the distance at step 16 divided by the initial distance; ``Contracting'' is the share of trajectories whose step-16 distance is below the initial one.}
\label{tab:e2}
\centering\footnotesize\setlength{\tabcolsep}{4.5pt}
\input{results/v/table_e2}
\end{table}

\textbf{Rollout length and value targets.} Both studies use the first three development pieces in \cref{tab:perpiecev}. The value-target study compares \pd's target with the one-step target $r(s',a;c)+\gamma\bar V(s',c')$ on replayed transitions, with three seeds; both critics sample batches of 256 real states from replay and use the same reward, discount, target network, and 24 value updates per round. The two targets differ in action source, next state, and return length, so we do not attribute the difference to model error alone. \Cref{tab:ablation} uses seed 0 for all settings. We also evaluated $H=1$, $H=4$, $H=8$, and removal of preparation with three seeds each. In the rollout study, every setting uses $\min(4,H)$ steps in the first 50 rounds, and the value target always uses the actor's rollout length.

\textbf{Preparation and rollout length together.} On the same three pieces with seed 0, this variant removes the preparation term and uses $\min(4,H)$ steps for the first 50 rounds and then $H{=}16$, for both the actor and the value target. Everything else matches \pd. It lowers mean F1 from \res{e10.mean} to \res{e12.mean}, a drop of \res{e12.newdiffabs}, with lower F1 on all three pieces.

\textbf{Additional single pieces.} We trained \pd and DroQ on the seven additional ETUDE-12 pieces with seed 0, for 768k steps and with the settings used on the five development pieces, without changing the step budget for longer pieces. \Cref{tab:e9} gives final F1 and steps to DroQ's final score for every piece. The baselines and the true-simulator planners were run on the same pieces with the settings used on the development pieces; \cref{tab:e9all} gives their final F1.

\FloatBarrier
\section{Detailed Single-Piece Results}
\label{app:results}
\Cref{tab:perpiecev,tab:runsv} give \pd's results by piece and for every seed. Steps are the first fixed evaluation at which a run reaches its paired DroQ target, without interpolation. Across 15 pairs, the median full-budget step ratio is \res{tx.ratio.med}, with a range of \res{tx.ratio.min} to \res{tx.ratio.max}.

\begin{table}[htbp]
\caption{\textbf{\pd and DroQ by piece} after 768k steps with 1,638-D observations. F1 is mean$\pm$SD over three seeds; step ratios are geometric means over the same seeds.}
\label{tab:perpiecev}
\centering\footnotesize\setlength{\tabcolsep}{8pt}
\begin{tabular}{@{}lcccc@{}}
\toprule
& \multicolumn{2}{c}{Final F1} & \multicolumn{2}{c}{Step ratio vs.\ DroQ} \\
\cmidrule(lr){2-3}\cmidrule(l){4-5}
Piece & DroQ & \pd & Full budget & Strict \\
\midrule
Beethoven, Sonata 23, II & \res{vp.s23.droq} & \res{vp.s23.v} & \res{vp.s23.ratio} & \res{vp.s23.strict} \\
Scriabin, Sonata 2, I & \res{vp.s2.droq} & \res{vp.s2.v} & \res{vp.s2.ratio} & \res{vp.s2.strict} \\
Bach, Partita 2, VI & \res{vp.p2.droq} & \res{vp.p2.v} & \res{vp.p2.ratio} & \res{vp.p2.strict} \\
Bach, French Suite 1, Allemande & \res{vp.fs1.droq} & \res{vp.fs1.v} & \res{vp.fs1.ratio} & \res{vp.fs1.strict} \\
Schumann, Kreisleriana 8 & \res{vp.kr8.droq} & \res{vp.kr8.v} & \res{vp.kr8.ratio} & \res{vp.kr8.strict} \\
\bottomrule
\end{tabular}
\end{table}

\begin{table}[htbp]
\caption{\textbf{Every \pd and DroQ run on the five development pieces.} The target is the final F1 of the DroQ run with the same piece and seed.}
\label{tab:runsv}
\centering\scriptsize\setlength{\tabcolsep}{7pt}
\input{results/v/table_runs_v}
\end{table}

\textbf{Development and additional pieces.} Five of the 12 ETUDE-12 pieces were used while developing the current single-piece method. On the other seven, every learned policy was trained with unchanged settings, including the 768k-step budget, and the three planners were run with the same settings. The seven additional pieces span 492--1,079 frames, compared with 313--585 for the five development pieces. \pd's advantage carries over and grows (\cref{tab:etude,tab:e9}): it wins on all seven pieces and raises mean F1 from \res{e9.droq.seven.tx} to \res{e9.v.seven.tx}, a gain of \res{e9.diff.tx}. The full-budget and strict step ratios are \res{e9.ratio} and \res{e9.strict}, respectively. On \res{e9.n64} of the seven pieces, \pd reaches DroQ's final F1 in 64k steps. Recall rises from \res{e9.droq.rec} to \res{e9.v.rec} and onset rate from \res{e9.droq.onset} to \res{e9.v.onset}, $\res{e9.onset.mult}\times$ as high, with precision rising from \res{e9.droq.prec} to \res{e9.v.prec}. Planning with the true simulator does not close the gap on the seven additional pieces: CEM reaches \res{a7tx.cem.f1} and PS \res{a7tx.ps.f1}, and \pd scores higher than both on every piece (\cref{tab:e9all}). As on the development pieces, Learned-Model CEM and PPO score lower, with mean F1 of \res{a7tx.lmcem.f1} and \res{a7tx.ppo.f1}, respectively.

\begin{table}[htbp]
\caption{\textbf{Mean F1 on development and additional pieces after 768k training steps.} Single run per piece (\cref{app:protocol}). The seven additional pieces were not used to develop the current single-piece method (\cref{app:data}); per-piece results are in \cref{tab:e9,tab:e9all}.}
\label{tab:etude}
\centering\footnotesize\setlength{\tabcolsep}{3.5pt}
\begin{tabular}{@{}lccc@{}}
\toprule
Method & \makecell{Development\\(5 pieces)} & \makecell{Additional\\(7 pieces)} & \makecell{All\\(12 pieces)} \\
\midrule
\input{results/v/table_etude_all}
\end{tabular}
\end{table}

\begin{table}[htbp]
\caption{\textbf{The seven additional ETUDE-12 pieces} after 768k steps (single run per piece; \cref{app:protocol}). The target is the final F1 of the DroQ run on the same piece; steps are first fixed evaluations, without interpolation.}
\label{tab:e9}
\centering\scriptsize\setlength{\tabcolsep}{5pt}
\input{results/v/table_e9}
\end{table}

\begin{table*}[htbp]
\caption{\textbf{Final F1 for base \pd, external baselines, and planners on all 12 ETUDE-12 pieces.} Single run per piece after 768k training steps (\cref{app:protocol}). Learned-Model CEM uses \pd's frozen single-piece world models. Bold marks the best trained policy on each piece; \cref{tab:contact12} reports three-seed results for \pd and \pd-C across all 12 pieces.}
\label{tab:e9all}
\centering\scriptsize\setlength{\tabcolsep}{4pt}
\input{results/v/table_e9all}
\end{table*}

\subsection{\texorpdfstring{\pd-Q: Complete Results}{PianoDream-Q: Complete Results}}
\label{app:mix}
\pd-Q keeps the score-independent physics, score-aware goals, and critics trained on real transitions, but learns twin action values, uses a lower discount factor, and mixes model-gradient updates ($H{=}4$) with $Q$-gradient updates ($H{=}0$). Mean precision is \res{mix.prec.tx} for \pd-Q and \res{tx.v.prec} for \pd. Across the 15 runs, \pd has higher mean F1 at each fixed evaluation. \Cref{tab:variants} summarizes the main differences. \Cref{tab:perpiece,tab:seedsingle} summarize \pd-Q by piece and seed, and \cref{tab:runmatch,tab:runtargets} list every run. \pd-Q achieves mean F1 0.704 versus 0.583 for DroQ, a gain of $0.121\pm0.020$, and finishes higher than DroQ in all 15 pairs. The full-budget and strict step ratios are \res{mix.ratio.tx} and \res{mix.strict.tx}, respectively. Averaged geometrically across pieces, the full-budget ratio is at least $3.29$ for every seed; averaged across seeds, it is lowest on Kreisleriana No.~8, at $1.97$. Its mean F1 reaches 0.603 at 192k steps, peaks at 0.718 at 576k, and ends at 0.704. Twelve \pd-Q runs reach F1 0.7 at some point, and eight finish above it. Precision, recall, and onset rate are \res{sp.pd.prec}, \res{sp.pd.rec}, and \res{sp.pd.onset}, compared with \res{sp.droq.prec}, \res{sp.droq.rec}, and \res{sp.droq.onset} for DroQ. False presses average \res{sp.pd.false} per 100 frames, compared with \res{sp.droq.false} for DroQ. \pd finishes above \pd-Q in \res{mix.wins} pairs. In the following tables, steps are first fixed evaluations, with no interpolation, and ``$>$768'' marks a miss.

\begin{table}[htbp]
\caption{\textbf{\pd-Q by piece} after 768k steps with 1,638-D observations. Final F1 is mean$\pm$SD over three seeds; step ratios are geometric means over the same seeds.}
\label{tab:perpiece}
\centering\footnotesize\setlength{\tabcolsep}{8pt}
\begin{tabular}{@{}lcccc@{}}
\toprule
& \multicolumn{2}{c}{Final F1} & \multicolumn{2}{c}{Step ratio vs.\ DroQ} \\
\cmidrule(lr){2-3}\cmidrule(l){4-5}
Piece & DroQ & \pd-Q & Full budget & Strict \\
\midrule
Beethoven, Sonata 23, II & \res{pp.s23.droq} & \res{pp.s23.pd} & \res{pp.s23.ratio} & \res{pp.s23.strict} \\
Scriabin, Sonata 2, I & \res{pp.s2.droq} & \res{pp.s2.pd} & \res{pp.s2.ratio} & \res{pp.s2.strict} \\
Bach, Partita 2, VI & \res{pp.p2.droq} & \res{pp.p2.pd} & \res{pp.p2.ratio} & \res{pp.p2.strict} \\
Bach, French Suite 1, Allemande & \res{pp.fs1.droq} & \res{pp.fs1.pd} & \res{pp.fs1.ratio} & \res{pp.fs1.strict} \\
Schumann, Kreisleriana 8 & \res{pp.kr8.droq} & \res{pp.kr8.pd} & \res{pp.kr8.ratio} & \res{pp.kr8.strict} \\
\bottomrule
\end{tabular}
\end{table}

\begin{table}[htbp]
\caption{\textbf{\pd-Q by seed.} Final F1 is averaged over five pieces; the difference is \pd-Q minus DroQ. The last column is the geometric mean of the five full-budget step ratios. The summary row gives mean$\pm$SD for F1 and its paired difference, and the overall geometric mean for the ratio.}
\label{tab:seedsingle}
\centering\footnotesize\setlength{\tabcolsep}{8pt}
\begin{tabular}{@{}lcccc@{}}
\toprule
Seed & DroQ F1 & \pd-Q F1 & Paired difference & Full-budget ratio \\
\midrule
0 & \res{ss.0.droq} & \res{ss.0.pd} & \res{ss.0.diff} & \res{ss.0.ratio} \\
1 & \res{ss.1.droq} & \res{ss.1.pd} & \res{ss.1.diff} & \res{ss.1.ratio} \\
2 & \res{ss.2.droq} & \res{ss.2.pd} & \res{ss.2.diff} & \res{ss.2.ratio} \\
\midrule
Summary & \res{ss.all.droq} & \res{ss.all.pd} & \res{ss.all.diff} & \res{ss.all.ratio} \\
\bottomrule
\end{tabular}
\end{table}

\begin{table}[htbp]
\caption{\textbf{Every \pd-Q run: final F1 and steps to the paired target.} The target is the final F1 of the DroQ run with the same piece and seed. Steps are in thousands.}
\label{tab:runmatch}
\centering\scriptsize\setlength{\tabcolsep}{7pt}
\begin{tabular}{@{}lcccccccc@{}}
\toprule
& & \multicolumn{3}{c}{Final F1} & \multicolumn{2}{c}{Steps to target} & \multicolumn{2}{c}{Step ratio} \\
\cmidrule(lr){3-5}\cmidrule(lr){6-7}\cmidrule(l){8-9}
Piece & Seed & DroQ & \pd-Q & Difference & DroQ & \pd-Q & Full budget & Strict \\
\midrule
Sonata 23, II & 0 & \res{run.s23.0.droq} & \res{run.s23.0.pd} & \res{run.s23.0.diff} & \res{run.s23.0.mdroq} & \res{run.s23.0.mpd} & \res{run.s23.0.full} & \res{run.s23.0.strict} \\
 & 1 & \res{run.s23.1.droq} & \res{run.s23.1.pd} & \res{run.s23.1.diff} & \res{run.s23.1.mdroq} & \res{run.s23.1.mpd} & \res{run.s23.1.full} & \res{run.s23.1.strict} \\
 & 2 & \res{run.s23.2.droq} & \res{run.s23.2.pd} & \res{run.s23.2.diff} & \res{run.s23.2.mdroq} & \res{run.s23.2.mpd} & \res{run.s23.2.full} & \res{run.s23.2.strict} \\
\addlinespace[2pt]
Sonata 2, I & 0 & \res{run.s2.0.droq} & \res{run.s2.0.pd} & \res{run.s2.0.diff} & \res{run.s2.0.mdroq} & \res{run.s2.0.mpd} & \res{run.s2.0.full} & \res{run.s2.0.strict} \\
 & 1 & \res{run.s2.1.droq} & \res{run.s2.1.pd} & \res{run.s2.1.diff} & \res{run.s2.1.mdroq} & \res{run.s2.1.mpd} & \res{run.s2.1.full} & \res{run.s2.1.strict} \\
 & 2 & \res{run.s2.2.droq} & \res{run.s2.2.pd} & \res{run.s2.2.diff} & \res{run.s2.2.mdroq} & \res{run.s2.2.mpd} & \res{run.s2.2.full} & \res{run.s2.2.strict} \\
\addlinespace[2pt]
Partita 2, VI & 0 & \res{run.p2.0.droq} & \res{run.p2.0.pd} & \res{run.p2.0.diff} & \res{run.p2.0.mdroq} & \res{run.p2.0.mpd} & \res{run.p2.0.full} & \res{run.p2.0.strict} \\
 & 1 & \res{run.p2.1.droq} & \res{run.p2.1.pd} & \res{run.p2.1.diff} & \res{run.p2.1.mdroq} & \res{run.p2.1.mpd} & \res{run.p2.1.full} & \res{run.p2.1.strict} \\
 & 2 & \res{run.p2.2.droq} & \res{run.p2.2.pd} & \res{run.p2.2.diff} & \res{run.p2.2.mdroq} & \res{run.p2.2.mpd} & \res{run.p2.2.full} & \res{run.p2.2.strict} \\
\addlinespace[2pt]
French Suite 1, Allemande & 0 & \res{run.fs1.0.droq} & \res{run.fs1.0.pd} & \res{run.fs1.0.diff} & \res{run.fs1.0.mdroq} & \res{run.fs1.0.mpd} & \res{run.fs1.0.full} & \res{run.fs1.0.strict} \\
 & 1 & \res{run.fs1.1.droq} & \res{run.fs1.1.pd} & \res{run.fs1.1.diff} & \res{run.fs1.1.mdroq} & \res{run.fs1.1.mpd} & \res{run.fs1.1.full} & \res{run.fs1.1.strict} \\
 & 2 & \res{run.fs1.2.droq} & \res{run.fs1.2.pd} & \res{run.fs1.2.diff} & \res{run.fs1.2.mdroq} & \res{run.fs1.2.mpd} & \res{run.fs1.2.full} & \res{run.fs1.2.strict} \\
\addlinespace[2pt]
Kreisleriana 8 & 0 & \res{run.kr8.0.droq} & \res{run.kr8.0.pd} & \res{run.kr8.0.diff} & \res{run.kr8.0.mdroq} & \res{run.kr8.0.mpd} & \res{run.kr8.0.full} & \res{run.kr8.0.strict} \\
 & 1 & \res{run.kr8.1.droq} & \res{run.kr8.1.pd} & \res{run.kr8.1.diff} & \res{run.kr8.1.mdroq} & \res{run.kr8.1.mpd} & \res{run.kr8.1.full} & \res{run.kr8.1.strict} \\
 & 2 & \res{run.kr8.2.droq} & \res{run.kr8.2.pd} & \res{run.kr8.2.diff} & \res{run.kr8.2.mdroq} & \res{run.kr8.2.mpd} & \res{run.kr8.2.full} & \res{run.kr8.2.strict} \\
\bottomrule
\end{tabular}
\end{table}

\begin{table}[htbp]
\caption{\textbf{Every \pd-Q run: thousands of steps to fixed F1 targets.} We do not average steps when some runs miss a target. These are the first evaluations at or above each target, so a run can finish below a target it reached earlier.}
\label{tab:runtargets}
\centering\scriptsize\setlength{\tabcolsep}{9pt}
\begin{tabular}{@{}lccccccc@{}}
\toprule
& & \multicolumn{2}{c}{F1 $\ge0.5$} & \multicolumn{2}{c}{F1 $\ge0.6$} & \multicolumn{2}{c}{F1 $\ge0.7$} \\
\cmidrule(lr){3-4}\cmidrule(lr){5-6}\cmidrule(l){7-8}
Piece & Seed & DroQ & \pd-Q & DroQ & \pd-Q & DroQ & \pd-Q \\
\midrule
Sonata 23, II & 0 & \res{run.s23.0.d50} & \res{run.s23.0.p50} & \res{run.s23.0.d60} & \res{run.s23.0.p60} & \res{run.s23.0.d70} & \res{run.s23.0.p70} \\
 & 1 & \res{run.s23.1.d50} & \res{run.s23.1.p50} & \res{run.s23.1.d60} & \res{run.s23.1.p60} & \res{run.s23.1.d70} & \res{run.s23.1.p70} \\
 & 2 & \res{run.s23.2.d50} & \res{run.s23.2.p50} & \res{run.s23.2.d60} & \res{run.s23.2.p60} & \res{run.s23.2.d70} & \res{run.s23.2.p70} \\
\addlinespace[2pt]
Sonata 2, I & 0 & \res{run.s2.0.d50} & \res{run.s2.0.p50} & \res{run.s2.0.d60} & \res{run.s2.0.p60} & \res{run.s2.0.d70} & \res{run.s2.0.p70} \\
 & 1 & \res{run.s2.1.d50} & \res{run.s2.1.p50} & \res{run.s2.1.d60} & \res{run.s2.1.p60} & \res{run.s2.1.d70} & \res{run.s2.1.p70} \\
 & 2 & \res{run.s2.2.d50} & \res{run.s2.2.p50} & \res{run.s2.2.d60} & \res{run.s2.2.p60} & \res{run.s2.2.d70} & \res{run.s2.2.p70} \\
\addlinespace[2pt]
Partita 2, VI & 0 & \res{run.p2.0.d50} & \res{run.p2.0.p50} & \res{run.p2.0.d60} & \res{run.p2.0.p60} & \res{run.p2.0.d70} & \res{run.p2.0.p70} \\
 & 1 & \res{run.p2.1.d50} & \res{run.p2.1.p50} & \res{run.p2.1.d60} & \res{run.p2.1.p60} & \res{run.p2.1.d70} & \res{run.p2.1.p70} \\
 & 2 & \res{run.p2.2.d50} & \res{run.p2.2.p50} & \res{run.p2.2.d60} & \res{run.p2.2.p60} & \res{run.p2.2.d70} & \res{run.p2.2.p70} \\
\addlinespace[2pt]
French Suite 1, Allemande & 0 & \res{run.fs1.0.d50} & \res{run.fs1.0.p50} & \res{run.fs1.0.d60} & \res{run.fs1.0.p60} & \res{run.fs1.0.d70} & \res{run.fs1.0.p70} \\
 & 1 & \res{run.fs1.1.d50} & \res{run.fs1.1.p50} & \res{run.fs1.1.d60} & \res{run.fs1.1.p60} & \res{run.fs1.1.d70} & \res{run.fs1.1.p70} \\
 & 2 & \res{run.fs1.2.d50} & \res{run.fs1.2.p50} & \res{run.fs1.2.d60} & \res{run.fs1.2.p60} & \res{run.fs1.2.d70} & \res{run.fs1.2.p70} \\
\addlinespace[2pt]
Kreisleriana 8 & 0 & \res{run.kr8.0.d50} & \res{run.kr8.0.p50} & \res{run.kr8.0.d60} & \res{run.kr8.0.p60} & \res{run.kr8.0.d70} & \res{run.kr8.0.p70} \\
 & 1 & \res{run.kr8.1.d50} & \res{run.kr8.1.p50} & \res{run.kr8.1.d60} & \res{run.kr8.1.p60} & \res{run.kr8.1.d70} & \res{run.kr8.1.p70} \\
 & 2 & \res{run.kr8.2.d50} & \res{run.kr8.2.p50} & \res{run.kr8.2.d60} & \res{run.kr8.2.p60} & \res{run.kr8.2.d70} & \res{run.kr8.2.p70} \\
\bottomrule
\end{tabular}
\end{table}

\FloatBarrier
\subsection{\texorpdfstring{\pd-C: High-Precision Contact-Aware Extension}{PianoDream-C: High-Precision Contact-Aware Extension}}
\label{app:contact}

\textbf{Key-contact loss.} In RoboPianist, key $i\in\{1,\ldots,88\}$ activates when its normalized travel $k_i\in[0,1]$ reaches $\tau=1-\theta_{\rm tol}/\theta_{\max}$, where $\theta_{\rm tol}=0.5^\circ\approx0.00872665\,\mathrm{rad}$ is the simulator's activation tolerance and $\theta_{\max}$ is the key's angular range. Uniform state regression (\cref{eq:wm}) weights a $0.5^\circ$ error across this activation boundary no more than the same error in free air, averaged across $d{=}310$ state dimensions. \pd-C keeps the architecture, reward, actor, critic, and score-free inputs of \pd unchanged and adds a binary cross-entropy term on predicted key activations:
\begin{equation}
\label{eq:wm-contact}
\mathcal L_{\rm WM}^{\rm C}=\mathcal L_{\rm WM}+\lambda_{\rm c}\,\mathbb E_{(s,a,s')\sim\Dr}\!\left[\sum_{i=1}^{88}\mathrm{BCE}\!\big(\sigma((\hat k_i-\tau)/T_{\rm c}),\,y_i\big)\right],
\end{equation}
where $\hat k_i$ and $k'_i$ are the predicted and true normalized depths of key $i$, $y_i=\mathbb I[k'_i\ge\tau]$ with stopped gradients, $\sigma(\cdot)$ is the logistic sigmoid, $T_{\rm c}=0.06$, and $\lambda_{\rm c}=0.05$. Both terms depend only on $(s,a,s')$: the score is never an input, and no model parameters are added. In multi-piece training, each of the five ensemble members draws an independent bootstrap sample of the batch and minimizes \cref{eq:wm-contact}.

\textbf{Convergence dynamics and speed--precision trade-off.} \Cref{fig:app-contact} traces single-piece learning across training for \pd, its contact-aware variant \pd-C, and the baselines on the five development pieces, and \cref{tab:contact12} reports three-seed paired results across all 12 ETUDE-12 pieces (36 pairs). Both \pd variants learn much faster early in training than the model-free and latent-model baselines. Under uniform state MSE, \pd drives recall up rapidly early on (\res{ct.rec64.v} versus \res{ct.rec64.ct} at 64k steps) and reaches moderate F1 levels fastest: its 64k F1 is \res{fig5.k64x} times CrossQ's (versus \res{ct.fig5.k64x} times for \pd-C), its median crossing time for F1 $0.50$ is \res{ct.tp.k50.v}k steps ($\res{ct.tp.cq50}\times$ faster than CrossQ and $\res{ct.tp.dq50}\times$ faster than DroQ), and it matches DroQ's 768k final F1 with a $\res{tx.ratio}\times$ step ratio on the development pieces and $\res{e9.ratio}\times$ on the seven additional pieces (\cref{fig:app-contact}a,b,d). Supervising activation thresholds in \pd-C raises precision from the first evaluation: precision reaches \res{ct.prec192.ct} by 192k steps, already exceeding \pd's 768k final precision (\res{tx.v.prec}), while recall catches up and surpasses \pd by 768k steps (\res{ct.tx.rec} versus \res{tx.v.rec}; \cref{fig:app-contact}c). In mean F1, \pd-C first surpasses \pd at the 448k evaluation, reaches F1 $0.75$ in a smaller median step count (\res{ct.tp.k75.ct}k versus \res{ct.tp.k75.v}k steps), and is the only method reaching F1 $0.80$ in at least half of the runs (9 of 15; median \res{ct.tp.k80.ct}k steps). Across all 12 ETUDE-12 pieces and three seeds, \pd-C raises mean F1 from \res{ct.a12s3tx.v.f1} to \res{ct.a12s3tx.ct.f1} (\res{ct.a12s3.f1wins} paired runs) and precision in \emph{all 36 pairs} (\res{ct.a12s3tx.v.prec} to \res{ct.a12s3tx.ct.prec}), while lowering the across-seed SD of the five-piece mean from $0.010$ to $0.002$.

\input{figures/fig_app_contact}

\begin{table}[htbp]
\caption{\textbf{\pd versus \pd-C across all 12 ETUDE-12 pieces (three seeds, 36 paired runs).} Metrics report mean$\pm$SD across the three seed averages at 64k steps and at the 768k endpoint.}
\label{tab:contact12}
\centering\footnotesize\setlength{\tabcolsep}{4.5pt}
\input{results/v/table_contact12}
\end{table}

\textbf{One-step false-press diagnosis.} To examine how \cref{eq:wm-contact} affects false-press prediction on each policy's own trajectories, we replay the single-piece \pd and \pd-C policies across all five development pieces (2,163 frames in total) and query each policy's own single world model one step before every frame (\cref{tab:c4}). Each false-positive key-frame (an inactive key crossing $\tau$) is classified as \emph{temporal} if the same key is active within $\pm2$ frames, \emph{adjacent} if another key within one or two semitones is active in that frame, and \emph{other} otherwise. Trained with uniform state MSE alone, \pd's world model anticipates only \res{c4.v.fprate}\% of actual false presses one step ahead (missing \res{c4.v.fpmiss}\%), and \pd commits \res{c4.v.fp} false-positive key-frames (\res{c4.v.adjshare}\% on spatially adjacent keys). With key-activation supervision, \pd-C's model anticipates \res{c4.ct.fprate}\% of false presses and \res{c4.ct.hitrate}\% of target hits (up from \res{c4.v.hitrate}\%), while total false presses drop by \res{c4.fp.drop}\% ($\res{c4.fp.mult}\times$ fewer, to \res{c4.ct.fp}); because each model is evaluated on its own policy's replay, this reflects both the updated model and the cleaner trajectories it induces.

\begin{table}[htbp]
\caption{\textbf{Single-model false-press diagnosis across the five development pieces.} Counts are summed over all 2,163 frames (\cref{app:protocol}). The right columns report the share of actual false presses and actual target hits on which the policy's own world model predicts normalized key depth $\hat k_i\ge\tau$ one step ahead.}
\label{tab:c4}
\centering\footnotesize\setlength{\tabcolsep}{6pt}
\input{results/v/table_c4}
\end{table}

\textbf{Three-seed design confirmation on \pd-C.} \Cref{tab:ablation3} repeats the main single-piece design ablations from \cref{tab:ablation} on \pd-C across three seeds on S23, S2, and P2. Removing finger preparation, shortening rollouts to $H{=}1$, or replacing \pd's multi-step value target with one-step replay targets lowers final F1 in 7--8 of the 9 paired runs, while $H{=}4$ and $H{=}8$ perform similarly (with $H{=}4$ slightly higher in mean F1).

\begin{table}[htbp]
\caption{\textbf{Three-seed design confirmation on \pd-C} after 768k steps on S23, S2, and P2. Mean$\pm$SD across three seeds; $\Delta$ is the change in three-piece mean F1 from \pd-C, and the last column counts paired runs (out of 9) in which \pd-C finishes higher.}
\label{tab:ablation3}
\centering\footnotesize\setlength{\tabcolsep}{3.2pt}
\input{results/v/table_ablation3}
\end{table}

\FloatBarrier
\section{Simulator Planners}
\label{app:reference}
\Cref{tab:referencepiece} adds the simulator planners' results by piece.

\begin{table}[htbp]
\caption{\textbf{Simulator planners on the five development pieces.} Learned policies use 1,638-D observations. Learned methods report mean$\pm$SD over three seeds; each planner has one run. PS and CEM use the true simulator, taking 217 and 910\,ms per control step, respectively, on six CPU threads, and are not real-time policies.}
\label{tab:referencepiece}
\centering\footnotesize
\begin{tabular}{@{}lcccc@{}}
\toprule
Piece & \pd & DroQ & CEM & PS \\
\midrule
Beethoven, Sonata 23, II & \res{vp.s23.v} & \res{vp.s23.droq} & .657 & .409 \\
Scriabin, Sonata 2, I & \res{vp.s2.v} & \res{vp.s2.droq} & .704 & .451 \\
Bach, Partita 2, VI & \res{vp.p2.v} & \res{vp.p2.droq} & .620 & .375 \\
Bach, French Suite 1, Allemande & \res{vp.fs1.v} & \res{vp.fs1.droq} & .678 & .433 \\
Schumann, Kreisleriana 8 & \res{vp.kr8.v} & \res{vp.kr8.droq} & .653 & .455 \\
\bottomrule
\end{tabular}
\end{table}

\FloatBarrier
\section{Multi-Piece Design Studies}
\label{app:development}
Unless stated otherwise, multi-piece studies below use a single training run (\cref{app:protocol}).

\textbf{Inputs and learners.} \Cref{tab:devgeneral} compares the 1,638-D multi-piece settings. With the 1,638-D input, \pd outperforms DroQ both with and without reachable relabeling.

\begin{table}[htbp]
\caption{\textbf{Multi-piece zero-shot frame F1 for DroQ and \pd.} Policies use 1,638-D observations and train for 3.072M steps (single run; \cref{app:protocol}). ETUDE-12 comprises the five development pieces and seven additional pieces; the CrossQ no-relabeling Val-10 control is reported in \cref{tab:transfer,tab:transfer-full}.}
\label{tab:devgeneral}
\centering\footnotesize\setlength{\tabcolsep}{6pt}
\begin{tabular}{@{}llcccc@{}}
\toprule
Input and design & Learner & Steps & Val-10 & Development & Additional \\
\midrule
1,638-D, no relabeling & DroQ & 3.072M & .077 & .034 & .102 \\
& \pd & 3.072M & \res{xr.val.v.none} & \res{xr.e12dev.v.none} & \res{xr.e12add.v.none} \\
1,638-D, relabeling & DroQ & 3.072M & .302 & .256 & .367 \\
& \pd & 3.072M & \res{xr.val.v.reach} & \res{xr.e12dev.v.reach} & \res{xr.e12add.v.reach} \\
\bottomrule
\end{tabular}
\end{table}

\textbf{Value diagnostic.} For each policy, we take the same 1,134 real states stratified across validation trajectories (16,385 state--score pairs in total) and pair each with several new scores. We then compute one-step value targets $r+\gamma V(\hat s',\tilde c')$ under the new score for two actions from the same policy: the action it chooses for the new score and the action it chose for the old score. The world model predicts the next state $\hat s'$. We report the mean gap between the two targets separately for states where the target keys change and where they are held, together with the share of the gap that comes from the next-state value. We compare four multi-piece policies trained for 3.072M steps on the same pieces with the same observation. Two learn state values with one-step replay targets and two with \pd's targets; each pair contains one policy trained with reachable relabeling and one without. All four use the same states, scores, and evaluation code. With one-step targets and relabeling, the gap is \res{xr.vgap.old3072.reach.change} when target keys change and \res{xr.vgap.old3072.reach.hold} when they are held, and the next-state value accounts for \res{xr.vgap.old3072.reach.change.boot}\% of each. Without relabeling, the gaps are \res{xr.vgap.old3072.base.change} and \res{xr.vgap.old3072.base.hold}, with a share of \res{xr.vgap.old3072.base.change.boot}\%. With \pd's targets, the gaps are \res{xr.vgap.reach.change} and \res{xr.vgap.reach.hold} with relabeling and \res{xr.vgap.base.change} and \res{xr.vgap.base.hold} without, and the next-state value accounts for \res{xr.vgap.base.change.boot}--\res{xr.vgap.reach.change.boot}\%. Checkpoints of the two one-step-target policies after 768k steps gave 20.5 and 20.9 with relabeling and 4.8 and 4.9 without, so with relabeling the gap grows with further training.

\textbf{Score-switching error.} For eight starting states per piece, we used the world model of the final multi-piece \pd to imagine actions under three scores: the original score, an arbitrary training score, and a reachable synthetic score. We then replayed the actions from the same real states. Averaged over per-piece ratios, the eight-step fingertip error is \res{xr.tip.other} times the original-score error for arbitrary scores and \res{xr.tip.near} times for reachable synthetic scores. Arbitrary scores have higher error on seven of ten pieces; reachable synthetic scores have lower error on nine. We also compare mean squared state errors relative to the original score. For reachable scores, the mean ratio is \res{xr.state.near} and error is lower on all ten pieces. For arbitrary scores, the change is not consistent: the median ratio is \res{xr.state.other.med} and five pieces have higher error, while two large ratios raise the mean to \res{xr.state.other}. The starting states come from Val-10, which the model did not train on, and the two conditions draw replacement scores from different sources.

\textbf{Planning, adaptation, and distillation.} On the five development pieces, planning through the multi-piece policy's world model raises zero-shot F1 from \res{xr.m0.tx} to \res{xr.plan.tx}. With 128k new steps per piece, \pd rises from \res{xr.m0.tx} to \res{xr.m128.tx} and DroQ from \res{x.d0.tx} to \res{x.d128.tx}. Students trained on data from 107 piece-specific \pd experts reach F1 \res{xr.fm} with flow matching, \res{xr.dp} with a diffusion policy, and \res{xr.bc} with behavior cloning; adding model-based correction raises flow matching to \res{xr.fmd}. The scores are \res{x.fmq}, \res{x.dpd}, and \res{x.bcd} when the students learn from DroQ experts, and \res{mb.crossq.fm}, \res{mb.crossq.dp}, and \res{mb.crossq.bc} when they learn from CrossQ experts (secondary seven-piece averages: \res{mb.crossq.fm.e7}, \res{mb.crossq.dp.e7}, and \res{mb.crossq.bc.e7}). On the seven additional ETUDE-12 pieces, the \pd students reach \res{xr.fm.e7} with flow matching, \res{xr.fmd.e7} with model-based correction, \res{xr.dp.e7} with a diffusion policy, and \res{xr.bc.e7} with behavior cloning.

\subsection{\texorpdfstring{Additional Multi-Piece Baselines and \pd-C}{Additional Multi-Piece Baselines and PianoDream-C}}
\label{app:multi}
\Cref{tab:transfer-full} reports additional multi-piece comparisons, adding SimbaV2, TD-MPC2, three-seed DroQ, and the multi-piece \pd-C variant alongside \cref{tab:transfer}. Across the ten held-out pieces, both \pd variants outperform the three model-free baselines and latent-model planning (TD-MPC2, \res{mbtx.tdmpc.tnew}), with \pd reaching \res{xr.tnew.f1} and three-seed \pd-C reaching \res{ct.xr3tx.tnew.f1} (compared with \res{mb3tx.droq.tnew} for three-seed DroQ, \res{mbtx.crossq.tnew} for CrossQ, and \res{mbtx.simba.tnew} for SimbaV2). On Val-10, three-seed \pd-C reaches \res{ct.xr3tx.val.k192} after 192k steps (above DroQ at 3.072M) and \res{ct.xr3tx.val.k768} at 768k (above CrossQ and TD-MPC2 at 3.072M). Multi-piece \pd-C trades slightly lower zero-shot F1 (\res{ct.xr3tx.e12.f1} versus \res{xr.e12.v.reach.tx} on ETUDE-12) for substantially higher precision relative to base \pd (rising from \res{xr.tnew.prec} to \res{ct.xr3tx.tnew.prec} on the ten held-out pieces and across all \res{ct.xr.ft.precwins} of 107 fine-tuned experts, from \res{xr.ft.prec.tx} to \res{ct.xr.ft.prec.tx}); among the 107-piece fine-tuned experts, CrossQ achieves the highest mean precision (\res{mbtx.crossq.ft.prec}) at lower recall (\res{mbtx.crossq.ft.rec}) and F1 (\res{mbtx.crossq.ft.f1}). On the five development pieces, test-time planning raises \pd-C to \res{ct.xr.plan.tx} (versus \res{xr.plan.tx} for \pd), zero-environment-step imagined practice raises \pd-C to \res{ct.xr.practice.tx} (versus \res{xr.practice.tx} for \pd), and 128k-step adaptation reaches \res{ct.xr.m128.tx} with \res{ct.xr.m128.prec.tx} precision.

\textbf{TD-MPC2 adaptation recipe.} Under the joint recipe in \cref{app:impl}, TD-MPC2's five-piece F1 is \res{mb4.tdmpc.joint.m0} before adaptation (evaluated separately at the start of the adaptation runs), \res{mb4.tdmpc.joint.m64} after 64k steps, and \res{mb4.tdmpc.joint.m128} after 128k, with precision \res{mb4.tdmpc.joint.m128.prec}. It improves on the original recipe for all five pieces at both checkpoints while remaining below zero-shot \pd (\res{xr.m0.tx}); the comparison measures the joint effect of the three changes.

\begin{table}[!t]
\caption{\textbf{Complete multi-piece comparisons.} Frame F1 (and precision where noted); \cref{tab:transfer} shows a subset. All online multi-piece policies use 1,638-D observations and pretrain for 3.072M steps on the same 107 pieces and synthetic exercises with reachable relabeling unless stated (\cref{sec:many,app:impl}). Zero-shot rows with reachable relabeling report mean$\pm$SD over three seeds for DroQ and \pd-C, and a single run for SimbaV2, CrossQ, TD-MPC2, and \pd; the no-relabeling row uses a single run for all reported methods. Each reachable-relabeled policy in the held-out rows was evaluated once on the ten held-out pieces (\cref{app:data}). Model-use, adaptation, fine-tuning, and distillation rows start from single-run generalists (\cref{app:protocol}; $^\dagger$TD-MPC2's original per-piece adaptation transfers its single-piece schedule with $5L+1$ random warm-up steps, $5L$ burst updates, and horizon-scaled discount, whereas $^\ddagger$the joint sensitivity row fixes $\gamma{=}0.95$, plans with the pretrained policy from step 1, and omits the burst, \cref{app:impl}). For distillation, columns denote the algorithm of the 107 fine-tuned experts, and students trained offline on their demonstrations (\cref{app:protocol}) play the five development pieces zero-shot.}
\label{tab:transfer-full}
\centering\footnotesize\setlength{\tabcolsep}{4.5pt}
\begin{tabular}{@{}lcccccc@{}}
\toprule
Evaluation & SimbaV2 & DroQ & CrossQ & TD-MPC2 & \textbf{\pd} & \pd-C \\
\midrule
\multicolumn{7}{@{}l}{\emph{Zero-shot after 3.072M pretraining steps}} \\
\quad Val-10, no relabeling & -- & \res{x.val.droq.none} & \res{mb.crossq.val.none} & -- & \textbf{\res{xr.val.v.none}} & \res{ct.xr.val.none} \\
\quad Val-10, reachable relabeling & \res{mb.simba.val} & \res{mb3.droq.val} & \res{mb.crossq.val} & \res{mb.tdmpc.val} & \textbf{\res{xr.val.v.reach}} & \res{ct.xr3.val.f1} \\
\quad ETUDE-12 & \res{mb.simba.e12} & \res{mb3.droq.e12} & \res{mb.crossq.e12} & \res{mb.tdmpc.e12} & \textbf{\res{xr.e12.v.reach}} & \res{ct.xr3.e12.f1} \\
\quad Ten held-out pieces (F1) & \res{mb.simba.tnew} & \res{mb3.droq.tnew} & \res{mb.crossq.tnew} & \res{mb.tdmpc.tnew} & \textbf{\res{xr.tnew}} & \res{ct.xr3.tnew.f1} \\
\quad Ten held-out pieces (precision) & \res{mb.simba.tnew.prec} & \res{mb3.droq.tnew.prec} & \textbf{\res{mb.crossq.tnew.prec}} & \res{mb.tdmpc.tnew.prec} & \res{xr.tnew.prec.tbl} & \res{ct.xr3.tnew.prec} \\
\midrule
\multicolumn{7}{@{}l}{\emph{Using the learned world model on five pieces (0 environment steps)}} \\
\quad Default inference & \res{mb.simba.m0} & \res{x.d0} & \res{mb.crossq.m0} & \res{mb.tdmpc.m0} & \textbf{\res{xr.m0}} & \res{ct.xr.m0} \\
\quad Imagined practice & -- & -- & -- & -- & \res{xr.practice} & \textbf{\res{ct.xr.practice}} \\
\quad Test-time planning & -- & -- & -- & -- & \res{xr.plan} & \textbf{\res{ct.xr.plan}} \\
\midrule
\multicolumn{7}{@{}l}{\emph{Adaptation on five pieces, added steps per piece}} \\
\quad 64k & \res{mb.simba.m64} & \res{x.d64} & \res{mb.crossq.m64} & \res{mb.tdmpc.m64}$^\dagger$ & \res{xr.m64} & \textbf{\res{ct.xr.m64}} \\
\quad 128k (F1) & \res{mb.simba.m128} & \res{x.d128} & \res{mb.crossq.m128} & \res{mb.tdmpc.m128}$^\dagger$ & \res{xr.m128} & \textbf{\res{ct.xr.m128}} \\
\quad 128k (precision) & \res{mb.simba.m128.prec} & \res{x.d128.prec} & \textbf{\res{mb.crossq.m128.prec}} & \res{mb.tdmpc.m128.prec}$^\dagger$ & \res{xr.m128.prec} & \res{ct.xr.m128.prec} \\
\quad \emph{TD-MPC2 joint sensitivity}$^\ddagger$ & \multicolumn{6}{@{}l}{0k \res{mb4.tdmpc.joint.m0}, \;64k \res{mb4.tdmpc.joint.m64}, \;128k \res{mb4.tdmpc.joint.m128} (precision \res{mb4.tdmpc.joint.m128.prec})} \\
\midrule
\multicolumn{7}{@{}l}{\emph{Fine-tuning on all 107 training pieces (64k steps per piece)}} \\
\quad Frame F1 & -- & \res{x.ft.droq.f1} & \res{mb.crossq.ft.f1} & -- & \res{xr.ft.f1} & \textbf{\res{ct.xr.ft.f1}} \\
\quad Precision & -- & \res{x.ft.droq.prec} & \textbf{\res{mb.crossq.ft.prec}} & -- & \res{xr.ft.prec} & \res{ct.xr.ft.prec} \\
\midrule
\multicolumn{7}{@{}l}{\emph{Distillation from 107 piece-specific experts (five pieces)}} \\
\quad Flow matching & -- & \res{x.fmq} & \res{mb.crossq.fm} & -- & \res{xr.fm} & \textbf{\res{ct.xr.fm}} \\
\qquad with model correction & -- & -- & -- & -- & \textbf{\res{xr.fmd}} & \res{ct.xr.fmd} \\
\quad Diffusion policy & -- & \res{x.dpd} & \res{mb.crossq.dp} & -- & \res{xr.dp} & \textbf{\res{ct.xr.dp}} \\
\quad Behavior cloning & -- & \res{x.bcd} & \res{mb.crossq.bc} & -- & \textbf{\res{xr.bc}} & \res{ct.xr.bc} \\
\bottomrule
\end{tabular}
\end{table}

\FloatBarrier
\section{Piano Playing without Human Fingering Annotations}
\label{app:fingering}

Our main experiments follow the standard RoboPianist benchmark with human-annotated fingerings. Here we test whether \pd's sample efficiency, final performance, and cross-piece transfer carry over when human fingering annotations are removed. We consider two score representations built solely from MIDI pitches: offline algorithmic fingerings (\emph{Auto-DP}) and pitch-only goals with online optimal-transport matching (\emph{Current-key OT} and \emph{OT+Prep}). Every policy is scored against the original, unreduced 88-key MIDI targets and verified with independent deterministic replay under the same training budgets and evaluation protocol as \cref{tab:single}a and \cref{tab:transfer}.

\subsection{Automatic Fingerings and Pitch-Only Goals}
\label{app:fingering-methods}

\textbf{Auto-DP.} From the binary 88-key pitch roll alone, a deterministic dynamic program assigns active pitches in pitch order to available fingers while penalizing deviations from resting hand posture, excessive within-hand spans, fast same-finger jumps, and unnecessary hand shifts across a piece. In the rare frames with more than ten concurrent pitches, outer voices and new onsets are prioritized solely for fingering assignment while reward key-activation terms and evaluation retain all 88 target keys. Across all \res{af.e12.frames} ETUDE-12 frames, no frame exceeds ten concurrent pitches; across the remaining splits, at least \res{af.minret}\% of target key-frames are retained. The resulting fingerings plug directly into the standard 1,638-D observation and score-aware reward of \cref{sec:d1}.

\textbf{Current-key OT.} To remove prescribed fingerings entirely, we strip all 360 fingering-derived channels from the policy and value inputs: 110 finger masks, 210 fingertip targets, 30 hover targets, and 10 hover weights. This leaves only the 310-D physical state and the 968-D 11-frame binary key roll, while the world model remains unchanged in the 310-D state space. Following the current-key assignment formulation of \citet{zhao2024rp1m}, \citet{chen2025omnipianist}, and \citet{xu2026omnipiano}, we form the Euclidean distance matrix $D_{fk}=(\|p_f-q_k\|_2^2+10^{-6})^{1/2}$ between the ten fingertips and active target keys $K_t$, append a zero-cost slack column of mass $10-|K_t|$ for unassigned fingers, and compute a batched soft plan $\widehat P\in[0,1]^{10\times |K_t|}$ via 35 temperature-annealed log-domain Sinkhorn iterations down to $\epsilon=0.003\,\mathrm{m}$~\citep{cuturi2013sinkhorn} followed by marginal rounding~\citep{altschuler2017near}. Replacing $r_{\rm tip}$ in \cref{eq:reward} while omitting $r_{\rm prep}$ gives
\begin{equation}
\label{eq:ot-tip}
r_{\rm tip}^{\rm OT}=\frac{1}{\max(1,|K_t|)}\sum_{f,k}\operatorname{sg}(\widehat P_{fk})\exp(-D_{fk}/0.05),
\end{equation}
with all remaining key-activation and action terms unchanged. During backpropagation through model rollouts, the recomputed transport plan is held fixed and gradients flow through the fingertip distances $D_{fk}$. On 512 sampled trajectory frames, this batched solver matches the exact discrete linear-assignment reference on \res{af.ot.agree}\% of active keys, with a fingertip-reward gradient cosine similarity of \res{af.ot.cos}.

\textbf{OT+Prep.} To preserve score-aware preparation without prescribed fingerings, we keep the same 1,278-D observation and first-stage plan $\widehat P$, and match each finger's residual idle capacity $c_f=\mathrm{clip}(1-\sum_k\widehat P_{fk},0,1)$ to newly occurring onsets within the next four frames. Upcoming notes are placed 15\,mm above their target keys with temporal weights $w_j=0.85^{\tau_j-1}$, reusing the preparation horizon, hover height, decay, and reward coefficient from \cref{sec:d1} without retuning. Solving a second partial optimal-transport problem with cost $D^{\rm hover}_{fj}-0.05\,w_j$ on the real block, a $2.0\,\mathrm{m}$ dummy-row cost favoring real upcoming notes, and a zero-cost slack column yields the rounded plan $\widehat Q$ and preparation term
\begin{equation}
\label{eq:ot-prep}
r_{\rm prep}^{\rm OT}=\frac{1}{\max(1,\sum_{f,j}\widehat Q_{fj})}\sum_{f,j}\operatorname{sg}(\widehat Q_{fj})\,w_j\exp(-D^{\rm hover}_{fj}/0.05),
\end{equation}
added to the reward with coefficient $0.4$ as in \cref{eq:reward}.

\subsection{Learning Individual Pieces}
\label{app:fingering-single}

\Cref{tab:autofinger-single} reports single-piece results across all 12 ETUDE-12 pieces after 768k steps. Under Auto-DP, every method closely tracks its human-annotated baseline: \pd reaches \res{af.adp.pd.f1} mean F1 versus \res{a12tx.v.f1} with human fingerings, surpassing DroQ at \res{af.adp.dq.f1} on all 12 pieces with a \res{af.adp.pd.dq.ratio}$\times$ full-budget step ratio and CrossQ at \res{af.adp.cq.f1} on \res{af.adp.pd.cq.wins} of 12 (\res{af.adp.pd.cq.ratio}$\times$). Adding the key-activation loss lifts \pd-C to \res{af.adp.pdc.f1} F1 and \res{af.adp.pdc.prec} precision, cutting false-positive key-frames by \res{af.adp.pdc.fpdrop}\% and surpassing CrossQ on all \res{af.adp.pdc.cq.wins} pieces.

Removing prescribed fingerings altogether under Current-key OT widens \pd's sample-efficiency lead. At 64k steps, \pd reaches \res{af.ot.pd.k64} versus \res{af.ot.cq.k64} for CrossQ and \res{af.ot.dq.k64} for DroQ; at 768k steps, \pd reaches \res{af.ot.pd.f1} versus \res{af.ot.cq.f1} and \res{af.ot.dq.f1}, with step ratios of \res{af.ot.pd.dq.ratio}$\times$ against DroQ across all 12 pieces and \res{af.ot.pd.cq.ratio}$\times$ against CrossQ across \res{af.ot.pd.cq.reached} reached pieces (\res{af.ot.pd.cq.wins} of 12 final wins). Adding second-stage preparation on top of the same pitch-only observation and active-key reward improves \pd on \res{af.prep.wins} of 12 pieces, raising mean F1 from \res{af.ot.pd.f1} to \res{af.prep.pd.f1}, recall from \res{af.ot.pd.rec} to \res{af.prep.pd.rec}, and first-frame onset rate from \res{af.ot.pd.onset} to \res{af.prep.pd.onset}, while reducing false-positive key-frames by \res{af.prep.fpdrop}\% from \res{af.ot.pd.fp} to \res{af.prep.pd.fp}. Pairing OT+Prep with \pd-C raises pitch-only F1 to \res{af.prep.pdc.f1} with \res{af.prep.pdc.prec} precision, \res{af.prep.pdc.fp} false-positive key-frames (\res{af.prep.pdc.fpdrop}\% below base \pd with OT+Prep), and \res{af.prep.pdc.onset} onset rate, surpassing human-fingered base \pd at \res{a12tx.v.f1} without any fingering planner.

\begin{table}[!t]
\caption{\textbf{Learning individual pieces without human fingering annotations.} Mean performance across all 12 ETUDE-12 pieces after 768k steps (single run per piece, scored against unreduced 88-key MIDI targets). Human rows reproduce \cref{tab:single}a; Auto-DP uses the standard 1,638-D observation; Current-key OT and OT+Prep use pitch-only 1,278-D observations (DroQ and CrossQ are evaluated under Auto-DP and Current-key OT). Bold marks the highest score in each block.}
\label{tab:autofinger-single}
\centering\footnotesize\setlength{\tabcolsep}{5pt}
\input{results/v/table_autofinger_single}
\end{table}

\subsection{Multi-Piece Generalization and Adaptation}
\label{app:fingering-multi}

\textbf{Zero-retraining evaluation of frozen policies.} Evaluating the four frozen human-trained generalists from \cref{tab:transfer,tab:transfer-full} with Auto-DP inputs retains \res{af.froz.ret.lo}--\res{af.froz.ret.hi}\% of their average frame F1 across the 32 evaluation pieces excluded from multi-piece training (\cref{tab:autofinger-multi}a); frozen \pd shifts only from \res{af.froz.pd.h} to \res{af.froz.pd.a} (\res{af.froz.pd.ret}\% retained).

\textbf{Training and adapting from scratch.} Rebuilding all 107 training pieces, synthetic exercises, and the reachability index solely from Auto-DP trains a 3.072M-step multi-piece \pd policy without human annotations (\cref{tab:autofinger-multi}b). It reaches \res{af.m2a.all32} zero-shot F1 across the 32 evaluation pieces (\res{af.m2a.val} on Val-10, \res{af.m2a.e12} on ETUDE-12, and \res{af.m2a.tnew} on the ten held-out pieces), matching the human-annotated reference (\res{af.froz.pd.h}). Adaptation on the five development pieces rises from \res{af.m2a.m0} to \res{af.m2a.m64} at 64k steps and \res{af.m2a.m128} at 128k (\res{af.m2a.m128.prec} precision), beating the 768k-step Auto-DP specialist (\res{af.adp.pd.dev5}) on \res{af.m2a.beat} of the five pieces.

Removing finger assignments altogether, we also train a 1,278-D \pd policy with OT+Prep and a pitch-only reachability index admitting candidate scores whose next eight frames lie within 60\,mm of the current lateral fingertip span. Across the 32 evaluation pieces, it reaches \res{af.m2b.all32} zero-shot F1 (\res{af.m2b.val} on Val-10, \res{af.m2b.e12} on ETUDE-12, and \res{af.m2b.tnew} on the ten held-out pieces), surpassing human-fingered CrossQ on \res{af.m2b.wins.cq.all32} of 32 pieces, DroQ on all \res{af.m2b.wins.dq.all32}, and TD-MPC2 (\cref{tab:transfer-full}) across every split. Five-piece adaptation reaches \res{af.m2b.m64} at 64k steps and \res{af.m2b.m128} at 128k (\res{af.m2b.m128.prec} precision), surpassing human-fingered CrossQ and DroQ's 128k scores by 64k steps and beating 128k pitch-only training from scratch (\res{af.prep.dev5.k128}) on \res{af.m2b.beat.scr128} of five pieces.

\begin{table}[!t]
\caption{\textbf{Multi-piece generalization and adaptation without human fingering annotations.} Frame F1 on unreduced 88-key targets across the 32 evaluation pieces and five-piece adaptation. \textbf{(a)}~Frozen human-trained generalists evaluated under Human $\to$ Auto-DP fingerings. \textbf{(b)}~Multi-piece \pd pretrained for 3.072M steps and adapted for 128k steps per piece.}
\label{tab:autofinger-multi}
\centering\footnotesize\setlength{\tabcolsep}{5pt}
\input{results/v/table_autofinger_multi}
\end{table}

\section{Compute}
\label{app:compute}
\textbf{Run time.} The 15 single-piece \pd runs on the five development pieces averaged \res{cmp.new.run} GPU-hours on one RTX 4090, including fixed evaluations and the final replay.

\textbf{Controlled timing.} We ran the first 32,768 environment steps of \pd and DroQ on the second movement of Beethoven's Sonata No.~23 with seed 0. The two runs used the same otherwise idle RTX 4090 GPU one after the other, each with eight environments and its own warm-up. \pd took \res{tm.v.s1k}\,s per 1,000 steps and DroQ \res{tm.droq.s1k}\,s, a factor of \res{tm.ratio}, although \pd made \res{tm.v.upd} value updates and DroQ \res{tm.droq.upd} critic updates. Peak GPU memory rose by \res{tm.v.mib} and \res{tm.droq.mib}\,MiB. This benchmark measures per-step throughput over a fixed 32,768-step window.

%% file: results/v/table_lfit.tex
\begin{tabular}{@{}lcccccccc@{}}
\toprule
& \multicolumn{4}{c}{Error (mm) at step} & \multicolumn{2}{c}{$e_1$ fixed} & \multicolumn{2}{c}{$e_1$ fitted} \\
\cmidrule(lr){2-5}\cmidrule(lr){6-7}\cmidrule(l){8-9}
Model & 1 & 4 & 8 & 16 & $L$ & Max.\ error & $L$ & Max.\ error \\
\midrule
Width 512, 1 member & 10.1 & 21.9 & 28.0 & 33.1 & 0.663 & 11\% & 0.746 & 19\% \\
Width 512, 5 members & 9.4 & 20.4 & 25.3 & 28.4 & 0.645 & 8\% & 0.704 & 13\% \\
Width 1024, 1 member & 9.4 & 20.4 & 26.1 & 30.9 & 0.665 & 11\% & 0.748 & 19\% \\
Width 1024, 5 members & 8.7 & 19.1 & 24.2 & 27.4 & 0.658 & 9\% & 0.722 & 14\% \\
Width 2048, 1 member & 9.1 & 19.7 & 25.0 & 28.7 & 0.657 & 9\% & 0.727 & 16\% \\
Width 2048, 5 members & 8.3 & 18.1 & 23.0 & 26.0 & 0.658 & 9\% & 0.722 & 14\% \\
\midrule
Single-piece models, other pieces & 12.8 & 29.6 & 43.9 & -- & 0.705 & 10\% & 0.792 & 17\% \\
\bottomrule
\end{tabular}

%% file: results/v/table_e2.tex
\begin{tabular}{@{}lllrcccccc@{}}
\toprule
& & & & & \multicolumn{3}{c}{Median distance after step} & & \\
\cmidrule(lr){6-8}
States & Size & Actions & $n$ & Mean initial & 1 & 8 & 16 & \makecell{Ratio at\\step 16} & Contracting \\
\midrule
Near a new press & $0.25\times$ & recorded & 640 & 0.0066 & 0.0269 & 0.0558 & 0.0889 & 13.14 & 2\% \\
 &  & policy & 640 & 0.0066 & 0.0270 & 0.0647 & 0.0824 & 12.97 & 0\% \\
 & $1\times$ & recorded & 627 & 0.0264 & 0.0498 & 0.0677 & 0.0970 & 3.73 & 8\% \\
 &  & policy & 627 & 0.0264 & 0.0499 & 0.0708 & 0.0814 & 3.07 & 6\% \\
 & $4\times$ & recorded & 247 & 0.1048 & 0.1052 & 0.1127 & 0.1168 & 1.12 & 41\% \\
 &  & policy & 247 & 0.1048 & 0.1092 & 0.0945 & 0.0837 & 0.84 & 60\% \\
\midrule
Farther from one & $0.25\times$ & recorded & 640 & 0.0066 & 0.0177 & 0.0498 & 0.0827 & 12.45 & 3\% \\
 &  & policy & 640 & 0.0066 & 0.0174 & 0.0590 & 0.0643 & 9.75 & 0\% \\
 & $1\times$ & recorded & 627 & 0.0263 & 0.0352 & 0.0688 & 0.0905 & 3.45 & 11\% \\
 &  & policy & 627 & 0.0263 & 0.0358 & 0.0676 & 0.0700 & 2.63 & 11\% \\
 & $4\times$ & recorded & 244 & 0.1057 & 0.0902 & 0.1041 & 0.1120 & 1.05 & 45\% \\
 &  & policy & 244 & 0.1057 & 0.1000 & 0.0940 & 0.0824 & 0.79 & 68\% \\
\bottomrule
\end{tabular}

%% file: results/v/table_runs_v.tex
\begin{tabular}{@{}lcccccccc@{}}
\toprule
& & \multicolumn{3}{c}{Final F1} & \multicolumn{2}{c}{Steps to target ($\times10^3$)} & \multicolumn{2}{c}{Step ratio} \\
\cmidrule(lr){3-5}\cmidrule(lr){6-7}\cmidrule(l){8-9}
Piece & Seed & DroQ & PianoDream & Difference & DroQ & PianoDream & Full budget & Strict \\
\midrule
Sonata 23, II & 0 & .521 & .787 & .266 & 768 & 128 & 6.00 & 6.00 \\
 & 1 & .539 & .809 & .270 & 768 & 192 & 4.00 & 4.00 \\
 & 2 & .524 & .807 & .283 & 768 & 128 & 6.00 & 6.00 \\[2pt]
Sonata 2, I & 0 & .602 & .699 & .097 & 691.2 & 256 & 3.00 & 2.70 \\
 & 1 & .600 & .723 & .123 & 576 & 320 & 2.40 & 1.80 \\
 & 2 & .622 & .684 & .062 & 768 & 384 & 2.00 & 2.00 \\[2pt]
Partita 2, VI & 0 & .502 & .740 & .238 & 691.2 & 128 & 6.00 & 5.40 \\
 & 1 & .513 & .763 & .250 & 768 & 64 & 12.00 & 12.00 \\
 & 2 & .534 & .780 & .246 & 768 & 128 & 6.00 & 6.00 \\[2pt]
French Suite 1, Allemande & 0 & .556 & .757 & .201 & 768 & 128 & 6.00 & 6.00 \\
 & 1 & .513 & .783 & .270 & 768 & 64 & 12.00 & 12.00 \\
 & 2 & .584 & .776 & .192 & 768 & 192 & 4.00 & 4.00 \\[2pt]
Kreisleriana 8 & 0 & .682 & .867 & .185 & 691.2 & 128 & 6.00 & 5.40 \\
 & 1 & .696 & .860 & .164 & 691.2 & 192 & 4.00 & 3.60 \\
 & 2 & .765 & .876 & .111 & 768 & 320 & 2.40 & 2.40 \\
\bottomrule
\end{tabular}

%% file: results/v/table_etude_all.tex
PPO & .008 & .075 & .047 \\
TD-MPC2 & .155 & .189 & .175 \\
Learned-Model CEM & .274 & .331 & .307 \\
TD3 & .332 & .319 & .325 \\
SAC & .481 & .447 & .461 \\
DroQ & .572 & .554 & .561 \\
SimbaV2 & .622 & .523 & .564 \\
CrossQ & .742 & .712 & .724 \\
\rowcolor{navy!8}\textbf{\pd} & \textbf{.770} & \textbf{.796} & \textbf{.785} \\
\midrule
\multicolumn{4}{@{}l}{\emph{Planning with the true simulator}} \\
PS & .424 & .501 & .469 \\
CEM & .662 & .724 & .699 \\
\bottomrule

%% file: results/v/table_e9.tex
\begin{tabular}{@{}lrccccccc@{}}
\toprule
& & \multicolumn{3}{c}{Final F1} & \multicolumn{2}{c}{Steps to target ($\times10^3$)} & \multicolumn{2}{c}{Step ratio} \\
\cmidrule(lr){3-5}\cmidrule(lr){6-7}\cmidrule(l){8-9}
Piece & Frames & DroQ & PianoDream & Difference & DroQ & PianoDream & Full budget & Strict \\
\midrule
Debussy, Golliwogg's Cakewalk & 492 & .528 & \textbf{.779} & $+0.250$ & 768 & 128 & 6.00 & 6.00 \\
Saint-Sa\"ens, Bagatelle Op.~3, No.~4 & 550 & .536 & \textbf{.693} & $+0.157$ & 768 & 192 & 4.00 & 4.00 \\
Mozart, Sonata K.~279, I & 579 & .490 & \textbf{.780} & $+0.290$ & 768 & 64 & 12.00 & 12.00 \\
Bach, French Suite 5, Sarabande & 962 & .769 & \textbf{.882} & $+0.112$ & 768 & 256 & 3.00 & 3.00 \\
Bach, French Suite 5, Gavotte & 962 & .532 & \textbf{.810} & $+0.278$ & 768 & 64 & 12.00 & 12.00 \\
Schubert, Sonata D.~845, I & 1,000 & .547 & \textbf{.798} & $+0.251$ & 768 & 64 & 12.00 & 12.00 \\
Chopin, Waltz Op.~64, No.~1 & 1,079 & .473 & \textbf{.832} & $+0.359$ & 691.2 & 64 & 12.00 & 10.80 \\
\midrule
Mean (geometric for ratios) & 803 & .554 & \textbf{.796} & $+0.243$ & & & 7.62 & 7.51 \\
\bottomrule
\end{tabular}

%% file: results/v/table_e9all.tex
\begin{tabular}{@{}lccccccccccc@{}}
\toprule
 & \multicolumn{9}{c}{Trained policies and learned-model planning} & \multicolumn{2}{c}{True simulator} \\
\cmidrule(lr){2-10}\cmidrule(l){11-12}
Piece & PPO & \makecell{TD-\\MPC2} & \makecell{Learned-\\Model CEM} & TD3 & SAC & DroQ & \makecell{Simba\\V2} & CrossQ & \textbf{\pd} & PS & CEM \\
\midrule
\multicolumn{12}{@{}l}{\emph{Five development pieces}} \\
Beethoven, Sonata 23, II & .007 & .328 & .275 & .330 & .451 & .521 & .619 & \textbf{.793} & .787 & .409 & .657 \\
Scriabin, Sonata 2, I & .028 & .162 & .259 & .317 & .538 & .602 & .644 & \textbf{.733} & .699 & .451 & .704 \\
Bach, Partita 2, VI & .002 & .141 & .210 & .268 & .384 & .502 & .599 & .679 & \textbf{.740} & .375 & .620 \\
Bach, French Suite 1, Allemande & .001 & .079 & .299 & .150 & .351 & .556 & .624 & .721 & \textbf{.757} & .433 & .678 \\
Schumann, Kreisleriana 8 & .005 & .067 & .330 & .592 & .680 & .682 & .624 & .784 & \textbf{.867} & .455 & .653 \\
\midrule
\multicolumn{12}{@{}l}{\emph{Seven additional pieces}} \\
Debussy, Golliwogg's Cakewalk & .228 & .332 & .339 & .398 & .441 & .528 & .615 & .744 & \textbf{.779} & .507 & .720 \\
Saint-Sa\"ens, Bagatelle Op.~3, No.~4 & .033 & .095 & .340 & .289 & .408 & .536 & .403 & .691 & \textbf{.693} & .437 & .675 \\
Mozart, Sonata K.~279, I & .043 & .287 & .249 & .250 & .410 & .490 & .517 & .689 & \textbf{.780} & .473 & .627 \\
Bach, French Suite 5, Sarabande & .001 & .126 & .412 & .404 & .598 & .769 & .719 & .847 & \textbf{.882} & .621 & .829 \\
Bach, French Suite 5, Gavotte & .003 & .056 & .283 & .250 & .379 & .532 & .543 & .707 & \textbf{.810} & .491 & .750 \\
Schubert, Sonata D.~845, I & .210 & .255 & .398 & .328 & .493 & .547 & .387 & .630 & \textbf{.798} & .513 & .727 \\
Chopin, Waltz Op.~64, No.~1 & .007 & .170 & .295 & .315 & .399 & .473 & .479 & .674 & \textbf{.832} & .466 & .741 \\
\bottomrule
\end{tabular}

%% file: figures/fig_app_contact.tex
\begin{figure}[!htbp]
\centering
\pgfplotsset{ctLine/.style={sky!85!black, line width=1.15pt, densely dashed}}
\ref*{leg:appcontact}\\[3pt]
\begin{tikzpicture}[
  valCT/.style={font=\sffamily\fontsize{7.5}{8.5}\selectfont\bfseries, text=sky!85!black, inner sep=1pt},
  valPD/.style={font=\sffamily\fontsize{7.5}{8.5}\selectfont\bfseries, text=navy, inner sep=1pt}]
\begin{axis}[resultaxis, name=a, scale only axis, width=6.35cm, height=3.35cm, ymode=log,
  title={(a) Steps to reach each F1 level},
  xlabel={F1 level}, ylabel={env.\ steps to reach F1},
  xmin=0.18, xmax=0.83, xtick={0.2,0.3,0.4,0.5,0.6,0.7,0.8},
  ymin=7, ymax=1050, ytick={10,30,100,300,768}, yticklabels={10k,30k,100k,300k,768k},
  xmajorgrids=true, ymajorgrids=true, clip=false]
\addplot[black!40, densely dashed, line width=0.5pt, forget plot] coordinates {(0.18,768) (0.83,768)};
\addplot[purple, densely dashdotted, line width=0.95pt, mark=*, mark options={solid}, mark size=1.05pt, forget plot]
  table[x=tau, y=sac]{results/v/app_profile_ct.dat};
\addplot[vermilion, dashed, line width=1.0pt, mark=*, mark options={solid}, mark size=1.05pt, forget plot]
  table[x=tau, y=droq]{results/v/app_profile_ct.dat};
\addplot[amber, dashdotted, line width=1.0pt, mark=*, mark options={solid}, mark size=1.05pt, forget plot]
  table[x=tau, y=crossq]{results/v/app_profile_ct.dat};
\addplot[ctLine, mark=o, mark options={solid, fill=white, line width=0.8pt}, mark size=1.3pt, forget plot]
  table[x=tau, y=ct]{results/v/app_profile_ct.dat};
\addplot[mPD, line width=1.4pt, mark=*, mark size=1.3pt, forget plot]
  table[x=tau, y=v]{results/v/app_profile_ct.dat};
\node[valPD, anchor=north west] (pd50) at (axis cs:0.515,44) {\res{ct.tp.k50.v}k (\res{ct.tp.cq50}$\times$ faster)};
\draw[navy, line width=0.45pt] (pd50.north west) -- (axis cs:0.502,\res{ct.tp.v50y});
\node[valCT, anchor=north] (ct80) at (axis cs:0.795,430) {\res{ct.tp.k80.ct}k};
\draw[sky!85!black, line width=0.45pt] (ct80.north) -- (axis cs:0.8,710);
\end{axis}

\begin{axis}[resultaxis, name=b, scale only axis, at={($(a.south east)+(1.75cm,0)$)}, anchor=south west,
  width=6.35cm, height=3.35cm,
  title={(b) F1 across training},
  xlabel={environment steps ($\times10^3$)}, ylabel={F1},
  xmin=0, xmax=768, ymin=0, ymax=0.9,
  xtick={0,128,256,384,512,640,768}, ytick={0,0.2,0.4,0.6,0.8},
  legend to name=leg:appcontact, legend columns=8, reverse legend,
  legend style={draw=none, fill=none, font=\sffamily\fontsize{7.5}{8.5}\selectfont,
    /tikz/every even column/.append style={column sep=7pt}}]
\foreach \id/\dat/\dir/\sty in {droq/sp_curve_droq/completed/mDroq,cq/sp_curve_crossq_3s/v/mCrossQ,ct/sp_curve_ct/v/ctLine,pdv/sp_curve_pdv/v/mPD}{%
  \edef\tmp{\noexpand\addplot[name path=achi\id, draw=none, forget plot] table[x=x,y=hi]{results/\dir/\dat.dat};
  \noexpand\addplot[name path=aclo\id, draw=none, forget plot] table[x=x,y=lo]{results/\dir/\dat.dat};
  \noexpand\addplot[\sty, draw=none, fill, fill opacity=0.14, forget plot] fill between[of=achi\id\space and aclo\id];}\tmp}
\addplot[slate!80, line width=0.85pt, densely dotted] table[x=x,y=ppo]{results/v/sp_curve_base1.dat};\addlegendentry{PPO}
\addplot[teal!55!black, line width=0.85pt, dash dot dot] table[x=x,y=tdmpc]{results/v/sp_curve_base1.dat};\addlegendentry{TD-MPC2}
\addplot[teal, line width=0.85pt, loosely dashed] table[x=x,y=td3]{results/v/sp_curve_base1.dat};\addlegendentry{TD3}
\addplot[purple, line width=0.9pt, densely dashdotted] table[x=x,y=sac]{results/v/sp_curve_base1.dat};\addlegendentry{SAC}
\addplot[mDroq] table[x=x,y=y]{results/completed/sp_curve_droq.dat};\addlegendentry{DroQ}
\addplot[mCrossQ] table[x=x,y=y]{results/v/sp_curve_crossq_3s.dat};\addlegendentry{CrossQ}
\addplot[ctLine] table[x=x,y=y]{results/v/sp_curve_ct.dat};\addlegendentry{PianoDream-C}
\addplot[mPD, line width=1.4pt] table[x=x,y=y]{results/v/sp_curve_pdv.dat};\addlegendentry{PianoDream}
\draw[black!35, densely dotted, line width=0.55pt] (axis cs:448,0) -- (axis cs:448,0.743);
\node[font=\sffamily\fontsize{7.5}{8.5}\selectfont, text=black!70, fill=white, fill opacity=0.9, text opacity=1,
  anchor=east, inner sep=1.2pt] (lead448) at (axis cs:428,0.84) {First lead at 448k};
\draw[black!45, line width=0.45pt] (lead448.east) -- (axis cs:448,0.748);
\end{axis}

\begin{axis}[resultaxis, name=c, scale only axis, at={($(a.south west)+(0,-1.55cm)$)}, anchor=north west,
  width=6.35cm, height=3.35cm,
  title={(c) Precision and recall across training},
  xlabel={environment steps ($\times10^3$)}, ylabel={score},
  xmin=0, xmax=768, ymin=0, ymax=1.03,
  xtick={0,128,256,384,512,640,768}, ytick={0,0.2,0.4,0.6,0.8,1.0},
  legend style={draw=none, fill=white, fill opacity=0.92, text opacity=1,
    font=\sffamily\fontsize{7.5}{8.5}\selectfont, at={(0.98,0.03)}, anchor=south east, row sep=-1pt}]
\addplot[name path=pchi, draw=none, forget plot] table[x=x,y=phi]{results/v/sp_pr_pdv.dat};
\addplot[name path=pclo, draw=none, forget plot] table[x=x,y=plo]{results/v/sp_pr_pdv.dat};
\addplot[navy, draw=none, fill, fill opacity=0.14, forget plot] fill between[of=pchi and pclo];
\addplot[name path=pnhi, draw=none, forget plot] table[x=x,y=phi]{results/v/sp_pr_ct.dat};
\addplot[name path=pnlo, draw=none, forget plot] table[x=x,y=plo]{results/v/sp_pr_ct.dat};
\addplot[sky!85!black, draw=none, fill, fill opacity=0.14, forget plot] fill between[of=pnhi and pnlo];
\addplot[name path=rchi, draw=none, forget plot] table[x=x,y=rhi]{results/v/sp_pr_pdv.dat};
\addplot[name path=rclo, draw=none, forget plot] table[x=x,y=rlo]{results/v/sp_pr_pdv.dat};
\addplot[navy, draw=none, fill, fill opacity=0.10, forget plot] fill between[of=rchi and rclo];
\addplot[name path=rnhi, draw=none, forget plot] table[x=x,y=rhi]{results/v/sp_pr_ct.dat};
\addplot[name path=rnlo, draw=none, forget plot] table[x=x,y=rlo]{results/v/sp_pr_ct.dat};
\addplot[sky!85!black, draw=none, fill, fill opacity=0.10, forget plot] fill between[of=rnhi and rnlo];
\addplot[navy, line width=1.4pt] table[x=x,y=p]{results/v/sp_pr_pdv.dat};\addlegendentry{PianoDream, precision}
\addplot[ctLine] table[x=x,y=p]{results/v/sp_pr_ct.dat};\addlegendentry{PianoDream-C, precision}
\addplot[navy!80, line width=1.15pt, densely dotted] table[x=x,y=r]{results/v/sp_pr_pdv.dat};\addlegendentry{PianoDream, recall}
\addplot[sky!85!black, line width=1.05pt, dashdotted] table[x=x,y=r]{results/v/sp_pr_ct.dat};\addlegendentry{PianoDream-C, recall}
\end{axis}

\begin{axis}[resultaxis, name=d, scale only axis, at={($(b.south west)+(0,-1.55cm)$)}, anchor=north west,
  width=6.35cm, height=3.35cm,
  title={(d) Step ratio vs.\ DroQ},
  ylabel={step ratio vs.\ DroQ ($\times$)},
  ybar=2.6pt, bar width=4.8pt, xmajorgrids=false,
  xmin=0.38, xmax=6.62, ymin=0, ymax=10.8,
  xtick={1,2,3,4,5,6}, xticklabels={S23,S2,P2,FS1,Kr8,Add-7},
  ytick={0,2,4,6,8,10},
  nodes near coords,
  nodes near coords style={font=\sffamily\fontsize{6.6}{7.6}\selectfont, text=black!75, inner sep=0.8pt,
    /pgf/number format/.cd, fixed, fixed zerofill, precision=1, assume math mode=true, /tikz/.cd},
  legend style={draw=none, fill=none,
    font=\sffamily\fontsize{7.5}{8.5}\selectfont, at={(0.02,0.99)}, anchor=north west, legend columns=2, column sep=6pt}]
\addplot[bPD, area legend, every node near coord/.append style={xshift=-0.6pt}] table[x=x,y=v]{results/v/sp_ratio_compare.dat};\addlegendentry{PianoDream}
\addplot[bPDV, area legend, every node near coord/.append style={xshift=0.6pt}] table[x=x,y=ct]{results/v/sp_ratio_compare.dat};\addlegendentry{PianoDream-C}
\draw[black!55, dashed, line width=0.5pt] (axis cs:0.38,1) -- (axis cs:6.62,1);
\draw[black!35, densely dotted, line width=0.55pt] (axis cs:5.5,0) -- (axis cs:5.5,9.0);
\end{axis}
\end{tikzpicture}
\caption{\textbf{Single-piece convergence dynamics for \pd, its contact-aware variant \pd-C, and baselines} on the five development pieces. \textbf{(a)}~Median environment steps across the 15 runs (five pieces, three seeds; five runs for single-seed SAC) to reach each F1 level, linearly interpolated between fixed evaluations (dashed line at the 768k budget); a curve ends where fewer than half of the runs reach the level. \pd reaches moderate F1 levels fastest (\res{ct.tp.k50.v}k steps at F1 $0.50$, $\res{ct.tp.cq50}\times$ faster than CrossQ's 205k), whereas \pd-C has a lower median step count at F1 $0.75$ and is the only method reaching $0.80$ in at least half of the runs (9 of 15; median \res{ct.tp.k80.ct}k steps). \textbf{(b)}~Mean F1 across training ($\pm1$ SD bands across three seeds for multi-seed methods); \pd-C first surpasses \pd at the 448k evaluation and finishes with lower across-seed SD ($0.002$ versus $0.010$). \textbf{(c)}~Mean precision and recall trajectories ($\pm1$ SD across seeds): \pd drives recall up rapidly early in training, whereas \pd-C reaches higher precision from 8k onward (\res{ct.prec192.ct} by 192k steps, already above \pd's 768k final \res{tx.v.prec}) while its recall catches up and surpasses \pd. \textbf{(d)}~Geometric-mean full-budget step ratios to reach DroQ's 768k final F1 on the five development pieces (three seeds; mean $\res{tx.ratio}\times$ for \pd and $\res{ct.tx.ratio}\times$ for \pd-C) and on the seven additional ETUDE-12 pieces (Add-7, single run per piece; $\res{e9.ratio}\times$ and $\res{ct.e9.ratio}\times$).}
\label{fig:app-contact}
\end{figure}
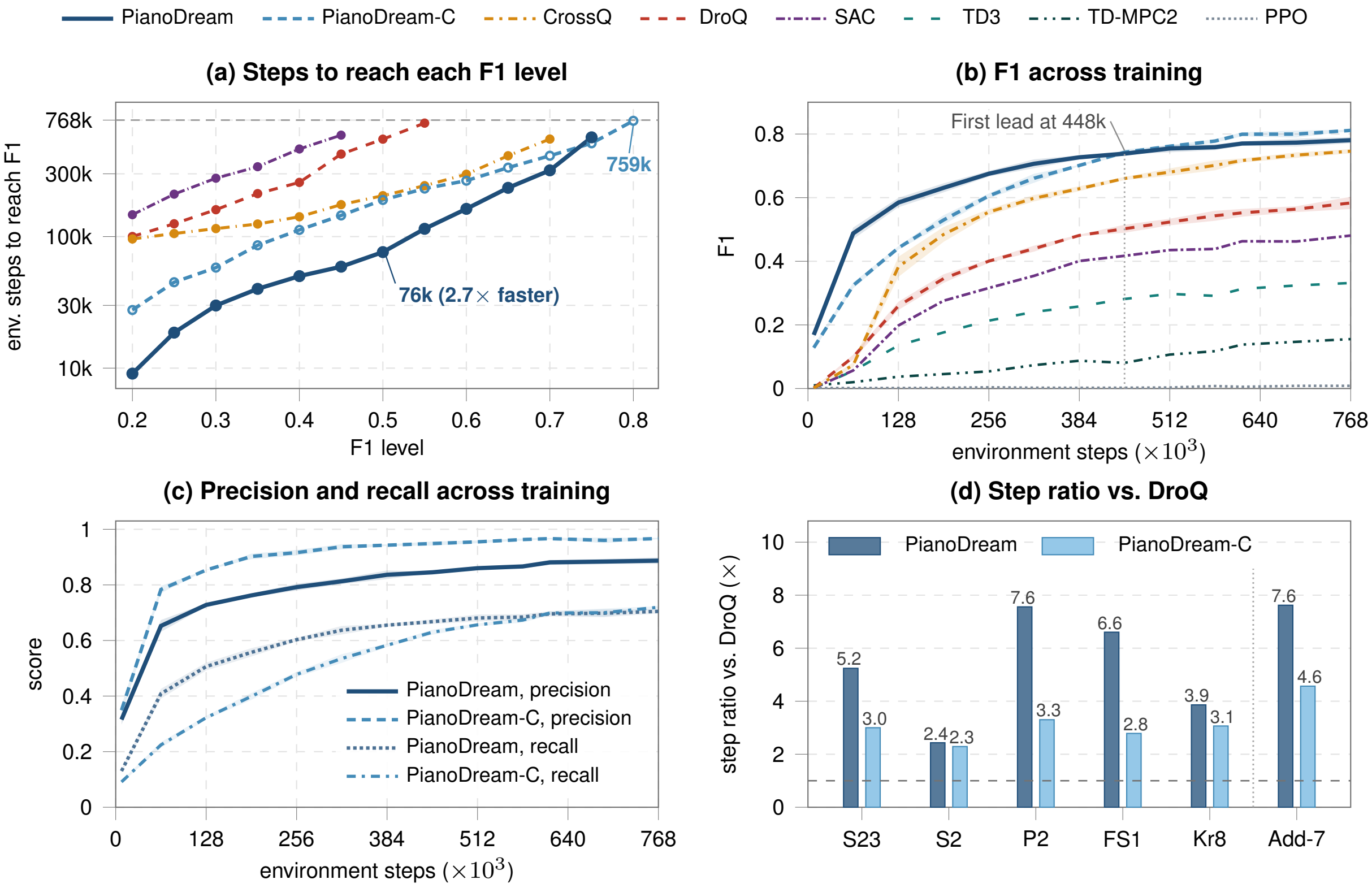

%% file: results/v/table_contact12.tex
\begin{tabular}{@{}llccccccc@{}}
\toprule
& & & \multicolumn{4}{c}{After 768k steps} & \multicolumn{2}{c}{\pd-C higher} \\
\cmidrule(lr){4-7}\cmidrule(l){8-9}
Split & Method & 64k F1 & Final F1 $\uparrow$ & Prec.\ $\uparrow$ & Recall $\uparrow$ & Onset $\uparrow$ & F1 & Prec. \\
\midrule
Development (5) & \pd & \textbf{.488$\pm$.018} & .781$\pm$.010 & .887$\pm$.011 & .705$\pm$.008 & .575$\pm$.012 & -- & -- \\
\rowcolor{navy!6} & \pd-C & .324$\pm$.009 & \textbf{.811$\pm$.002} & \textbf{.967$\pm$.002} & \textbf{.719$\pm$.004} & \textbf{.610$\pm$.007} & 13/15 & 15/15 \\
\midrule
Additional (7) & \pd & \textbf{.535$\pm$.013} & .786$\pm$.009 & .861$\pm$.012 & .709$\pm$.010 & .554$\pm$.017 & -- & -- \\
\rowcolor{navy!6} & \pd-C & .423$\pm$.004 & \textbf{.819$\pm$.003} & \textbf{.955$\pm$.002} & \textbf{.723$\pm$.007} & \textbf{.584$\pm$.019} & 19/21 & 21/21 \\
\midrule
All ETUDE-12 (12) & \pd & \textbf{.515$\pm$.013} & .784$\pm$.003 & .872$\pm$.005 & .707$\pm$.003 & .563$\pm$.005 & -- & -- \\
\rowcolor{navy!6} & \pd-C & .382$\pm$.003 & \textbf{.816$\pm$.002} & \textbf{.960$\pm$.000} & \textbf{.721$\pm$.005} & \textbf{.595$\pm$.011} & 32/36 & 36/36 \\
\bottomrule
\end{tabular}

%% file: results/v/table_c4.tex
\begin{tabular}{@{}lcccccc@{}}
\toprule
& \multicolumn{4}{c}{False-positive key-frames $\downarrow$} & \multicolumn{2}{c}{Model anticipates press (\%) $\uparrow$} \\
\cmidrule(lr){2-5}\cmidrule(l){6-7}
Method & Total & Adjacent & Temporal & Other & False presses & Target hits \\
\midrule
\pd & 620 & 426 & 85 & 109 & 4.8 & 91.1 \\
\rowcolor{navy!6}\pd-C & \textbf{164} & \textbf{122} & \textbf{16} & \textbf{26} & \textbf{17.1} & \textbf{95.5} \\
\bottomrule
\end{tabular}

%% file: results/v/table_ablation3.tex
\begin{tabular}{@{}llcccccc@{}}
\toprule
Design & Setting & S23 & S2 & P2 & Mean & $\Delta$ & \pd-C higher \\
\midrule
\rowcolor{navy!6}\multicolumn{2}{@{}l}{\textbf{\pd-C}} & .809$\pm$.037 & .759$\pm$.040 & .794$\pm$.028 & \textbf{.787$\pm$.005} & -- & -- \\
\midrule
World model & Uniform MSE (\pd) & .801$\pm$.012 & .702$\pm$.020 & .761$\pm$.020 & .755$\pm$.012 & $-0.033$ & 7/9 \\
Goal & No preparation & .774$\pm$.014 & .670$\pm$.022 & .771$\pm$.004 & .738$\pm$.005 & $-0.049$ & 8/9 \\
Rollout length & $H{=}1$ & .665$\pm$.047 & .756$\pm$.008 & .757$\pm$.017 & .726$\pm$.018 & $-0.062$ & 7/9 \\
 & $H{=}4$ & .812$\pm$.014 & .763$\pm$.034 & .809$\pm$.023 & .795$\pm$.016 & $+0.007$ & 5/9 \\
Value target & One-step replay & .776$\pm$.024 & .709$\pm$.016 & .781$\pm$.003 & .755$\pm$.006 & $-0.032$ & 8/9 \\
\bottomrule
\end{tabular}

%% file: results/v/table_autofinger_single.tex
{\renewcommand{\arraystretch}{0.94}\begin{tabular}{@{}llcccccc@{}}
\toprule
 & & \multicolumn{2}{c}{Early F1 $\uparrow$} & \multicolumn{4}{c}{Final performance (768k) $\uparrow$} \\
\cmidrule(lr){3-4}\cmidrule(l){5-8}
Score setting & Method & 64k & 128k & F1 & Prec.\ & Recall & Onset \\
\midrule
Human (1,638-D) & DroQ & .122 & .252 & .561 & .876 & .417 & .239 \\
 & CrossQ & .111 & .367 & .724 & \textbf{.969} & .579 & .349 \\
\rowcolor{navy!8} & \textbf{\pd} & \textbf{.522} & \textbf{.609} & .785 & .873 & .710 & .567 \\
\rowcolor{navy!3} & \pd-C & .383 & .488 & \textbf{.818} & .960 & \textbf{.725} & \textbf{.595} \\
\midrule
Auto-DP (1,638-D) & DroQ & .129 & .242 & .567 & .880 & .432 & .256 \\
 & CrossQ & .114 & .383 & .718 & \textbf{.971} & .576 & .326 \\
\rowcolor{navy!8} & \textbf{\pd} & \textbf{.523} & \textbf{.613} & .775 & .870 & .700 & .558 \\
\rowcolor{navy!3} & \pd-C & .398 & .517 & \textbf{.804} & .952 & \textbf{.709} & \textbf{.564} \\
\midrule
Current-key OT (1,278-D) & DroQ & .082 & .172 & .501 & .847 & .370 & .174 \\
 & CrossQ & .095 & .310 & .658 & \textbf{.953} & .518 & .251 \\
\rowcolor{navy!8} & \textbf{\pd} & \textbf{.470} & \textbf{.572} & \textbf{.727} & .832 & \textbf{.651} & \textbf{.453} \\
\midrule
\rowcolor{navy!8}OT+Prep (1,278-D) & \textbf{\pd} & \textbf{.516} & \textbf{.608} & .766 & .857 & \textbf{.695} & \textbf{.544} \\
\rowcolor{navy!3} & \pd-C & .411 & .497 & \textbf{.789} & \textbf{.946} & .691 & .512 \\
\bottomrule
\end{tabular}}

%% file: results/v/table_autofinger_multi.tex
{\renewcommand{\arraystretch}{0.95}\textbf{(a) Frozen human-trained generalists evaluated with Auto-DP (zero retraining)}\\[2pt]
\begin{tabular}{@{}lccccc@{}}
\toprule
Method & Val-10 & ETUDE-12 & Held-out 10 & All 32 & Retained \\
\midrule
DroQ & .302$\to$.305 & .321$\to$.322 & .270$\to$.250 & .299$\to$.294 & 98.2\% \\
CrossQ & .383$\to$.370 & .388$\to$.392 & .362$\to$.336 & .378$\to$.368 & 97.1\% \\
\rowcolor{navy!8}\textbf{\pd} & .517$\to$.509 & .577$\to$.556 & .516$\to$.508 & .539$\to$.526 & 97.6\% \\
\rowcolor{navy!3}\pd-C & .499$\to$.505 & .558$\to$.544 & .499$\to$.464 & .521$\to$.507 & 97.2\% \\
\bottomrule
\end{tabular}\\[5pt]
\textbf{(b) Multi-piece \pd trained and adapted from scratch (3.072M pretraining steps)}\\[2pt]
\begin{tabular}{@{}lccccccc@{}}
\toprule
 & \multicolumn{4}{c}{Zero-shot F1 $\uparrow$} & \multicolumn{3}{c}{Five-piece adaptation F1 $\uparrow$} \\
\cmidrule(lr){2-5}\cmidrule(l){6-8}
Score setting & Val-10 & ETUDE-12 & Held-out 10 & All 32 & 0k & 64k & 128k \\
\midrule
Human (\cref{tab:transfer}) & .517 & .577 & .516 & .539 & .513 & .748 & .777 \\
\rowcolor{navy!8}\textbf{Auto-DP (1,638-D)} & .521 & .576 & .524 & .543 & .528 & .763 & .804 \\
\rowcolor{navy!3}\textbf{OT+Prep (1,278-D)} & .456 & .500 & .480 & .480 & .444 & .688 & .733 \\
\bottomrule
\end{tabular}}